%% file: main.tex
\documentclass[11pt]{article}
\usepackage[T1]{fontenc}
\usepackage{newtxtext}
\usepackage{amsmath,amsthm,mathtools,booktabs}
\usepackage{newtxmath}
\usepackage[margin=1in]{geometry}
\usepackage{graphicx,array}
\usepackage{microtype}
\usepackage{placeins}
\usepackage[bookmarksnumbered,hidelinks]{hyperref}
\usepackage{bookmark}
\hypersetup{pdftitle={Spectral and Directional Approximation in Sparse Variational Gaussian Processes}}
\theoremstyle{definition}
\newtheorem{theorem}{Theorem}[section]
\newtheorem{lemma}[theorem]{Lemma}
\newtheorem{proposition}[theorem]{Proposition}
\newtheorem{corollary}[theorem]{Corollary}
\theoremstyle{definition}

\newcommand{\R}{\mathbb R}

\newcommand{\tr}{\operatorname{tr}}
\newcommand{\rank}{\operatorname{rank}}
\newcommand{\KL}{\operatorname{KL}}
\newcommand{\Kstar}{\mathcal K_*}
\renewcommand{\Top}{\operatorname{Top}}
\newcommand{\norm}[1]{\left\lVert#1\right\rVert}
\newcommand{\ip}[2]{\left\langle#1,#2\right\rangle}
\newcommand{\eps}{\varepsilon}
\newcommand{\Szego}{Szeg\H{o}}
\newcommand{\Tail}{\operatorname{Tail}}
\newcommand{\Cov}{\operatorname{Cov}}
\newcommand{\TableNote}[1]{\par\smallskip\begin{minipage}{\linewidth}\small\raggedright\textit{Note.} #1\end{minipage}}

\title{Spectral and Directional Approximation\\in Sparse Variational Gaussian Processes}
\author{\PaperAuthors}
\date{}
\makeatletter
\renewcommand{\maketitle}{%
 \par\begingroup\centering
 \LARGE\bfseries\@title\par
 \ifx\@author\@empty\else
   \medskip{\normalfont\large\@author\par}%
 \fi
 \endgroup\vspace{1.2ex}}
\makeatother
\AddToHook{env/table/begin}{\setlength{\belowcaptionskip}{4pt}}
\input{author-info}
\input{archive-info}
\begin{document}
\maketitle\AuthorNote
\input{sections/abstract}
\input{sections/introduction}
\begingroup
\setlength{\abovedisplayskip}{9pt plus 2pt minus 4pt}
\setlength{\belowdisplayskip}{\abovedisplayskip}
\input{sections/projection}
\input{sections/linear}
\input{sections/points}
\endgroup
\input{sections/prior}
\clearpage
\input{sections/evidence}
\clearpage
\input{sections/discussion}
\clearpage
\appendix
\input{sections/gaussian_details}
\input{sections/tensor_details}

\clearpage
\input{sections/prior_details}
\clearpage
\input{sections/experimental_details}

\clearpage
\pdfbookmark[1]{Supplementary material and acknowledgments}{endmatter}
\input{sections/endmatter}
\begingroup
\raggedright
\pdfbookmark[1]{References}{references}
\bibliographystyle{unsrt}
\bibliography{Szego_References_20261202}
\endgroup
\end{document}

%% file: author-info.tex
\hypersetup{pdfauthor={Huaiqi Xun}}
\newcommand{\PaperAuthors}{Huaiqi Xun\textsuperscript{*}\par{\small School of Computer Science and Technology, Xidian University, Xi'an, China}}

\newcommand{\AuthorNote}{\begingroup\expandafter\def\csname @thefnmark\endcsname{}\csname H@@footnotetext\endcsname{\textsuperscript{*}Corresponding author. Contact details for Huaiqi Xun (\href{mailto:infinitesniper@sina.com}{infinitesniper@sina.com}).}\endgroup}

%% file: archive-info.tex
\newcommand{\ArchiveAccess}{The Lean proofs, verification records and numerical reproduction materials are in the companion archive (\mbox{\href{https://doi.org/10.5281/zenodo.25234208}{10.5281/zenodo.25234208}}).}
\newcommand{\FundingNote}{}

%% file: sections/abstract.tex
\begin{abstract}
How many inducing variables does it take to approximate a Gaussian process posterior once the data are known? Under Gaussian noise, a single inducing subspace must capture a spectrum and approximate a vector. Let \(L\) be the spectral mass missed by this subspace when each eigenvalue \(\lambda\) of the noise-scaled covariance is weighted by \(\lambda-\log(1+\lambda)\). Let \(d\) be the distance of the posterior mean to the subspace in the posterior precision norm. We show that twice the optimal reverse Kullback--Leibler divergence lies between \(L+d^2\) and \(2L+d^2\), with both constants sharp. For noiseless inducing variables, \(d\) is the largest error in a predictive mean over all linear queries of unit exact posterior variance.

If the inducing variables can be arbitrary linear functionals chosen after observing the data, one real scalar beyond the covariance budget always suffices. With point evaluations, even a mean of tensor rank one can require as many inducing sites as there are observation sites. In a two-output \Szego{} process, varying the response alone gives exact separations at fixed covariance and tolerance. For integrated prior variance on a narrow band, sampling the outputs together can nearly double the cost. On six interconnect models, using the response in greedy point selection reduces posterior divergence in every case despite a larger covariance loss.
\end{abstract}

%% file: sections/introduction.tex
\section{Introduction}\label{sec:intro}

One inducing variable can reproduce the posterior mean of a Gaussian process at every input. To see which one, write the prediction formula for a centered process \(f\) as
\[
 \mathbb E[f(x)\mid y]=\Cov\!\left(f(x),w_y^\top f_X\right),
 \qquad w_y=(K+vI)^{-1}y .
\]
The training values \(f_X\) have prior Gram matrix \(K\) and are observed as \(y\) with independent Gaussian noise of variance \(v>0\). We take the covariance on the right under the prior, holding \(w_y\) fixed. Once \(w_y^\top f_X\) belongs to the inducing span, the optimal variational mean is exact.

In terms of point values, the formula uses one measurement for each nonzero coefficient in \(w_y\). Perhaps a shorter list would suffice if we could place the points elsewhere. Even if the mean requires many points, a design chosen to approximate the posterior covariance might already supply them.

Consider a Gaussian process with two outputs observed at 100 sites, and allow a reverse Kullback--Leibler (KL) divergence of \(0.01\) nats per real observation. We can spend a budget of real inducing variables on arbitrary linear combinations, individual point values, or both outputs at each selected point. In all three cases we may choose the measurements after seeing the entire response.

For one fixed kernel, noise level and set of observation sites, the three minimum budgets can be
\[
                   (1,1,2), \qquad (2,100,200), \qquad (2,200,200).
\]
Only the observed values change. Even with complete freedom to place the inducing points, each triple holds on an open set of responses, as does every intermediate triple \((2,h,200)\) with \(100\le h\le200\) (Theorem~\ref{thm:fixed-budget-separation}). The construction can require large responses.

In a sparse variational Gaussian process (SVGP), the same inducing subspace must serve both posterior moments. Theorem~\ref{prop:projection-cost} relates the resulting divergence to two approximation errors on that subspace, a projection residual for a filtered covariance operator and the squared distance of the posterior mean to the subspace in the posterior precision norm. By duality, the distance itself is the worst standardized error in a predictive mean over all linear queries.

For linear measurements the worst loss depends on when we choose the span. A fixed span that misses even one signal direction can incur arbitrarily large loss. After observing the data, one dimension suffices to keep the worst loss finite.

Even a tensor of rank one can be expensive to represent by point values, since one factor alone may require many kernel sections. Our bounds allow the points to move, coalesce or escape to infinity.

In electromagnetic simulation the two outputs in our example arise naturally as the real and imaginary parts of a scattering parameter. For integrated prior variance on a narrow band, pairing them can nearly double the scalar budget without changing its asymptotic order. Holding the model and budget fixed, we vary the selection rule and trace the effect of lower posterior divergence on predictions, first against the full GP and then against simulations.

\paragraph{Relation to earlier work.}
The comparison of linear information with point evaluations is classical in average-case approximation of random fields \cite{lifshitszani2015,luwang2021} and in worst-case sampling theory \cite{dolbeaultkrieg2022}. Here we count real inducing variables given the data. Computing \(w_y\) may still require a full linear solve and storing it may take as many coefficients as observations. Computation-aware inference treats the cost and uncertainty of approximate solves explicitly \cite{wenger2022,wenger2024}.

We use the prior-conditional family of Titsias \cite{titsias2009} and the augmented divergence of Matthews et al.~\cite{matthews2016}. Linear and multioutput inducing features are well established \cite{lazaro2009,vanderwilk2020,wynnewild2022}. Separate bases for the mean and covariance \cite{chengboots2017,salimbeni2018,tiao2023} change the variational family. Here both moments use the same span even when the two outputs use different sites.

Burt et al.~\cite{burt2020} give a spectral lower bound on the covariance contribution, and Wild et al.~\cite{wild2021} identify the excess kernel ridge objective in the KL for point spans. For features defined by signed measures, Wynne and Wild~\cite[Theorem~1]{wynnewild2022} show that the optimal variational mean equals the Nystr\"om kernel ridge estimator on the corresponding span. Evaluating the spectral and directional terms on the \emph{same arbitrary subspace} lets us optimize over restricted families of measurements.

Related work in Gaussian inverse problems approximates posterior covariances and maps from data to means \cite{spantini2015,carerelie2024,carerelie2025}. Giraldi et al.~\cite{giraldi2018} study projections of the observations for both fixed and averaged data. We select a latent subspace whose cost can depend on response direction even at fixed Euclidean and Mahalanobis norms (Theorem~\ref{thm:equal-energy}).

All 40 numbered mathematical results are formalized in Lean~4. Nanoda independently type-checked the exported declarations and their dependencies. The supplement describes the correspondence with the paper and the assumptions behind the numerical certificates.

%% file: sections/projection.tex
\section{Spectral and directional approximation}\label{sec:dec02-pair-kl}

Let \(Z(h)\), \(h\in\mathcal H\), be a centered Gaussian linear family on a nonzero real Hilbert space, with covariance \(\ip{h}{k}\) between \(Z(h)\) and \(Z(k)\). Each feature \(h\) represents a latent linear query. In the reproducing kernel Hilbert space of a kernel \(k\), the feature \(k(x,\cdot)\) represents evaluation at \(x\). We observe the training values \(f_X=(Z(h_i))_{i=1}^N\) through \(y=f_X+\varepsilon\), with independent noise \(\varepsilon\sim\mathcal N(0,vI)\), \(v>0\). Define the noise-scaled observation map and the posterior precision by
\[
 (Th)_i=\ip{h_i}{h}/\sqrt v,\qquad
 C_0=T^*T,\qquad R=I+C_0 .
\]
The exact posterior mean and variance of the query \(Z(\varphi)\) are
\begin{equation}
 \ip{\varphi}{u},\qquad \ip{\varphi}{R^{-1}\varphi},
 \qquad u=R^{-1}T^*\bar y,\quad \bar y=y/\sqrt v .
 \label{eq:auto-appendix-17}
\end{equation}
Only finite Gaussian marginals enter these formulas. Positive definite noise can be whitened first while retaining the original latent features as available measurements.

Let \(P\) project orthogonally onto the finite-dimensional inducing span \(\mathcal S\). In an orthonormal basis the inducing variables \(\xi\) have identity prior covariance. We assign them a Gaussian variational law \(q(\xi)=\mathcal N(\mu,S)\) with \(S\succ0\), retaining the conditional prior of all queries given \(\xi\). Write
\[
 \mathcal K(q)=\KL\big(p(f_X\mid\xi)q(\xi)\,\Vert\, p(f_X,\xi\mid y)\big),
 \qquad \Kstar(Q;y)=\min_q\mathcal K(q).
\]
Here \(K=vTT^*\) and \(Q=vTPT^*\) are the full and projected training Grams. A budget necessary for this augmented divergence can exceed what a particular prediction requires, since marginalization can reduce KL.

To separate the contributions of the two posterior moments, put \(A=Q+vI\), \(B=K+vI\) and \(\phi(x)=x-\log(1+x)\) for \(x\ge0\). The Gaussian variational formula \cite{titsias2009,matthews2016} gives
\begin{equation}
 2\Kstar(Q;y)=
 \underbrace{\tr\phi(C_0)-\tr\phi(TPT^*)}_{\mathcal C(P)}
 +\underbrace{y^\top(A^{-1}-B^{-1})y}_{\Delta_y(Q)} .
 \label{eq:dec02-collapse}
\end{equation}
Both terms decrease weakly as the span grows. For any such \(q(\xi)\), the excess \(\mathcal G=\mathcal K(q)-\Kstar\) is precisely the KL from \(q(\xi)\) to the optimal inducing law (Lemma~\ref{thm:kl}).

In \eqref{eq:dec02-collapse} the filter \(\phi\) acts on a different compression for each candidate span. Filtering before projection lets us compare all spans against the same operator.

\begin{theorem}[Approximation by one subspace]\label{prop:projection-cost}
Let \(p\) represent the optimal variational mean in \(\mathcal H\). Define
\[
 L(P)=\tr\!\big((I-P)\phi(C_0)\big),\qquad
 d_y^2(P)=\min_{w\in\mathcal S}\|w-u\|_R^2,\qquad
 \|h\|_R^2=\ip{h}{Rh}.
\]
Then \(\Delta_y(Q)=d_y^2(P)=\|p-u\|_R^2\), and
\begin{equation}
 \boxed{\quad L(P)+d_y^2(P)\ \le\ 2\Kstar(Q;y)\
                   \le\ 2L(P)+d_y^2(P).\quad}
 \label{eq:two-loss}
\end{equation}
Both constants on \(L\) are sharp. Equality on the left holds exactly when \(C_0\mathcal S\subseteq\mathcal S\).
\end{theorem}

\begin{proof}
The quadratic \(J(w)=\|\bar y-Tw\|^2+\|w\|^2\) has minimizers \(u\) on \(\mathcal H\) and \(p=PT^*(I+TPT^*)^{-1}\bar y\) on \(\mathcal S\), the latter being the variational mean by the Gaussian normal equations. Since the two minima are \(y^\top B^{-1}y\) and \(y^\top A^{-1}y\), completing the square gives, for \(w\in\mathcal S\),
\begin{equation}
 J(w)-J(u)=\|w-u\|_R^2=\Delta_y(Q)+\|w-p\|_R^2 .
 \label{eq:projection-gap}
\end{equation}

For the covariance, diagonalize the compression \(PC_0P\) on \(\mathcal S\) in an orthonormal basis \((e_j)\). Its positive spectrum agrees with that of \(TPT^*\), leaving precisely the Jensen gap
\begin{equation}
 \mathcal C(P)-L(P)
  =\sum_j\left[\log\ip{e_j}{Re_j}-\ip{e_j}{(\log R)e_j}\right].
 \label{eq:compression}
\end{equation}
By strict concavity of the logarithm \cite{hansenpedersen2003}, the sum is nonnegative and vanishes exactly when each \(e_j\) is an eigenvector of \(C_0\), equivalently when \(\mathcal S\) is invariant.

For the other direction take \(X=TT^*\), \(Y=TPT^*\), with eigenvalues \(x_i,y_j\), and let \(a_{ij}\) be the squared overlaps between the corresponding orthonormal eigenbases. The row and column sums of \(a\) are one, so summing the scalar tangent inequality for \(\phi\) gives
\[
 \tr\phi(X)-\tr\phi(Y)
 =\sum_{ij}a_{ij}\big(\phi(x_i)-\phi(y_j)\big)
 \le\sum_{ij}a_{ij}\phi'(x_i)(x_i-y_j).
\]
Consequently
\[
 \mathcal C(P)\le\tr\!\big(\phi'(X)(X-Y)\big)
   =\tr\!\big((I-P)C_0^2(I+C_0)^{-1}\big)\le 2L(P).
\]
Indeed \(2\phi(x)-x^2/(1+x)\) vanishes at zero and has derivative \(x^2/(1+x)^2\).
For \(C_0=xee^*\), \(\|e\|=1\), and \(b=\|Pe\|^2<1\),
\[
 \frac{\mathcal C(P)}{L(P)}
 =\frac{\phi(x)-\phi(bx)}{(1-b)\phi(x)}
 \longrightarrow 1+b \qquad(x\downarrow0).
\]
This tends to two as \(b\uparrow1\).
\end{proof}

In the squared Hilbert--Schmidt error \(L(P)=\|(I-P)\phi(C_0)^{1/2}\|_{\rm HS}^2\), a weak mode carries weight \(\phi(\lambda)\sim\lambda^2/2\), whereas the precision norm weights its squared mean error by \(1+\lambda\). A direction that costs little to omit from the covariance may still matter for the mean.

For an admissible family \(\mathfrak S(M)\) of spans of cost at most \(M\), define the simultaneous approximation error
\[
 \mathcal E_M(y)=\inf_{\mathcal S\in\mathfrak S(M)}
                  \big\{L(P_{\mathcal S})+d_y^2(P_{\mathcal S})\big\}.
\]
At fixed cost the infimum of \(2\Kstar\) lies between \(\mathcal E_M(y)\) and \(2\mathcal E_M(y)\). Inverting the error curve can turn this factor of two into an arbitrarily large change in dimension. For example, at \(y=0\) with \(C_0=\lambda I_s\) on \(\R^s\), the best rank-\(r\) divergence is \((s-r)\phi(\lambda)/2\). Halving the tolerance that just allows rank one raises the required rank to \(\lceil(s+1)/2\rceil\).

\subsection{Prediction in the posterior norm}\label{sec:queries}

For a point span, \eqref{eq:projection-gap} is the excess kernel ridge objective identified by Wild et al.~\cite[Lemma~7 and discussion of Eq.~(50)]{wild2021}. With the convention
\[
 \mathcal R(w)=N^{-1}\sum_i\big(y_i-\ip{h_i}{w}\big)^2+(v/N)\|w\|^2,
\]
our normalization gives \(\Delta_y=(N/v)(\mathcal R(p)-\mathcal R(u))\). Now hold \(y\) fixed and vary the query.

\begin{corollary}[Worst standardized mean error]\label{thm:mean}
For noiseless inducing variables,
\begin{equation}
 \Delta_y(Q)=
 \max_{\varphi\ne0}\frac{|\ip{\varphi}{p-u}|^2}{v_{\rm exact}(\varphi)},
 \qquad v_{\rm exact}(\varphi)=\ip{\varphi}{R^{-1}\varphi}.
 \label{eq:dual-prediction}
\end{equation}
For any fit \(w\in\mathcal S\) in place of \(p\), the maximum increases by \(\|w-p\|_R^2\), twice the mean term of \(\mathcal G\).
\end{corollary}
\begin{proof}
For \(d=w-u\), apply Cauchy--Schwarz to \(R^{-1/2}\varphi\) and \(R^{1/2}d\). Equality holds at \(\varphi=Rd\) if \(d\ne0\) and at every nonzero query otherwise. The result follows from \eqref{eq:projection-gap}.
\end{proof}

The maximizing query can combine values from the whole process. Restricting the queries to a nonempty family \(\mathcal D\) of nonzero features multiplies the right side of \eqref{eq:dual-prediction} by
\begin{equation}
 \sup_{\varphi\in\mathcal D}
 \cos^2\!\angle\big(R^{-1/2}\varphi,R^{1/2}(p-u)\big)
 \qquad (p\ne u).
 \label{eq:physical-angle}
\end{equation}
For example, let \(T=I_N\), \(P=0\) and \(\bar y=\mathbf 1\). Every coordinate gives squared standardized error \(1/2\), whereas their sum as a single query gives \(N/2\).

For a vector of queries, write \(d\) for the difference of the mean vectors, \(V,V_*\) for the exact and optimal sparse latent covariances, and \(D_V=V^{-1/2}V_*V^{-1/2}\) on their common support. Then
\begin{equation}
 d^\top V^{-1}d\le\Delta_y,\qquad
 \tr(D_V-I)-\log\det D_V\le\mathcal C(P).
 \label{eq:block-fidelity}
\end{equation}
The first quantity is the maximum squared standardized error over real linear combinations in the block. For the second inequality, set \(y=0\), leaving both covariances unchanged. Since the likelihood uses only \(f_X\), extending both augmented distributions by the common conditional prior of the queries given \(f_X,\xi\) preserves their KL. Marginalizing to the queries and applying the Gaussian KL formula gives the bound.

Thus the two losses separately control the center and shape of a prediction ellipse. Even in one dimension the sparse variance can err in either direction (Appendix~\ref{sec:surrogate}). Frequentist coverage of credible sets requires a different analysis \cite{travisray2023}.

To include independent inducing noise (jitter) of variance \(j>0\), append \(\sqrt j\,e_i\) to inducing feature \(i\) and extend the observation map \(T\) by zero. With coefficients \(\beta\) in these augmented features, the optimal mean is \((p_{\rm lat},\sqrt j\,\beta)\). The exact mean \((u,0)\) has no component in the noise coordinates, so restricting the maximum to the original latent process gives
\begin{equation}
 \Delta_{\rm lat}=\|p_{\rm lat}-u\|_R^2=\Delta_y-j\|\beta\|^2 .
 \label{eq:latent-direction}
\end{equation}
We use this correction when comparing physical predictions in Section~\ref{sec:panel}.

%% file: sections/linear.tex
\section{Linear information before and after observing the data}\label{sec:adaptivity}

Write \(F_y(P)=2\Kstar(Q;y)\). In the ambient norm, the squared distance from \(u\) to the span equals the trace lost by projecting \(u\otimes u\). Using this weaker norm in Theorem~\ref{prop:projection-cost} lets us bound both errors by a single spectral tail. With \((u\otimes u)h=u\ip{u}{h}\), set
\[
 D_y=\phi(C_0)+u\otimes u.
\]
For \(\rank P\le r\), Theorem~\ref{prop:projection-cost} gives
\begin{equation}
 F_y(P)\ge\tr\big((I-P)D_y\big)\ge\Tail_r(D_y),
 \label{eq:augmented-tail}
\end{equation}
where \(\Tail_r\) denotes the eigenvalue sum after the largest \(r\) terms. In an eigenbasis of \(D_y\), the weights in \(\tr(PD_y)\) are the squared lengths of the projected eigenvectors. Each lies in \([0,1]\) and their sum is at most \(r\), giving the last inequality.

Two nonnegative terms are lost in the first inequality. One is the Jensen gap \eqref{eq:compression}. To recover the other, put \(a=(I-P)u\) and write a trial mean as \(Pu+z\) with \(z\in\mathcal S\). Then
\begin{equation}
\begin{aligned}
 d_y^2(P)-\|a\|^2
 &=\min_{z\in\mathcal S}\big\{\|z\|^2+\|Ta-Tz\|^2\big\}\\
 &=\big\|(I+TPT^*)^{-1/2}Ta\big\|^2 .
\end{aligned}
\label{eq:direction-remainder}
\end{equation}
The last equality is the same ridge calculation as in \eqref{eq:projection-gap}. If \(\mathcal S\) is invariant under \(C_0\), then \(a\) lies in the signal space \({\rm ran}\,T^*\), where \(T\) is injective. Consequently
\[
 F_y(P)=\tr\big((I-P)D_y\big)
 \quad\Longleftrightarrow\quad C_0\mathcal S\subseteq\mathcal S
                    \ \text{ and }\ u\in\mathcal S .
\]

\subsection{One direction chosen from the data}

Allow any real linear inducing variable \(Z(h)\). To see how much of the budget the covariance alone requires, write \(\lambda_1\ge\cdots\ge\lambda_s>0\) for the positive eigenvalues of \(C_0\), where \(s=\rank K\), and put
\begin{equation}
 c_r=\sum_{i>r}\phi(\lambda_i),\qquad
 r_{\rm cov}(\kappa)=\min\{r:c_r\le2\kappa\}.
 \label{eq:auto-c2-18}
\end{equation}
The covariance rank bound \(c_r\) is the spectral floor of Burt et al.~\cite[Lemma~27]{burt2020}. The leading \(r\) eigenvectors span an invariant subspace, so at zero response they attain this bound and \(r_{\rm cov}\) is the exact linear budget.

\begin{theorem}[One additional measurement]\label{thm:dec02-oracle}
Let \(r_{\rm lin}(y,\kappa)\) be the least number of linear inducing variables giving \(\Kstar\le\kappa\), for \(\kappa\ge0\). Then
\begin{equation}
 r_{\rm cov}(\kappa)\le r_{\rm lin}(y,\kappa)
 \le\min\{s,r_{\rm cov}(\kappa)+1\}.
 \label{eq:dec02-oracle-budget}
\end{equation}
In fact, adjoining \(w^\top f_X\) to \emph{any} span with projection \(P\) gives a projection \(P_+\) satisfying
\begin{equation}
 F_y(P_+)\le\mathcal C(P)+\|y-Bw\|^2/v .
 \label{eq:dec02-oracle}
\end{equation}
\end{theorem}
\begin{proof}
At \(y'=Bw\) the added feature \(\sqrt v\,T^*w\) is the posterior mean, so \(\Delta_{y'}(Q_+)=0\). Thus the positive semidefinite matrix \(A_+^{-1}-B^{-1}\) annihilates \(Bw\) and is bounded above by \(I/v\), giving
\[
 \Delta_y(Q_+)=\Delta_{y-Bw}(Q_+)\le \|y-Bw\|^2/v .
\]
Enlarging the span can only reduce \(\mathcal C\). Take \(w=B^{-1}y\) and start with a leading span of dimension \(r_{\rm cov}\). The full signal span \({\rm ran}\,T^*\) is always sufficient.
\end{proof}

\subsection{Choosing the subspace in advance}

If a fixed span misses even one signal direction, scaling a response with mean in that direction makes the loss arbitrarily large. We therefore bound the response in the Mahalanobis norm of its Gaussian law. A single scalar chosen after observing the data gives finite worst-case loss even over the whole response space.

\begin{theorem}[Order of choice]\label{thm:adaptivity}
Suppose \(s>0\). Minimize over orthogonal projections of rank at most \(r\). For \(0\le r<s\) and \(b\ge0\),
\begin{equation}
 \min_P\ \max_{y^\top B^{-1}y\le b^2} F_y(P)
       = c_r+b^2\lambda_{r+1}.
 \label{eq:blind-budget}
\end{equation}
A leading spectral span is optimal. For \(y\sim\mathcal N(0,B)\) it simultaneously minimizes every quantile among fixed spans. The loss of the leading span has law \(c_r+\sum_{i>r}\lambda_i Z_i^2\), with \(Z_i\) independent standard normals.

For \(1\le r\le s\),
\begin{equation}
 \max_{y\in\R^N}\ \min_P F_y(P)
       =c_{r-1}-\phi(\lambda_s)=\sum_{i=r}^{s-1}\phi(\lambda_i).
 \label{eq:adaptive-budget}
\end{equation}
For \(1\le r<s\) the same value holds if the maximum in \eqref{eq:adaptive-budget} is restricted to the ball in \eqref{eq:blind-budget}, provided
\[
 b^2\ge\frac{1+\lambda_s}{\lambda_s}
          \big(\phi(\lambda_r)-\phi(\lambda_s)\big).
\]
\end{theorem}
\begin{proof}
Projecting the inducing features into \({\rm ran}\,T^*\) can only reduce distances from training feature combinations to their span. Hence \(Q\) can only increase in semidefinite order and we may minimize over a compact set of finite-dimensional projections.

For fixed \(P\), \(\Delta_y\) is a quadratic form in \(B^{-1/2}y\) with matrix \(B^{1/2}A^{-1}B^{1/2}-I\). Its eigenvalues \(d_j\), in descending order, are those of \(A^{-1/2}(K-Q)A^{-1/2}\). For \(j\le s-r\) the leading \(j+r\) eigenvectors of \(K\) span a space meeting \(\ker Q\) in dimension at least \(j\). On that intersection
\[
 \frac{z^\top(K-Q)z}{z^\top Az}\ge\lambda_{j+r}\qquad(z\ne0).
\]
Hence \(d_j\ge\lambda_{j+r}\). A leading span attains these bounds with all remaining \(d_j=0\) and \(\mathcal C=c_r\), proving \eqref{eq:blind-budget}. For Gaussian data, coupling the diagonalized quadratic forms using the same independent squared normals gives the quantile assertion.

After observing \(y\), take the leading \(r-1\) directions and use the last dimension for the remaining component of \(u\), or any unused signal eigenvector if that component vanishes. The mean is exact. Since the last direction has Rayleigh quotient at least \(\lambda_s\) and no \(C_0\) cross terms with the others, \(F_y\le c_{r-1}-\phi(\lambda_s)\).

For the reverse inequality put the mean in the \emph{weakest} signal direction. Let \(C_0e_s=\lambda_se_s\), \(\|e_s\|=1\), and take \(u=h e_s\) with \(h^2\ge\phi(\lambda_r)-\phi(\lambda_s)\). This is realized by \(\bar y=h(I+TT^*)Te_s/\lambda_s\). Adding \(u\otimes u\) to \(\phi(C_0)\) raises its last positive eigenvalue to at least \(\phi(\lambda_r)\). The tail in \eqref{eq:augmented-tail} is now exactly \(\sum_{i=r}^{s-1}\phi(\lambda_i)\). Since \(y^\top B^{-1}y=h^2(1+\lambda_s)/\lambda_s\), the smallest such \(h^2\) gives the stated sufficient radius. At \(r=s\) the full span has loss zero.
\end{proof}

For a fixed span \(b\) controls the worst omitted mean. With an adaptive span the adversary can force the last dimension to carry covariance weight only \(\phi(\lambda_s)\). Thus when \(1\le r=r_{\rm cov}(\kappa)<s\), the extra scalar is necessary for some response precisely when \(c_{r-1}-\phi(\lambda_s)>2\kappa\). At rank zero the supremum over all responses is infinite for \(s>0\), and at rank \(s\) both orders give zero.

The freedom to form linear combinations matters. Even with a known eigenbasis, a response with large enough coordinates in every signal direction can force a selection from that basis to retain them all.

%% file: sections/points.tex
\section{The cost of point measurements}\label{sec:structured}

A point measurement must come from a dictionary. We take the training rows to be finitely many point observations from a two-output model with features at \(z=(x,t)\) of the form
\[
 \phi_R(z)=a(x)\otimes b_R(t),\qquad
 \phi_I(z)=a(x)\otimes b_I(t)
 \quad\text{in }\mathcal H_g\otimes\mathcal H_f .
\]
Here \(x\) denotes geometry and \(t\) frequency. Both components share the factor \(a(x)\), much as the outputs share centers in greedy interpolation with matrix-valued kernels \cite{wittwarhaasdonk2018}. A \emph{Free} design may take either component for one real scalar, whereas a \emph{Paired} design takes both at each selected site and pays two, even if one is redundant. We call the unrestricted class of Section~\ref{sec:adaptivity} \emph{Linear}.

At total tolerance \(\Kstar\le\kappa\), let \(r_{\rm free}\) be the minimum number of individual components and \(m_*\) the minimum number of complete sites. Both minima exist because all observed sites are available and together they suffice. By inclusion and by completing each selected component to a pair,
\begin{equation}
 r_{\rm cov}\le r_{\rm lin}\le r_{\rm free}\le 2m_*\le 2r_{\rm free}.
 \label{eq:free-kl-budget-chain}
\end{equation}
These counts are for noiseless inducing variables chosen with knowledge of \(y\).

\subsection{Geometry directions and physical sites}\label{sec:geometry}

Each site supplies at most one geometry direction. To count the directions in the mean, identify \(\mathcal H_g\otimes\mathcal H_f\) with Hilbert--Schmidt operators from \(\mathcal H_f\) to \(\mathcal H_g\) by letting \(a\otimes b\) act as \(h\mapsto a\ip{b}{h}\). The rank of the resulting operator \(U\) for \(u\) is its tensor rank.

The partial trace over frequency is characterized by \(\tr(W\tr_f D)=\tr((W\otimes I)D)\) for every bounded operator \(W\) on \(\mathcal H_g\). Applied to \(D_y\), this gives
\[
 D_y^g=\tr_f D_y=\tr_f\phi(C_0)+UU^* .
\]
For instance, if \(u=\sum_{j=1}^k s_j g_j\otimes f_j\) in orthonormal systems, the rank-one operator \(u\otimes u\) contributes \(k\) geometry eigenvalues \(s_j^2\) when the \(s_j\) are nonzero.

\begin{theorem}[Site bounds]\label{thm:response-sites}
For a design on at most \(m\) sites, with any mixture of individual components and pairs,
\begin{equation}
 2\Kstar(Q;y)\ge\Tail_m(D_y^g),\qquad
 \Delta_y(Q)\ge\Tail_m(UU^*)=\sum_{i>m}\sigma_i(U)^2 .
 \label{eq:response-site-tail}
\end{equation}
\end{theorem}
\begin{proof}
Let \(W\) project onto the selected geometry features. Then \(P\preceq W\otimes I\) and \(\rank W\le m\). In \eqref{eq:augmented-tail} use
\(\tr(PD_y)\le\tr((W\otimes I)D_y)=\tr(WD_y^g)\).
For the second inequality apply the same argument to \(u\otimes u\), using \(\Delta_y\ge\|(I-P)u\|^2\).
\end{proof}

The projection \(W\otimes I\) gives each selected geometry direction access to every frequency. To retain the scalar budget \(M\) as well, charge at most \(\tau\) per dimension and apply the geometry constraint to the excess. For any \(D\succeq0\) of finite rank and \(\tau\ge0\),
\[
 \tr(PD)\le M\tau+\tr\big((W\otimes I)(D-\tau I)_+\big).
\]
Writing \(\Top_m\) for the sum of the \(m\) largest eigenvalues gives the joint bound
\begin{equation}
 \tr((I-P)D)\ge J_{M,m}(D):=
 \tr D-\min_{\tau\ge0}\left\{M\tau+
 \Top_m\!\big(\tr_f(D-\tau I)_+\big)\right\}.
 \label{eq:joint-capacity}
\end{equation}
Setting \(\tau=0\) recovers the geometry tail, while replacing \(\Top_m\) by the full trace gives the rank tail. Thus \(J_{M,m}(D_y)\) is at least as strong as either test on \(D_y\). Applying the constraints separately gives another bound on \(2\Kstar\), namely \(J_{M,m}(\phi(C_0))+\Tail_m(UU^*)\). Either bound can be stronger (Appendix~\ref{sec:joint-capacity}).

To see what the separate bounds can miss, take diagonal scores in a product basis with two geometry rows and three frequency columns,
\[
 \phi(C_0):\ \begin{pmatrix}5&2&2\\3&1&1\end{pmatrix},
 \qquad
 D_y:\ \begin{pmatrix}5&2&2\\4&1&1\end{pmatrix}.
\]
The mean is the basis vector in the bottom left corner. To realize the scores, take \(C_0\) diagonal with entries obtained by inverting \(\phi\), \(T=C_0^{1/2}\) and \(T^*\bar y=Ru\). With \(M=2\) and \(m=1\), both the rank and the geometry tail of \(D_y\) equal six, while the separate mean tail vanishes. At \(\tau=2\), \eqref{eq:joint-capacity} allows capture of at most \(4+\max(3,2)=7\). The first two coordinates in the top row attain seven in the relaxation, with or without the mean. Thus the joint covariance bound plus the mean tail is \(14-7=7\), whereas the joint bound on \(D_y\) is \(15-7=8\).

On a product grid the joint bound reduces to a selection rule. Let \(C_0\) have eigenvectors \(g_i\otimes f_j\) with eigenvalues \(\gamma_i\eta_j\), where \(\gamma_i\) decrease with \(i\), and put \(s_{ij}=\phi(\gamma_i\eta_j)\). Then
\begin{equation}
 J_{M,m}(\phi(C_0))=\sum_{i,j}s_{ij}
      -\Top_M\{s_{ij}:i\le m\}.
 \label{eq:product-cut}
\end{equation}
In each frequency mode keep just the first \(m\) geometry scores, then take the best \(M\) scores overall. Indeed, the eigenvalues of the partial trace in \eqref{eq:joint-capacity} are \(\sum_j(s_{ij}-\tau)_+\), still in decreasing order. Minimizing over \(\tau\) cuts the retained list at its \(M\)th score, or at zero if the list is shorter.

Without a product grid, a few frequency directions can give an inexpensive lower bound. For any finite orthonormal family \(f_j\), let \(C_j\) be the compression of \(C_0\) to the observed geometry span tensored with \(f_j\). Then
\begin{equation}
 J_{M,m}(\phi(C_0))\ge\Tail_m\!\big(\tr_f\phi(C_0)\big)
              \ge\sum_j\Tail_m\!\big(\phi(C_j)\big).
 \label{eq:slice-order}
\end{equation}
For the second inequality, remove the leading \(m\) directions of \(\tr_f\phi(C_0)\) from the geometry span and diagonalize the compression of each \(C_j\) to the remaining directions. On each resulting unit vector \(e\), Jensen's inequality gives \(\ip{e}{\phi(C_0)e}\ge\phi(\ip{e}{C_0e})\). By interlacing, the compressed eigenvalues dominate those of \(C_j\) after the first \(m\). Summing over the orthogonal slices proves the claim. This last bound needs only small matrices, at the cost of losing both the common choice of geometry directions and the total rank constraint.

Even the exact singular values of \(U\) say little about the cost of a single geometry direction. If \(u=a\otimes b\), the second tail in \eqref{eq:response-site-tail} vanishes at \(m=1\), yet \(a\) itself may require a long linear combination of sections \(a(x)\).

\subsection{A frequency response model}\label{sec:model}

For the real and imaginary parts of a frequency response, the signed half-plane \Szego{} kernel of Bect et al.~\cite[Theorems~2.4 and 2.15]{bect2024} gives a concrete pair of features. For \(\alpha>0\), \(c=2\alpha\), use the two functions on \(r\ge0\)
\begin{equation}
 b_R(t)(r)=e^{-\alpha r}\cos(tr),\qquad
 b_I(t)(r)=-e^{-\alpha r}\sin(tr)
 \label{eq:real-frequency}
\end{equation}
in real \(L^2\). Combining them as \(b_R+i b_I\), with complex inner product linear in the first argument, gives
\begin{equation}
 k_f(t,t')=\int_0^\infty e^{-cr-i(t-t')r}\,dr
            =\frac{1}{c+i(t-t')},\qquad V=c^{-1}.
 \label{eq:auto-preliminaries-01}
\end{equation}
Let \(g(x,x')=\ip{a(x)}{a(x')}\) be a real geometry kernel. The resulting improper complex Gaussian process has covariance \(C=g(x,x')k_f(t,t')\) and pseudo-covariance \(\widetilde C=g(x,x')k_f(t,-t')\). Its real block covariance is
\begin{equation}
 K(z,z')=\tfrac12
 \begin{pmatrix}
 \Re(C+\widetilde C)&\Im(\widetilde C-C)\\
 \Im(C+\widetilde C)&\Re(C-\widetilde C)
 \end{pmatrix}.
 \label{eq:blocks}
\end{equation}
In modeling a scattering parameter, Ullrick et al.~\cite[Eq.~(4)]{ullrick2024} scale the physical frequency \(f\) with geometry, and Lindemans et al.~\cite[Eqs.~(17)--(18)]{lindemans2025sbo} also allow shifts. We use transformed frequency \(t\), for instance \(t=2\pi f\) or, in our numerical models,
\begin{equation}
 t=2\pi f\,\operatorname{softplus}(1+\gamma^\top x).
 \label{eq:auto-preliminaries-06}
\end{equation}
With an odd frequency map and a conjugate-compatible mean, the signed covariance and pseudo-covariance encode conjugate symmetry. In \eqref{eq:real-frequency} the first function is even in \(t\) and the second odd. Conditioning or projecting onto individual real-linear scalar components preserves these identities. Although a simulation supplies the components together, a surrogate can therefore place their inducing variables separately. Even on a rectangular grid in \((x,f)\), the transformed inputs need no longer follow a product law.

\subsection{The number of sections in a mean}\label{sec:mean-support}
The full solve represents the mean by kernel sections at the observed sites. A shorter representation might use entirely different sites.
\begin{theorem}[Support of the full solve]\label{thm:mean-support}
Use \eqref{eq:blocks} with a stationary geometry kernel on \(\R^d\) whose spectral measure has a density bounded below almost everywhere by a positive constant on some nonempty open box. Observe both components at \(n\) distinct sites \((x_i,t_i)\), \(t_i>0\). Allow inducing sites anywhere in the same model, including all observed sites. For \(y\ne0\), put \(\beta=B^{-1}y\) and
\[
 h=\#\{(i,b):\beta_{ib}\ne0\},\qquad
 k=\#\{i:(\beta_{iR},\beta_{iI})\ne(0,0)\}.
\]
For every sufficiently small \(\delta\ge0\), the minimum real-scalar costs of attaining \(\Delta_y\le\delta\) in Linear, Free and Paired are, respectively,
\begin{equation}
                    (1,h,2k).
 \label{eq:mean-cost}
\end{equation}
The same eventual costs hold for the largest squared standardized mean error over the \(2n\) training components.
\end{theorem}

\begin{proof}
The full mean is \(u=\sum_{i,b}\beta_{ib}\phi_b(x_i,t_i)\). We need a positive distance from this vector to \emph{all} cheaper point spans. Linear independence for each fixed list would leave open the possibility of approximating \(u\) with colliding sites and diverging coefficients.

Restrict the Fourier features of \(g\) to a bounded box where the spectral density is bounded away from zero and the frequency features to \(0<r<1\). After division by \(e^{-\alpha r}\), convergence in feature norm implies unweighted \(L^2\) convergence there. The rows become
\[
 e^{2\pi i x\cdot\xi}\cos(tr),\qquad -e^{2\pi i x\cdot\xi}\sin(tr).
\]
They are joint eigenfunctions of the commuting differential operators
\[
 D=\big((2\pi i)^{-1}\partial_{\xi_1},\ldots,(2\pi i)^{-1}\partial_{\xi_d},
       -\partial_r^2\big)
 \quad\text{with eigenvalue vector }\ z=(x,t^2).
\]
Changing signs lets us take all inducing frequencies nonnegative. To isolate one observed site at a time, we use polynomial annihilation \cite{peterplonka2013}, allowing the polynomial to vary along an approximating sequence.

Suppose combinations of fewer than \(h\) Free rows or fewer than \(k\) pairs converge to \(u\). Pass to a subsequence with fixed counts and labels along which each inducing eigenvalue vector converges or escapes to infinity. For an active target \(z_i=(x_i,t_i^2)\), let \(E\) at each step consist of the other observed eigenvalue vectors and the current inducing vectors in groups converging elsewhere or escaping. After discarding finitely many steps, all members of \(E\) stay a fixed distance from \(z_i\). The polynomial
\[
 a_E(w)=\prod_{z'\in E}
 \left(1-\frac{\ip{w-z_i}{z'-z_i}}{\|z'-z_i\|^2}\right)
\]
equals one at \(z_i\) and vanishes on \(E\). Its degree and coefficients stay bounded since the eliminated vectors stay away from \(z_i\). Applying \(a_E(D)\) to the error preserves convergence to zero against each smooth test function compactly supported in the box and interval, since integration by parts places all derivatives on the test function with uniformly bounded \(L^2\) norm.

In the target only the combination at \(z_i\) survives. It is nonzero by independence of the sine and cosine at \(t_i>0\), so at least one inducing site must approach \(z_i\). If a single inducing row survives, testing against a function with nonzero pairing with the limiting row forces its effective coefficient to converge. That row cannot produce a mixture with both coefficients nonzero. Counting over disjoint groups requires at least \(h\) components and \(k\) sites.

Even if an arbitrary linear combination of the two components at one site counts as one measurement, exactly \(k\) such measurements suffice and fewer cannot approach the mean.

The same isolation shows \(u\ne0\). Since \(R\succeq I\), the positive distances just proved give positive lower bounds on \(\Delta_y\). The active rows, their pair completions and the one linear feature \(u\) all give zero error.

Finally, let \(d_X\) be the exact minus the optimal sparse mean at the training components. Their exact latent variances \(V_{ii}\) are positive. Since
\begin{equation}
 d_X=(KB^{-1}-QA^{-1})y=v(A^{-1}-B^{-1})y,\qquad
 v\Delta_y=y^\top d_X ,
 \label{eq:training-delta}
\end{equation}
the triangle inequality and Corollary~\ref{thm:mean} give
\begin{equation}
 \frac{v^2\Delta_y^2}{\big(\sum_i |y_i|\sqrt{V_{ii}}\big)^2}
 \le\max_i\frac{|d_{X,i}|^2}{V_{ii}}\le\Delta_y .
 \label{eq:training-sandwich}
\end{equation}
For the fixed data these errors vanish together.
\end{proof}

For \(y\sim\mathcal N(0,B)\), \(\beta\) has a density, so the eventual costs are \(1,N,N\) almost surely. The threshold can depend on the entire sample. This leaves the budget at a prescribed positive KL tolerance open.

\subsection{Exact costs at a fixed posterior tolerance}\label{sec:exact-cost}

At fixed tolerance the selected sites must also account for the covariance. Consider the nonperiodic radial Mat\'ern-\(5/2\) kernel on \(\R^d\),
\begin{equation}
 g(x,x')=s_g(1+a\rho+a^2\rho^2/3)e^{-a\rho},
 \qquad \rho=\|x-x'\|,\quad a,s_g>0 .
 \label{eq:scalar-gap-matern}
\end{equation}
In a small box near zero frequency, one real row captures almost the entire covariance. By Theorem~\ref{thm:mean-support}, even here we can scale the mean until every active component is needed.

\newpage
\begin{theorem}[Minimum budgets on a fixed observation set]\label{thm:fixed-budget-separation}
Take \(d=1\), \(a=s_g=c=v=1\) in \eqref{eq:blocks} and \eqref{eq:scalar-gap-matern}. Observe both outputs at any \(n\ge2\) distinct sites
\[
 (x_i,t_i)\in[0,1/10]\times[1/40,1/20].
\]
Allow all observed sites and any additional physical sites of the same kernel. At \(\kappa=0.01N\), \(N=2n\), the covariance budget is one. The exact costs \((r_{\rm lin},r_{\rm free},2m_*)\) equal
\begin{equation}
 \begin{cases}
 (1,1,2) & \text{in a neighborhood of zero},\\
 (2,h,2k) & \text{on a nonempty open set for each }2\le k\le n,\ k\le h\le2k .
 \end{cases}
 \label{eq:exact-budgets}
\end{equation}
If all observed frequencies coincide, both endpoints \(h=k\) and \(h=2k\) can be attained with a mean of tensor rank one.
\end{theorem}
\begin{proof}
Write \(h_i=\phi_R(x_i,t_i)\). Each pair contributes one to \(\tr C_0=n\). The derivative of \(g\) as a function of distance is \(-\rho(1+\rho)e^{-\rho}/3\), so \(g\ge 1-\rho^2/6\). The real frequency inner product averages \((1+(t_i\pm t_j)^2)^{-1}\) over the two signs. Thus
\[
 \ip{h_i}{h_j}\ge (1-1/600)\,100/101>0.98,\qquad \|h_i\|\le1.
\]
Summing squared overlaps shows that each normalized real row has Rayleigh quotient above \(0.96n\), leaving residual trace and hence covariance loss below \(0.04n=2\kappa\). The leading eigenvalue \(\lambda_1>0.96n\) satisfies \(\phi(\lambda_1)>2\kappa\), so the empty span fails. This proves the claim near zero by continuity. Since the remaining eigenvalues sum to less than \(0.04n\), the leading unit eigenvector \(e\) is unique up to sign and has nonzero overlap with each \(h_i\).

For the other budgets we want the mean to lie outside the leading eigenspace. Fix \(k,h\), take \(q_i=h_i\) at the first \(k\) sites and add \(\gamma\phi_I(x_i,t_i)\) to exactly \(h-k\) of them, with the same nonzero \(\gamma\) small enough to keep every overlap with \(e\) nonzero. Choose coefficients by
\[
 u_0=\sum_{i=1}^k d_i q_i,\qquad
 d_i\ip{q_i}{e}=1\ (i<k),\qquad d_k\ip{q_k}{e}=1-k .
\]
Then \(u_0\perp e\). If \(\beta_0\) is the vector of these \(h\) active scalar coefficients, padded with zeros, \(y=sB\beta_0\) gives \(u=su_0\).

Since the Mat\'ern density is strictly positive by \eqref{eq:scalar-gap-transfer-1}, Theorem~\ref{thm:mean-support} gives a positive infimum of \(\Delta_y\) at \(s=1\) below \(h\) components or \(k\) pairs. These infima grow as \(s^2\). The active rows and their pair completions still give zero mean error and contain a real row, proving both point budgets for large \(s\). For the linear budget, observe that
\[
 D_y\succeq \phi(\lambda_1)e\otimes e+s^2u_0\otimes u_0 .
\]
Two orthogonal directions carry weights above \(2\kappa\), so \eqref{eq:augmented-tail} rules out rank one and \(\operatorname{span}\{e,u_0\}\) suffices.

All inequalities needed for feasibility and exclusion are strict. The lower bounds persist by continuity of the rank tail and of distance to a union of spans in the \(R\)-norm, and the exhibited designs remain feasible by continuity. At a common frequency the \(q_i\) share one frequency factor at either endpoint, so \(u_0\) has tensor rank one. Tensor rank and coefficient support need not persist on the open set.
\end{proof}

\subsection{Direction, amplitude and probability}\label{sec:equal-energy}

The multiplier \(s\) can be large. To isolate the effect of direction, fix both terms of the mean energy
\(\|u\|_R^2=\|y\|^2/v-y^\top B^{-1}y\).

\begin{theorem}[Equal response energies]\label{thm:equal-energy}
Keep the kernel and box of Theorem~\ref{thm:fixed-budget-separation}, choosing \(s_g=1\) or \(1/32\). For every integer \(L\ge1\) there is a finite observation set with distinct geometries and distinct frequencies and two responses satisfying
\begin{equation}
 \|y_0\|^2=\|y_1\|^2=3N/2,\qquad
 y_0^\top B^{-1}y_0=y_1^\top B^{-1}y_1=N .
 \label{eq:equal-energies}
\end{equation}
At \(\kappa=0.01N\), \(y_0\) has costs \((1,1,2)\). For \(y_1\), even \(L\) arbitrary sites are insufficient. Its minimum linear cost is two if \(s_g=1\) and one if \(s_g=1/32\).
\end{theorem}

At unit amplitude both energies equal their expectations under the model. At the smaller amplitude the two responses even have the same linear budget.

\begin{proof}
With \(v=1\), put \(\xi=B^{-1/2}y\). The constraints become
\[
       \|\xi\|^2=N,\qquad \ip{\xi}{TT^*\xi}=N/2.
\]
The empty design therefore has mean loss \(N/2>2\kappa\). To vary the number of geometry directions while matching both energies, we start with a product grid with duplicated observations and perturb it at the end to obtain distinct coordinates.

Set \(k=2L\). On a sufficiently fine grid we can find orthonormal eigenvectors
\[
 h_{j,\pm}=g_{j,\pm}\otimes f_j,\qquad C_0h_{j,\pm}=\lambda_{j,\pm}h_{j,\pm},
 \qquad 1/4<\lambda_{j,-}<1/2<\lambda_{j,+}<1 ,
\]
where the \(k\) frequency vectors and the \(2k\) geometry vectors are separately orthonormal. This uses the \(i^{-6}\) geometry spectrum (Appendix~\ref{app:energy-proof}).

The vectors \(\ell_{j,\pm}=Th_{j,\pm}/\sqrt{\lambda_{j,\pm}}\) are orthonormal in observation space. Take
\[
 \xi(p)=\sqrt{N/k}\sum_{j=1}^k
    \big(\sqrt{1-p}\,\ell_{j,-}+\sqrt p\,\ell_{j,+}\big),\qquad 0\le p\le1.
\]
The norm is \(\sqrt N\) for every \(p\), and the second quadratic form crosses \(N/2\). The mean \(u=T^*B^{-1/2}\xi(p)\) has orthogonal columns \(Uf_j\), each satisfying
\[
 \|Uf_j\|^2=\frac Nk\left((1-p)\frac{\lambda_{j,-}}{1+\lambda_{j,-}}
                 +p\frac{\lambda_{j,+}}{1+\lambda_{j,+}}\right)>\frac{N}{5k}.
\]
Thus \(\Tail_L(UU^*)>N/10>2\kappa\). At unit amplitude \(u\) is orthogonal to the leading covariance direction, whose eigenvalue exceeds \(0.96n\). As in Theorem~\ref{thm:fixed-budget-separation}, the augmented tail excludes one linear measurement and two suffice. At amplitude \(1/32\), \(\tr C_0=N/64<2\kappa\), so \(u\) alone suffices.

For the other response we can vary the energy without changing the mean direction. Let \(e\) select a single real observation and \(d\) be a unit difference of two other identical coordinates, so \(T^*d=0\) and \(d\perp e\). Put
\[
 z=e+td,\qquad y(t)=\frac{\sqrt N\,Bz}{\sqrt{z^\top Bz}} .
\]
The Mahalanobis constraint is automatic. The mean is proportional to \(T^*e\), whose span passes strictly by the real-row estimate or the trace bound above. At \(t=0\), \(\|y(t)\|^2/N>3/2\) for sufficiently large \(n\), since \(\|Ke\|^2\ge n(0.98s_g)^2\) and \(e^\top Be\le1+s_g\). Since the ratio tends to one as \(t\to\infty\), it falls below \(3/2\) at some finite endpoint.

On both compact paths the endpoints strictly bracket the required energy and all budget comparisons have strict margins. These properties survive a small perturbation of the grid (Appendix~\ref{app:energy-proof}), after which we solve the scalar energy constraint again on each path.
\end{proof}

Matching the energies says little about how often such directions occur. For \(y\sim\mathcal N(0,B)\), fixed \(v>0\) and fixed positive tolerance per observation, the paired budget is bounded in probability uniformly in sample size whenever the observed feature pairs lie in a common totally bounded set. Indeed, take one observed pair per occupied ball of radius \(\eta\) in a finite cover. The residual trace is at most \(4n\eta^2\), and for this fixed design
\[
 \mathbb E\,\Delta_y=\tr(A^{-1}(K-Q))\le\tr(K-Q)/v,\qquad
 \mathbb E\,\Kstar/N\le 2\eta^2/v .
\]
Taking \(\eta\) small and applying Markov's inequality gives the assertion. On an expanding domain the conclusion can fail. Proposition~\ref{prop:typical} gives an example where one linear measurement suffices and more than \(n/5\) sites are necessary with probability tending to one.

%% file: sections/prior.tex
\section{Spectra and the cost of sampling under the prior}\label{sec:c1}

To reconstruct the process itself, we measure the prior variance left after observing the inducing variables. Integrated against a finite Borel measure \(\mu\) on the input domain \(X\), it is
\begin{equation}
 J_\mu(P)=\int_X\sum_{b=R,I}\|(I-P)\phi_b(z)\|^2\,d\mu(z)
          =\tr((I-P)\Sigma_\mu),\qquad
 \Sigma_\mu=\int_X\sum_b\phi_b(z)\otimes\phi_b(z)\,d\mu(z).
 \label{eq:auto-preliminaries-05}
\end{equation}
Assume strongly measurable rows with \(\int_X Vg(x,x)\,d\mu<\infty\). For \(n\) equally weighted complete records, set \(J=J_{\mu_n}(P)=\tr(K-Q)/n\). Then
\begin{equation}
 \tfrac12\phi\!\left(\frac{J}{2v}\right)
 \le\frac{\Kstar(Q;y)}N-\frac{\Delta_y(Q)}{2N}
 \le\frac{J}{4v}.
 \label{eq:empirical-C}
\end{equation}
Indeed, with \(E=K-Q\), the covariance loss is \(\tr E/v-\log\det(I+A^{-1/2}EA^{-1/2})\). Dropping the logarithm gives the upper bound, while replacing it by \(N\log(1+\tr E/(Nv))\) gives the lower bound \cite{artemev2021}. The prior weights modes by variance. Even at \(y=0\), the posterior discounts weak modes through \(\phi\).

Write \(r_\mu,s_\mu,2m_\mu\) for the minimum real-scalar costs of achieving \(J_\mu\le\epsilon\) in Linear, Free and Paired. We allow the inducing domain to extend beyond the support of \(\mu\). As in \eqref{eq:free-kl-budget-chain},
\begin{equation}
 r_\mu\le s_\mu\le 2m_\mu\le 2s_\mu,\qquad
 r_\mu=\min\{r:\Tail_r(\Sigma_\mu)\le\epsilon\}.
 \label{eq:free-scalar-residual-budget}
\end{equation}
\subsection{From spectra to point designs}

For the three geometry kernels in Table~\ref{tab:kernel-budget}, the best unrestricted span and the best paired design require the same asymptotic order of scalars.
A standard volume sampling argument \cite{deshpande2006,chen2022} turns a spectral tail bound into a point design. Write \(T_r\) for the tail of the Gram spectrum after the first \(r\) eigenvalues.

\begin{lemma}[Volume-sampling point budget]\label{lem:dpp}
For a finite positive semidefinite real Gram matrix, there exists a set
of at most \(2r\) scalar indices with residual trace at most \(2T_r\).
Completing every selected scalar index to its physical pair gives at most
\(2r\) physical locations with the same error bound.
\end{lemma}
\begin{proof}
If the matrix rank is below the desired cardinality, select a row basis.
Otherwise choose a \(k\)-element principal set, \(k=2r\), with probability
proportional to its determinant. Let \(e_k\) denote the \(k\)-th elementary
symmetric sum of the eigenvalues. The principal-minor formula and the
Schur determinant identity give
\begin{equation}
 \mathbb E[\tr E_S]=(k+1)e_{k+1}/e_k .
\label{eq:auto-appendix-08}
\end{equation}
Each \((k+1)\)-element index set contains at least \(k+1-r\) indices outside
the leading \(r\). Deleting one of those indices and summing the products
gives \((k+1-r)e_{k+1}\le T_re_k\). Thus at least one positive-weight
set attains error at most \((k+1)T_r/(k+1-r)\le2T_r\).
Pair completion cannot increase the residual.
\end{proof}

\begin{table}[!htbp]
\centering
\caption{Common order of the prior budgets \(r_\mu,s_\mu,2m_\mu\) as \(\epsilon\downarrow0\).}
\label{tab:kernel-budget}
\begin{tabular}{@{}lll@{}}
\toprule
Geometry & Common order & Input assumption\\
\midrule
Radial Mat\'ern-\(5/2\) & \(\Theta(\epsilon^{-d/5})\) & Uniform box marginal, bounded \(t\)\\
Gaussian (RBF) & \(\Theta(L^{d+1}/(\log L)^d)\) & Compact domain, product subbox\\
Rational quadratic (RQ) & \(\Theta(L^{d+1})\) & Compact domain, product subbox\\
\bottomrule
\end{tabular}
\TableNote{Fixed kernels and law, \(L=\log(1/\epsilon)\), \(d\ge1\), transformed frequency \(t\). For Mat\'ern use admissible points on \([0,1]^d\) times the band. For RBF and RQ the maps are continuous and the law dominates a positive multiple of Lebesgue measure on a full-dimensional product subbox (Theorems~\ref{thm:matern}--\ref{thm:rq}).}
\end{table}

For continuous features on compact domains, \emph{all} projection residuals share a modulus of continuity. A single quadrature rule can therefore evaluate the spectral trial and transfer the selected design back to \(\mu\) with arbitrarily small additive slack (Lemma~\ref{lem:transfer}). Related approaches use continuous volume sampling and kernel quadrature \cite{belhadji2020,hayakawa2023}.

The rates in Table~\ref{tab:kernel-budget} depend on the speed of approximation in frequency. Projecting the scalar complex frequency feature onto sections at distinct \(u_1,\ldots,u_j\) leaves squared residual
\begin{equation}
 V\prod_{\ell=1}^j\frac{(t-u_\ell)^2}{c^2+(t-u_\ell)^2}.
 \label{eq:auto-c1-02}
\end{equation}
By a Schur complement, each new node contributes one factor, giving geometric decay on a bounded band. The sharp scalar spectral rate on an interval \(I\) with density bounded below is \(\log\lambda_j\sim-2W_Ij\), where \(W_I\) is the Green energy in \eqref{eq:auto-appendix-04}. For the paired covariance we average the frequency law with its reflection, so a uniform band \([0,W]\) gives the interval \([-W,W]\).

For Mat\'ern geometry we can absorb the frequency cost by using fewer nodes on finer grids. Nested grids of size \(O(2^{dj})\) give squared geometry error \(O(2^{-5j})\). On orthogonal layer \(j\) use \(a(J-j)+1\) nodes, choosing a fixed integer \(a\) so the geometric decay factor \(q\) satisfies \(q^a<2^{-5}\). Then
\[
 \sum_{j=0}^J 2^{dj}\big(a(J-j)+1\big)=O(2^{dJ}),\qquad
 2^{-5J}+\sum_{j=0}^J2^{-5j}q^{a(J-j)}=O(2^{-5J}).
\]
One frequency direction with uniformly positive squared overlap with the pair gives the matching lower order even under coupling. For analytic kernels both factors enter the leading order (Appendix~\ref{app:rate-proofs}).

\subsection{Two strict comparisons}\label{sec:scalar-gap}\label{sec:direct-gap}

The common orders can conceal a strict gap between linear information and points. Take the nonperiodic Mat\'ern kernel \eqref{eq:scalar-gap-matern} with uniform geometry on \([0,1]^d\) and independent uniform frequency on \((0,2\alpha\rho]\). Put \(b=1+5/d\). If the geometry eigenvalues are asymptotic to \(A_g j^{-b}\) and the paired frequency eigenvalues are \(\eta_i\), the product tail satisfies
\[
 \Tail_r(\Sigma_\mu)\sim
     \frac{A_g}{b-1}\left(\sum_i\eta_i^{1/b}\right)^b r^{1-b}.
\]
Such asymptotics follow by counting products of eigenvalues \cite{karolnazarov2014,rastegaev2018}. Point evaluations mix Fourier modes. Any point span that puts enough weight on the leading modes must also put weight on a distant set of modes, even when exterior sites are allowed. For a sufficiently small fixed \(\rho>0\), Theorem~\ref{thm:scalar-gap} gives an explicit \(\gamma>0\) such that, for all sufficiently large \(r\),
\[
 J_\mu(P)\ge(1+\gamma)\Tail_r(\Sigma_\mu)
 \quad\text{for every selection of \(r\) individual rows}.
\]
Inverting the tail yields \(\liminf_{\epsilon\downarrow0}s_\mu(\epsilon)/r_\mu(\epsilon)\ge(1+\gamma)^{d/5}>1\).

Now require the two outputs to share sites. Near zero frequency the imaginary row is small, but a noiseless row can be rescaled at no cost. What limits a pair is that it supplies only one geometry direction.

\begin{theorem}[Cost of colocation]\label{thm:pair-free}
Fix \(d\ge1\), the nonperiodic radial Mat\'ern-\(5/2\) kernel \eqref{eq:scalar-gap-matern} and the signed \Szego{} factor \eqref{eq:auto-preliminaries-01}. Let the joint probability law have uniform geometry marginal on \([0,1]^d\) and \(|t|\le W\) almost surely. Assume strongly measurable, essentially bounded observed rows. Allow the positive-frequency sites used in Appendix~\ref{app:direct-gap}, including real anchors at \(W/2\) on a near-minimizing geometry list (possibly exterior), inserted box points and correction grids.

There exist \(W_0,\epsilon_0>0\) and \(m_0\), depending only on the fixed model, such that for \(0<W\le W_0\) and \(m\ge m_0\), every design on at most \(m\) paired sites admits a strictly better Free design using at most \(m+2\lfloor m/4\rfloor\) scalars at frequencies in \((0,W]\). For \(0<\epsilon<\epsilon_0\),
\[
                     2m_\mu(\epsilon)\ge\tfrac43 s_\mu(\epsilon).
\]
\end{theorem}

\begin{corollary}[Joint narrow-band limit]\label{cor:pair-free-near-two}
Under the same assumptions, let both point classes use the same domain containing \(\R^d\times(0,W]\). Uniformly in the coupling of geometry and frequency, for sufficiently small \(W,\epsilon>0\) the minima are finite and positive and
\[
 0\le 2-\frac{2m_\mu(\epsilon)}{s_\mu(\epsilon)}
 \le C\big[(W/\alpha)^{2d/(d+5)}+\epsilon^{d/5}\big].
\]
\end{corollary}

Let \(G(m)\) be the infimum of the integrated geometry residual over \(m\) sites, and set \(p=5/d\). Even granting the paired design every frequency direction at each of its geometries leaves residual at least \(VG(m)\). Starting with one real row at each of \(m\) nearly optimal geometries, a Free design can spend \(k\) further rows on new geometries and \(k\) on frequency corrections. The insertion and interpolation estimates of Appendix~\ref{app:direct-gap} give, for \(k_0\le k\le m\) with \(k_0,b,H\) fixed,
\[
 J_{\rm free}\le VG(m)-bkm^{-1-p}
          + H\frac{W^2}{W^2+\alpha^2}k^{-p}.
\]
The negative term measures the gain from inserting geometries and the positive term the error left by the frequency corrections. At \(k=\lfloor m/4\rfloor\) the gain dominates for small \(W\). Balancing the two terms instead makes \(k/m\) of order \((W/\alpha)^{2/(1+p)}\) up to rounding by \(O(1/m)\), giving the exponent in the corollary.

For a finite example take \(d=1\), \(a=\sqrt{80}\) and \(s_g=c=1\), with uniform geometry and independent uniform frequency on \([W/4,W]\) for \(W=1/200\). At \(\epsilon=10^{-3}\) the minimum scalar counts satisfy
\[
 r_\mu=10,\qquad 10\le s_\mu\le11,\qquad 20\le 2m_\mu\le22 .
\]
A lower bound on the continuous geometry tail after nine modes and a feasible eleven-row design give a pairing ratio of at least \(20/11\) (Appendix~\ref{app:continuous}). On a finite grid, the first tested crossings occur at 10, 12 and 24 scalars (Table~\ref{tab:prior-band}).

In Corollary~\ref{cor:pair-free-near-two} both \(W\) and \(\epsilon\) tend to zero. With a fixed sample and only observed sites available, the budget eventually saturates. When the sample grows with the required accuracy, uniform control of the empirical residuals recovers the rates in Table~\ref{tab:kernel-budget} for the two analytic kernels (Theorem~\ref{thm:joint}).

%% file: sections/evidence.tex
\section{Numerical evidence}\label{sec:evidence}\label{sec:evaluation-protocol}

A full-wave simulation of a four-port interconnect returns the real and imaginary components of each response together. We vary the conductor width, gap and size to generate different geometries. At each geometry, symmetry averaging of the simulated scattering matrix gives six complex channels sampled at 600 frequencies from \(0.1\) to \(60\)~GHz. We fit one model of the form \eqref{eq:blocks} per channel, so a single geometry contributes 1,200 real observations to each fit. The \(O(N^3)\) time and \(O(N^2)\) memory of dense Gaussian conditioning motivate sparse approximations and minibatch training \cite{titsias2009,hensman2013}.

We report \(\Kstar/N\) in nats per real observation and assess predictions by complex RMSE and joint negative log predictive density (NLPD) in nats per complex observation. Both external cohorts, of 253 and 128 geometries, were already available when we designed the comparisons.

To isolate the effect of point selection, we first hold the entire GP fixed, including the mean, noise and normalization. These frozen models use normalization from all 126 development geometries and a shared scalar intercept fitted on positive frequencies, which need not extend with conjugate symmetry. The independently trained models use a real-only intercept and training-only normalization (Appendix~\ref{app:diagnostic}).

\subsection{Using the response to select points}\label{sec:matched-free-pairs}

Each of six Mat\'ern--\Szego{} models has \(N=121{,}200\) observations at 101 training geometries. Sampling one frequency in each of 16 strata at every geometry gives a common dictionary of 1,616 sites. Starting from the empty set, we add one component (Free) or one pair (Paired) at a time until the design contains 2,000 real scalars. All 36 designs use independent inducing jitter \(10^{-6}\).

We compare three greedy rules, named for the objective minimized at each step,
\[
 \begin{array}{lll}
  \text{Trace} & \tr(K-Q), & \text{residual prior variance},\\
  \text{Masked VFE} & \mathcal C(P), & \text{covariance loss},\\
  \text{Observed VFE} & \mathcal C(P)+\Delta_y(Q), & \text{twice the posterior KL}.
 \end{array}
\]
The last two rules maximize variational free energy (VFE) with the centered response set to zero or left intact. Target-dependent selection is familiar in greedy kernel approximation \cite{wenzel2023,santinkarvonen2022} and has been studied in GP regression through sequential knot selection \cite{garton2020knots}, probabilistic inclusion \cite{uhrenholt2021inducing} and VFE pivots \cite{schaub2026vfe}.

To compare the rules at a single step, suppose a scalar candidate increases \(Q\) by \(bb^\top\). The gain in twice the VFE is
\begin{equation}
 \frac{\|b\|^2}{v}
   -\log(1+b^\top A^{-1}b)
   +\frac{(b^\top A^{-1}y)^2}{1+b^\top A^{-1}b}.
 \label{eq:gain-scalar}
\end{equation}
This follows from the determinant lemma and a rank-one inverse update \cite{cao2015cholqr,schaub2026vfe}. Trace uses the first term alone and masked VFE the first two. The third rewards alignment with the current solve. The analogous pair update is \eqref{eq:c2-pair-gain}.

Masking removes the explicit use of \(y\) during selection but retains the fitted parameters, so it differs from choosing a span in advance in Theorem~\ref{thm:adaptivity}. We score every design on the observed response.

For each family \(a=P,F\) and rule \(b=t,0,y\) in the order above, write \(D_{a,b}\) for the resulting \(\Kstar/N\) and set
\[
 G_b=D_{P,b}-D_{F,b},\qquad R_a=D_{a,0}-D_{a,y}.
\]
Positive \(G_b\) favors Free and positive \(R_a\) favors using the response. Although Free can reproduce every Paired design, the sign of \(G_b\) under greedy selection depends on the rule.

\newpage
\begin{table}[!htbp]\centering\small
\caption{Differences in optimized KL on a common dictionary (\(10^{-3}\) nats per real observation).}\label{tab:e25-mask}
\setlength{\tabcolsep}{4pt}
\begin{tabular}{@{}lccccc@{}}\toprule
&\multicolumn{3}{c}{Paired minus Free}&\multicolumn{2}{c}{Masked minus observed VFE}\\
\cmidrule(lr){2-4}\cmidrule(l){5-6}
Channel & \(G_t\) & \(G_0\) & \(G_y\) & \(R_P\) & \(R_F\)\\\midrule
\input{tables/selection_rows.tex} 
\bottomrule\end{tabular}
\end{table}

We can resolve the difference between two KL values more accurately than either value alone. For designs 1 and 2 the full-model terms cancel, leaving
\[
 2(\mathcal K_{*,1}-\mathcal K_{*,2})
 =\frac{\tr(Q_2-Q_1)}{v}+\log\frac{\det A_1}{\det A_2}
   +y^\top(A_1^{-1}-A_2^{-1})y .
\]
The intervals in Table~\ref{tab:e25-mask} enclose differences between the selected designs, with cancellation before rounding as in \eqref{eq:matched-kl-difference}.

Trace selection leaves less prior variance with Paired on every channel, yet its KL favors Paired on only four. The two exceptions, S12 and S14, are large enough to reverse the average. Masked VFE favors Paired on all six. Observed VFE favors Free on all six.

Within each family, using \(y\) increases the covariance loss on every channel, but the reduction in \(\Delta_y\) more than pays for the increase in all twelve comparisons. For instance, in the units of Table~\ref{tab:e25-mask}, Paired on S24 gives
\[
 \underbrace{[4.791,4.823]}_{\text{decrease from the mean}}
      -\underbrace{[1.879,1.886]}_{\text{increase from covariance}}
     \quad\text{for a net gain of about }2.93 .
\]
Both contributions to \(\Kstar/N\) include the factor \(1/2\) in \eqref{eq:dec02-collapse} (Table~\ref{tab:components}). Trace selection likewise gives smaller covariance loss and larger KL than observed VFE in all twelve comparisons. At this budget, on each channel,
\[
                   R_F>R_P>2G_y>0.
\]
The first inequality follows from \(R_F-R_P=G_y-G_0\). For the second, even on S24, \(2.906>2(1.445)\). Using the response helped more within either family than freeing the locations under observed VFE.

The two greedy paths can diverge at the first step. To isolate a single decision we fixed a common trace-selected Paired prefix of \(M-2\) scalars and enumerated all two-scalar completions at \(M=512\) and \(2{,}000\). Of the twelve masked comparisons, eight favored Free, three favored Paired and one gave identical completions. Using the response favored Free all twelve times, but both response gains exceeded \(2G_y\) in just two cases (Appendix~\ref{app:completions}).

\subsection{From linear queries to simulated responses}\label{sec:panel}

\begin{figure}[!htbp]\centering
\includegraphics[width=\linewidth]{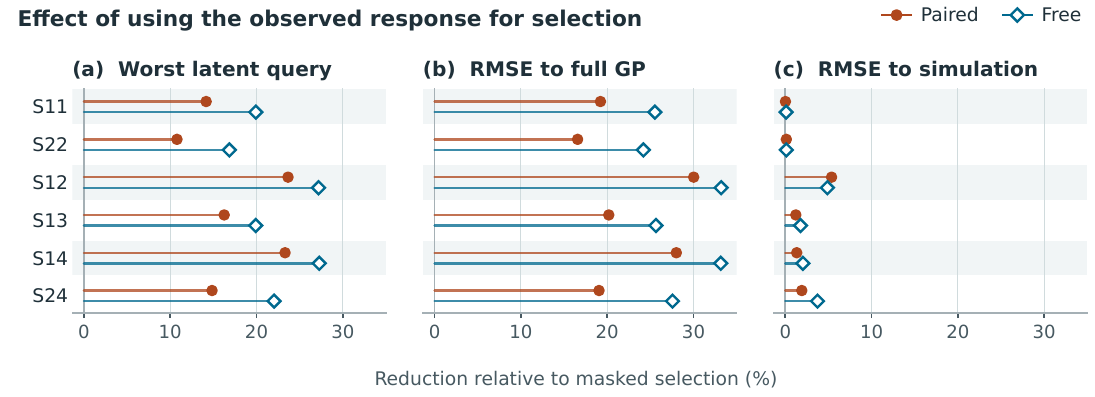}
\caption{Reductions relative to masked VFE. Panel (a) uses \(\sqrt{\Delta_{\rm lat}}\). Panels (b) and (c) score the same predictions at 128 external geometries against different references.}\label{fig:panel}
\end{figure}

Figure~\ref{fig:panel} follows the twelve changes from masked to observed VFE along the full greedy paths. For the worst standardized mean error over latent linear queries we remove the jitter coordinates by \eqref{eq:latent-direction}. At all \(128\times600\) sites in the smaller external cohort, we compare each prediction with the full GP posterior mean and with the simulated response. Write \(D_{\rm GP}\) for the RMS discrepancy from the full mean. Table~\ref{tab:matched-kl} gives absolute scores for the designs compared in Table~\ref{tab:e25-mask}.

\begin{table}[!htbp]\centering\small
\caption{Six-channel means for the three selection rules at \(M=2{,}000\).}\label{tab:matched-kl}
\setlength{\tabcolsep}{3.6pt}
\begin{tabular}{@{}llccrrr@{}}\toprule
Rule & Family & \(t/N\) & \(\Kstar/N\) & \(D_{\rm GP}\) & RMSE & NLPD \\\midrule
\input{tables/panel_macro.tex} 
\bottomrule\end{tabular}
\TableNote{\(t=\tr(K-Q)/v\). VFE uses the masked (\(0\)) or observed (\(y\)) response. KL is in nats per real observation. The last three columns give numerical scores on 128 external geometries, with \(D_{\rm GP}\) and RMSE in physical units and NLPD in nats per complex observation. The full GP has macro RMSE \(0.0066212\) against simulations.}
\end{table}

The squared worst error \(\Delta_{\rm lat}\) fell by \(20.4\%\)--\(47.1\%\). To see how much of this error a single site can reveal, let \(d_q\) be the difference between its two-component means and \(V_q\) its full latent covariance. By \eqref{eq:block-fidelity},
\[
 \max_{q\ \mathrm{in\ panel}}\ \max_{a\ne0}
       \frac{(a^\top d_q)^2}{a^\top V_q a}
     =\max_{q\ \mathrm{in\ panel}} d_q^\top V_q^{-1}d_q
     \le \Delta_{\rm lat}.
\]
Across the 36 designs our numerical upper bounds on the middle expression reached at most \(3.47\%\) of the corresponding \(\Delta_{\rm lat}\) (Appendix~\ref{app:physical-panel}).

Using the response reduced \(D_{\rm GP}\) by \(16.6\%\)--\(33.2\%\), whereas the reduction in RMSE against simulations ranged from \(0.017\%\) to \(5.36\%\). Joint NLPD improved in all twelve comparisons. Between families, even the sign can change with the reference. On S22 under observed VFE, Free improved agreement with the full GP on 121 of 128 geometries and with the simulator on 63.

To account for the reversal, write \(e\) for the full mean minus the simulation and \(d\) for the sparse minus full mean, both as two-vectors. Averaging over sites gives
\[
 \mathrm{RMSE}^2=\langle\|e\|^2\rangle+D_{\rm GP}^2+2\langle e^\top d\rangle .
\]
Switching from Paired to Free on S22 reduced the middle term by \(7.76\times10^{-8}\) and increased the last by \(1.29\times10^{-7}\). RMSE rose from \(0.0116542\) to \(0.0116564\).

\clearpage
\subsection{When the number of sites matters}\label{sec:geometry-test}

The geometry tails in \eqref{eq:response-site-tail} vanish for all 36 designs, each of which uses at least 1,000 sites for just 101 training geometry directions. At \(0.01\) nats per observation the mean tail alone requires only two to four sites.

To bring the site constraint into play, we recomputed the posterior separately at each physical frequency, retaining both outputs, all 101 geometries and the fitted warp. This gives \(6\times600\) smaller problems. At a common \emph{transformed} frequency there would be just two frequency directions, so limiting the geometry dimension to \(m\) would already enforce the rank limit \(2m\). Here the transformed frequency varies with geometry.

\begin{figure}[!hbp]\centering
\includegraphics[width=\linewidth]{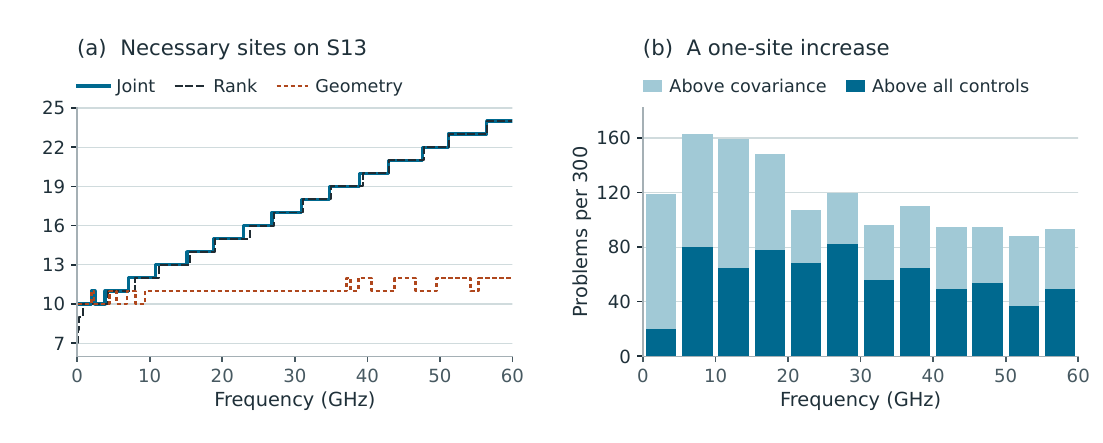}
\caption{Single-frequency bounds at \(0.01\) nats per observation. (a) Three bounds using \(D_y\). (b) Increases over covariance alone (full bars) and over all three alternatives (dark), per 50 frequencies across six channels.}\label{fig:joint-capacity}
\end{figure}

For each lower bound we find the first number \(m\) of pairs it cannot exclude at tolerance \(\Kstar/N\le 0.01\). The mean can enter separately or through the same operator as the covariance,
\[
 J_{2m,m}\big(\phi(C_0)\big)+\Tail_m(UU^*),
 \qquad J_{2m,m}\big(\phi(C_0)+u\otimes u\big).
\]
Adding the separate mean tail never raised the integer threshold over that from covariance alone. Combining the two operators first raised it by one site in 1,393 problems and left it unchanged in the other 2,207. In 703 of the 1,393 increases the new threshold also exceeded both the rank and geometry thresholds for \(D_y\) (Figure~\ref{fig:joint-capacity}). The comparison is numerical. A site count surviving a lower bound can still be infeasible.

For larger problems we used the last bound in \eqref{eq:slice-order} with a few prescribed frequency modes. On S13 at \(0.1\)~GHz this raises the rank-only requirement from 9 to 13 pairs for Mat\'ern geometry (700 geometries) and from 6 to 9 for RQ (1,013 geometries). On the full RQ band the test with 16 modes excludes no further budgets (Table~\ref{tab:warped} and Appendix~\ref{sec:slices}).

\newpage
\subsection{Sufficient budgets at a million observations}\label{sec:million}

A single feasible design gives an upper bound on the budget. To verify feasibility we can bound the two inverse quadratic forms in \eqref{eq:dec02-collapse} in opposite directions using trial vectors. Write \(Q=C_ZD_Z^{-1}C_Z^\top\) with \(D_Z\succ0\). For any coefficients \(z\) and any \(x\ne0\),
\begin{equation}
 \Delta_y(Q)\le
 \underbrace{\|y-C_Zz\|^2/v+z^\top D_Zz}_{\text{trial for the inducing design}}
 -
 \underbrace{\frac{(y^\top x)^2}{x^\top Bx}}_{\text{trial for the full GP}} .
 \label{eq:trial}
\end{equation}
Completing the square gives the first term a minimum of \(y^\top A^{-1}y\), while Cauchy--Schwarz bounds the second by \(y^\top B^{-1}y\). The variational lower bound on the full-model quadratic \cite{artemev2021} lets us reuse the same \(x\) across all designs. Combining it with enclosures of the residual trace and the log determinant gives the upper bound in Proposition~\ref{prop:one-sided}.

We applied this test to RBF and RQ models at 1,013 geometries, or \(N=1{,}215{,}600\) real observations per target. On S13 RQ with 1,373 pairs, two directional moments gave \(\Kstar/N\in[0.007923,0.01325]\), leaving the threshold \(0.01\) undecided. With the same determinant enclosure, \eqref{eq:trial} gave an upper bound of \(0.009998\).

All large-scale certificates use the enclosures for the full-model log determinant and inverse quadratic, the kernel and noise bounds, and the arithmetic assumptions in Appendix~\ref{app:dyadic}. A pass with independent inducing jitter implies a pass without it, since removing jitter increases \(Q\) in positive semidefinite order.

\begin{figure}[!hbp]\centering
\includegraphics[width=\linewidth]{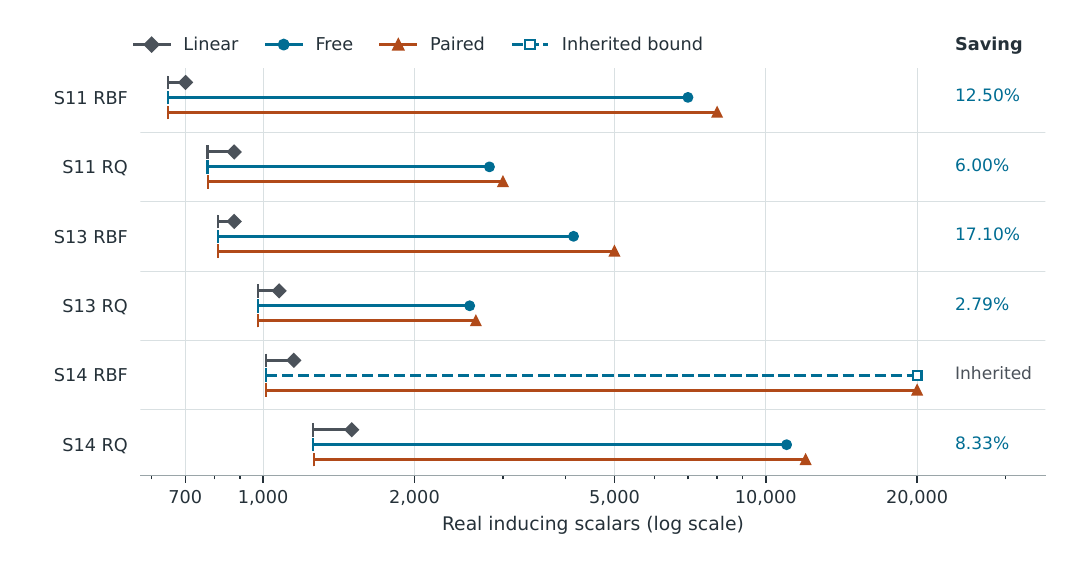}
\caption{Budget bounds at \(0.01\) nats per observation. Ticks mark lower bounds and symbols feasible budgets. Savings are relative to the Paired parent. The open square reuses that parent.}
\label{fig:budget}
\end{figure}

Theorem~\ref{thm:dec02-oracle} lets us bracket the linear budget without resolving the direction of the mean. On S13 RQ the spectral bounds used in Figure~\ref{fig:budget} give
\[
 \frac{c_{974}}{2N}\ge 0.0100418,\qquad
 \frac{c_{1075}}{2N}\le 0.0097044 .
\]
Thus every class needs at least 975 scalars, requiring at least 488 sites for paired measurements. For linear information the upper bound is \(1{,}075+1\), with the last measurement reserved for the mean. The width of this interval comes almost entirely from uncertainty in the spectral tail.

On every channel the sufficient linear rank for RBF lies below the necessary rank for RQ. Yet the Paired designs found for S13 use fewer sites for RQ than for RBF. The point intervals overlap.

All six Paired designs in Figure~\ref{fig:budget} passed. Deleting individual components yielded five independently certified Free designs saving \(2.79\%\)--\(17.10\%\) relative to those parents. External RMSE rose in nine of the ten comparisons, with all ten relative changes below \(0.054\%\) in magnitude. The 74 deletions on S13 RQ reduced the budget from 2,650 to 2,576 scalars but eliminated just two sites. A separate refinement certified four further deletions (Table~\ref{tab:budget}), giving
\[
                 975\le r_{\rm free}\le 2{,}572,
       \qquad 488\le m_*\le 1{,}325 .
\]
For this 2,572-scalar design, recomputing the trial residual tightened the KL upper bound per observation from \(0.01000420053\) to \(0.00998243\), resolving the previously undecided case. At 2,576 the same calculation gives \(0.00997332\). Deleting those four scalars strictly increases the exact optimized KL with jitter (Appendix~\ref{app:dyadic}). The intervals leave open whether the two optimal scalar budgets differ.

\subsection{Finite training schedules}\label{sec:matched-training}

The preceding comparisons assume the conditional optimum. Even with the kernel, noise and 512 inducing variables fixed, ten epochs of natural gradient descent \cite{salimbeniNG2018} left optimization gaps \(\mathcal G/N\) of \(0.01508\) on S11 and \(0.01624\) on S13. Either gap alone would exhaust the tolerance used above.

Jointly fitting the kernel, noise and locations changes the target posterior itself, so we compare predictions with simulations. For each of three seeds we trained six pairs of models, one per channel, with \(M=2{,}000\) real scalars per model. Paired and balanced Free shared the initial 1,000 sites and minibatch order, but only balanced Free could move the real and imaginary locations separately.

After 24 epochs, balanced Free had lower six-channel means of both RMSE and joint NLPD for every seed on both external cohorts. The within-seed reductions in mean RMSE averaged \(6.45\%\) on 253 geometries and \(5.19\%\) on 128. Omitting any one channel preserved both orderings in all six comparisons (Appendix~\ref{app:six-channel}).

All 36 fits attained their lowest validation NLPD at epoch 24, the last available checkpoint. These runs leave open how much of the RMSE advantage would persist with further optimization.

A separate S13 experiment at \(M=512\) followed three different pairs of fits for 120 epochs (Table~\ref{tab:long-training}). At epoch 24, balanced Free had lower RMSE for all three seeds on both cohorts. By epoch 120 the average advantage had roughly halved and one seed had reversed the ordering on both cohorts. All six fits reached their lowest validation NLPD at epoch 120.

\begin{table}[!htb]\centering\small
\caption{S13 at \(M=512\). Change in external RMSE from Paired to balanced Free (\%).}\label{tab:long-training}
\begin{tabular}{lrrrr}
\toprule
& \multicolumn{2}{c}{253 geometries} & \multicolumn{2}{c}{128 geometries}\\
\cmidrule(lr){2-3}\cmidrule(lr){4-5}
Seed & Epoch 24 & Epoch 120 & Epoch 24 & Epoch 120\\
\midrule
20261205 & -17.81 & -13.97 & -16.91 & -10.66\\
20261206 & -14.79 & +5.20  & -14.55 & +3.66\\
20261207 & -11.50 & -12.32 & -12.08 & -10.62\\
\midrule
Mean of seedwise changes & -14.70 & -7.03 & -14.52 & -5.88\\
\bottomrule
\end{tabular}
\TableNote{Negative changes relative to Paired favor balanced Free. Runs resumed from the epoch-24 optimizer state.}
\end{table}

\FloatBarrier

%% file: tables/selection_rows.tex
S11 & $[-0.852,-0.804]$ & $[-0.825,-0.778]$ & $[0.416,0.464]$ & $[2.084,2.131]$ & $[3.324,3.372]$ \\
S22 & $[-0.911,-0.865]$ & $[-0.639,-0.594]$ & $[0.301,0.348]$ & $[1.212,1.257]$ & $[2.152,2.199]$ \\
S12 & $[2.127,2.189]$ & $[-1.203,-1.141]$ & $[3.111,3.176]$ & $[22.024,22.087]$ & $[26.339,26.403]$ \\
S13 & $[-0.468,-0.438]$ & $[-0.210,-0.180]$ & $[0.300,0.331]$ & $[1.740,1.771]$ & $[2.251,2.281]$ \\
S14 & $[2.622,2.690]$ & $[-0.433,-0.365]$ & $[3.857,3.933]$ & $[27.964,28.035]$ & $[32.257,32.329]$ \\
S24 & $[-0.905,-0.869]$ & $[-1.257,-1.220]$ & $[1.406,1.445]$ & $[2.906,2.944]$ & $[5.570,5.607]$ \\

%% file: tables/panel_macro.tex
Trace & Paired & $[.06954,.06955]$ & $[.03801,.07154]$ & 0.0011625 & 0.0068437 & -8.3123 \\
Trace & Free & $[.06989,.06990]$ & $[.03758,.07126]$ & 0.0011796 & 0.0068563 & -8.3097 \\
VFE, \(0\) & Paired & $[.06957,.06958]$ & $[.03770,.07124]$ & 0.0011627 & 0.0068416 & -8.3115 \\
VFE, \(0\) & Free & $[.06995,.06996]$ & $[.03828,.07200]$ & 0.0011865 & 0.0068548 & -8.3109 \\
VFE, \(y\) & Paired & $[.07451,.07452]$ & $[.02588,.06169]$ & 0.0009271 & 0.0067830 & -8.3270 \\
VFE, \(y\) & Free & $[.07505,.07506]$ & $[.02406,.06012]$ & 0.0008659 & 0.0067630 & -8.3337 \\

%% file: sections/discussion.tex
\section{Discussion}\label{sec:discussion}

The covariance sets the budget at zero response. With linear information, any realized response adds at most one scalar. For point measurements the extra cost depends on how well the same sites can capture the covariance and approximate the mean. In the examples of Theorem~\ref{thm:fixed-budget-separation}, meeting a fixed KL tolerance can require as many sites as recovering the mean exactly.

For a frequency response surrogate, the choice of reference matters. To reproduce a given GP one can use the training response to select sites, solve for the optimal variational law there and check the divergence. Agreement with the simulator also depends on how the remaining mean error aligns with the error of the full model. As S22 illustrates, a reduction in divergence says little about that alignment.

At a fixed scalar budget, relaxing colocation cannot raise the infimum of \(\Kstar\) for a frozen GP. During joint training the two paths can diverge at the first update, since the gradient of a differentiable objective with respect to a shared site is the sum of two location gradients that can cancel even when neither vanishes. The six-channel comparison measures predictive performance after 24 epochs. In the separate S13 study, further training reversed the ranking for one seed. The ordering at convergence remains unknown.

The worst-case separations leave open how much a typical response costs. On a compact domain with continuous features and fixed positive tolerance per observation, even the \emph{total} paired budget is bounded in probability. A decreasing tolerance lets us study the extra cost of the mean as the covariance budget grows.

Take the Mat\'ern--\Szego{} process on a fixed geometry box and frequency band, with fixed \(v>0\), and observe both components on increasingly fine product grids of \(n\) sites, \(N=2n\). Restrict inducing sites to the grid but allow a fresh choice for each response. Suppose \(\epsilon_n\downarrow0\) at a rate for which \(m_*(0,N\epsilon_n)\) diverges but is \(o(n)\). For \(Y\sim\mathcal N(0,B)\), which of these rates give
\[
            m_*(Y,N\epsilon_n)-m_*(0,N\epsilon_n)=O_{\mathbb P}(1)\,?
\]

%% file: sections/gaussian_details.tex
\section{Gaussian identities and finite budget tests}\label{app:posterior-all}

\subsection{The variational optimum}

In the notation of Section~\ref{sec:dec02-pair-kl}, let \(F\in\R^{N\times M}\) be the cross covariance of \(f_X\) with the \(M\) whitened inducing variables. Then

\begin{equation}
 Q=FF^\top,\quad E=K-Q\succeq0,\quad
 A=Q+vI,\quad B=K+vI.
\label{eq:auto-c2-01}
\end{equation}
With \(\xi\sim\mathcal N(0,I_M)\) and \(f_X\mid\xi\sim\mathcal N(F\xi,E)\), take \(q(f_X,\xi)=p(f_X\mid\xi)\mathcal N(\xi;\mu,S)\), \(S\succ0\).
For dependent inducing rows, whiten on their span and pad with independent standard Gaussian coordinates to retain the nominal cost \(M\). Inducing jitter corresponds to independent noise on the auxiliary observations.

Write \(\mathcal K(y;\mu,S)\) for the augmented divergence at this Gaussian law. We use the Gaussian variational bound of Titsias \cite{titsias2009}.

\begin{lemma}[Exact decomposition]\label{thm:kl}
The divergence for a fixed Gaussian likelihood decomposes as
\begin{equation}
 \mathcal K(y;\mu,S)=\mathcal K_*(Q;y)+\mathcal G(\mu,S),
\label{eq:auto-c2-02}
\end{equation}
where the collapsed divergence is
\begin{equation}
 2\mathcal K_*=\frac{\operatorname{tr}E}{v}
   -\log\frac{\det B}{\det A}
   +y^\top(A^{-1}-B^{-1})y .
\label{eq:auto-c2-03}
\end{equation}
For \(H=I+F^\top F/v\), \(\mu_*=H^{-1}F^\top y/v\) and
\(S_*=H^{-1}\), the optimizer gap is
\begin{equation}
\begin{aligned}
 2\mathcal G={}&(\mu-\mu_*)^\top H(\mu-\mu_*)
 +\operatorname{tr}(HS)-M\\
 &-\log\det H-\log\det S \ \ge 0 .
\end{aligned}
\label{eq:auto-c2-04}
\end{equation}
It vanishes exactly at \((\mu,S)=(\mu_*,S_*)\).
\end{lemma}

\begin{proof}
The conditional expectation of the negative Gaussian log likelihood equals that of the auxiliary model \(y\mid\xi\sim\mathcal N(F\xi,vI)\) plus \(\operatorname{tr}E/(2v)\). Completing the square in the auxiliary model gives posterior \(\mathcal N(\mu_*,S_*)\) and evidence \(\mathcal N(y;0,A)\), while the full model has evidence \(\mathcal N(y;0,B)\). Subtracting the two log densities and adding the residual trace gives the expression for \(\mathcal K_*\).

The auxiliary variational gap is the Gaussian KL from \(\mathcal N(\mu,S)\) to \(\mathcal N(\mu_*,S_*)\), giving \(\mathcal G\) by the Gaussian KL formula. Each eigenvalue \(z>0\) of \(H^{1/2}SH^{1/2}\) contributes \(z-1-\log z\ge0\), with equality only at one. Together with positive definiteness of the mean term this gives the stated equality condition.
\end{proof}

Since the positive spectra of \(T^*T\) and \(TT^*\) agree, the first two terms of \eqref{eq:auto-c2-03} give the trace difference in \eqref{eq:dec02-collapse}. For an orthonormal basis of \(\mathcal S\), the matrix \(H\) is the compression of \(R\) and \(\mu_*\) gives the coordinates of \(p\). Thus the first term of \eqref{eq:auto-c2-04} is the squared \(R\)-distance from a fitted mean to \(p\).

\subsection{Prediction errors and allowed queries}\label{sec:surrogate}

For a scalar latent query write \(v_*(\varphi)\) for the optimal sparse variance. At fixed design neither variance depends on \(y\), so we can set the response to zero to make the means coincide. Since the likelihood depends only on the training latents, extending the augmented laws by the same prior conditional of a query given the training latents and inducing variables leaves their KL unchanged. Marginalizing to the query and using the scalar Gaussian KL formula gives
\begin{equation}
  a-1-\log a\le\mathcal C(P),\qquad a=v_*(\varphi)/v_{\rm exact}(\varphi),\quad \varphi\ne0.
  \label{eq:variance-calibration}
\end{equation}
The variance can err in either direction, even for a single observation. Take \(T=(1,1)\) on \(\R^2\) and retain the first coordinate. The exact covariance \(I-T^*T/3\) has diagonal \((2/3,2/3)\), while the optimal sparse covariance is \(\operatorname{diag}(1/2,1)\). The first variance is too small and the second too large.

The same argument gives the vector inequality in \eqref{eq:block-fidelity}. Strict positivity of the posterior covariance operators implies that the kernels of the two covariance matrices consist precisely of the linear dependencies among the query features. For a basis of the span of the training and inducing rows, including any auxiliary coordinates, both bounds become equalities. Indeed, the basis variables and the augmented variables determine each other linearly, so their KL divergences agree and the two left sides of \eqref{eq:block-fidelity} sum to \(2\Kstar\). The bounds persist after adding the same independent test noise in both laws.

The mean contribution can exhaust almost the entire divergence. Take \(N=v=1\), \(Q=0\), \(K=x>0\), \(y^2=\eta(1+x)/x\) for fixed \(\eta>0\). Then \(\Delta_y=\eta\) and \(\mathcal C=\phi(x)\to0\) as \(x\downarrow0\). Restricting the queries can have the opposite effect.

The two training-query bounds in Section~\ref{sec:mean-support} need not have the same order. In a general feature model, take \(v=y=1\), \(T=(1,0)\) and one inducing row \((\cos\theta,\sin\theta)\). The single training discrepancy is \(d_X=\Delta_y=\sin^2\theta/[2(1+\cos^2\theta)]\), and \(V_{11}=1/2\). The standardized squared error on the observed component is exactly \(2\Delta_y^2\), even as \(\theta\to0\). The lower bound uses the training list and need not hold on an external panel.

Even the continuum of point queries can leave a strict gap. In the model of Theorem~\ref{thm:fixed-budget-separation}, choose two sites with distinct geometries and distinct positive frequencies, let \(P=0\), and take \(y\) supported on their two real coordinates with nonzero coefficients. Then \(R(p-u)=-T^*y\) has tensor rank two, since the strictly positive Fourier density gives independent geometry factors and the two cosines are independent. Every single physical component has rank at most one, even at an exterior site. If the angular supremum in \eqref{eq:physical-angle} were one, suitable signed rescalings of the query features would converge to \(R(p-u)\) by boundedness of \(R^{1/2}\). The rank-at-most-one cone is closed in Hilbert--Schmidt norm, ruling this out. This strict inequality at a fixed design is consistent with the common zero-error threshold in Theorem~\ref{thm:mean-support}.

\subsection{Trace, rank and the empirical prior}\label{sec:budget-inversion}

Put \(t=\tr E/v\), and write \(\ell=\log(\det B/\det A)\). Diagonalizing \(D=A^{-1/2}EA^{-1/2}\) gives \(\ell=\log\det(I+D)\). Thus \(2\Kstar=t-\ell+\Delta_y(Q)\).

\begin{corollary}[Trace and rank baselines]\label{cor:dec02-baselines}
For every design we have
\begin{equation}
\begin{aligned}
 2\mathcal K_*&\ge\operatorname{tr}\phi(E/v)
 \ge\sum_i\phi(E_{ii}/v)\ge N\phi(t/N),\\
 2\mathcal K_*&\ge\sum_{i>M}\phi(\lambda_i(K)/v)+\Delta_y(Q),
 \qquad \operatorname{rank}Q\le M .
\end{aligned}
\label{eq:auto-c2-15}
\end{equation}
Here the eigenvalues of \(K\) are ordered decreasingly and
include zeros. Thus a target \(\mathcal K_*/N\le\epsilon\) requires
\(t/N\le q_\epsilon\), where \(\phi(q_\epsilon)=2\epsilon\)
has a unique nonnegative root. For a total budget
\(\kappa\), a simpler closed-form necessary bound
\(t\le2\kappa+2\sqrt{\kappa^2+N\kappa}\) holds.
\end{corollary}

\begin{proof}
The matrix \(E^{1/2}A^{-1}E^{1/2}\) has the same eigenvalues as
\(D\) and is bounded in positive semidefinite order by \(E/v\). Hence
\(\ell\le\log\det(I+E/v)\). Hadamard's inequality and scalar Jensen
give the remaining inequalities in the first line. The second line
is the known covariance spectral rank bound
\cite[Lemma 27]{burt2020}, together with the exact response term
in \eqref{eq:dec02-collapse}. The rank lower bound is attained at
\(y=0\) by the leading spectral truncation. Since \(\phi\) is
continuous, strictly increasing, and unbounded on
\([0,\infty)\), its inverse is well defined. The scalar inequality
\(\phi(z)\ge z^2/[2(1+z)]\) gives the quadratic necessary
bound by solving for \(t\).
\end{proof}

Since \(0\preceq A^{-1}-B^{-1}\preceq A^{-1}EA^{-1}\), the response term is at most \(t\|y\|^2/v\). The upper inequality follows from \(I-(I+D)^{-1}\preceq D\). On the same empirical measure as in Section~\ref{sec:c1}, a noiseless design with residual \(J=J_{\mu_n}(P)\) therefore satisfies
\begin{equation}
 \frac12\phi\!\left(\frac{J}{2v}\right)
 \le\frac{\Kstar}{N}\le\frac{J}{4v}\left(1+\frac{\|y\|^2}{v}\right).
 \label{eq:empirical-bridge}
\end{equation}
The upper multiplier depends on \(y\) and can grow with \(N\), so this comparison does not order designs. The necessary trace bound follows from the log determinant estimate in \cite[Lemma 2]{artemev2021}, and the diagonal bound also follows from the improved and original variational objectives in \cite[Proposition 3.3]{titsias2025}. For the original family these bounds give baselines for measuring the extra cost of pairing. At \(\epsilon=0.01\) the trace threshold is \(q_\epsilon\simeq0.21355\). Taking \(Q=0\), \(K/v=(t/N)I\), and \(y=0\) shows sharpness for the covariance alone.

\paragraph{A rank-one extension in observation coordinates.}
The update in Theorem~\ref{thm:dec02-oracle} admits a matrix formulation.

Let \(0\preceq Q_0\preceq K\) and \(E_0=K-Q_0\). For a trial vector
\(w\in\mathbb R^N\), set
\begin{equation}
 c=
 \begin{cases}
 E_0w/\sqrt{w^\top E_0w},& w^\top E_0w>0,\\
 0,&w^\top E_0w=0,
 \end{cases}
 \qquad Q_1=Q_0+cc^\top .
\label{eq:auto-c2-16}
\end{equation}

Then \(Q_0\preceq Q_1\preceq K\) and \eqref{eq:dec02-oracle} holds with \(Q_1\) and initial covariance loss \(\tr\phi(K/v)-\tr\phi(Q_0/v)\).

When \(w^\top E_0w>0\), Cauchy--Schwarz for the positive semidefinite form \(E_0\) gives \(cc^\top\preceq E_0\) and \((E_0-cc^\top)w=0\). Both relations still hold in the zero case since \(E_0w=0\). Conditional on the original inducing variables of a realized design, the covariance of \(f_X\) with \(w^\top f_X\) is \(E_0w\) and the variance of the functional is \(w^\top E_0w\), so Gaussian conditioning gives the same rank-one update.

Set \(A_1=Q_1+vI\) and \(J=A_1^{-1}-B^{-1}\).
Then \(0\preceq J\preceq I/v\) and \(A_1w=Bw\) gives \(JBw=0\).
Thus
\begin{equation}
 y^\top Jy=(y-Bw)^\top J(y-Bw)\le\|y-Bw\|^2/v .
\label{eq:auto-c2-20}
\end{equation}
The trace of \(\phi(Q_1/v)\) is at least that of \(\phi(Q_0/v)\)
by ordered-eigenvalue monotonicity and scalar monotonicity of
\(\phi\). Equation~\eqref{eq:dec02-collapse} gives the claim.

The extra direction can be necessary. Take
\(K=\operatorname{diag}(2,1)\), \(v=1\), \(y=(0,1)^\top\), and
\(\kappa=\phi(1)/2\). The covariance-only budget is one, but at
rank one the covariance penalty meets this budget only at the
leading spectral truncation, for which \(\Delta_y=1/2\).
Rank two is therefore necessary for this response.

\subsection{Point budgets and inducing noise}\label{sec:certificate}

Each pair supplies at most two scalar directions, so \(\lceil r_{\rm lin}/2\rceil\le m_*\). Any certified lower bound on \(r_{\rm lin}\), including \(r_{\rm cov}\), therefore gives a necessary site count that the capacity bounds of Theorems~\ref{thm:dec02-pair} and \ref{thm:coupled-slice} can strengthen. If a uniform lower bound \(L_p>\kappa\) holds for every set of at most \(p\) sites and one design of \(u\) sites is certified feasible, then
\begin{equation}
 \max\{p+1,\lceil r_{\rm cov}(\kappa)/2\rceil\}
 \le m_*(y,\kappa)\le u.
\label{eq:auto-c2-22}
\end{equation}
Along a nested noiseless sequence, or a nested sequence with a fixed independent inducing-noise variance per observation, \(Q_Z\) increases in PSD order. The covariance penalty and inverse quadratic in \eqref{eq:dec02-collapse} both decrease, so adjacent failing and passing prefixes identify the first feasible budget \emph{in that sequence}.

\paragraph{Independent inducing noise.}
For either point family, a singular value decomposition of the selected feature matrix shows that positive inducing jitter \(j\) contracts each nonzero singular direction by \(\sigma_i^2/(\sigma_i^2+j)\), giving \(Q_{Z,j}\preceq Q_Z\). By monotonicity, a certified pass with jitter guarantees feasibility of the same noiseless design, while failure with jitter leaves noiseless feasibility open. Rankings of jittered designs need not transfer.

\paragraph{A sufficient test.}
Here and in Appendix~\ref{app:response-energy} we use independent common-variance noise so that each training row is itself an allowed component up to scale. Whitening correlated noise can mix physical rows and invalidate this sampling argument. A sufficient scalar-point bound follows from the finite ordinary Nystr\"{o}m result with at most \(2r\) selected observed scalar rows and \(\operatorname{tr}E\le2T_r\). The trace test \(\mathcal K_*\le\operatorname{tr}E(1+\|y\|^2/v)/(2v)\) yields
\begin{equation}
T_r=\sum_{i>r}\lambda_i(K)\le
\frac{\kappa v}{1+\|y\|^2/v}
\quad\Longrightarrow\quad
r_{\rm free}(y,\kappa)\le\min(2r,\rank K).
\label{eq:free-kl-nystrom}
\end{equation}
Appendix~\ref{app:response-energy} tightens the trace test using the full-model response energy and an optimized integer Nystr\"{o}m budget.

To retain the response direction, we can instead use one trial on the full model and a separate trial for each proposed design.

\begin{proposition}[Primal--dual one-sided certificate]\label{prop:one-sided}
Suppose \(Q=C_ZD_Z^{-1}C_Z^\top\preceq K\) with \(D_Z\succ0\),
\(A=Q+vI\), and \(B=K+vI\). For any inducing coefficient \(z\)
and full-system trial vector \(x\) with \(x^\top Bx>0\),
\begin{equation}
\begin{aligned}
 2\mathcal K_*(Q;y)\le{}&
 \operatorname{tr}E/v+\log\det A-\log\det B\\
 &+\|y-C_Zz\|^2/v+z^\top D_Zz
   -\frac{(y^\top x)^2}{x^\top Bx}.
\end{aligned}
\label{eq:auto-c2-23}
\end{equation}
\end{proposition}

\begin{proof}
Completing the square shows that the minimum of the ridge objective
\(\|y-C_Zz\|^2/v+z^\top D_Zz\) over \(z\) is \(y^\top A^{-1}y\).
Cauchy--Schwarz in the \(B\)-inner product gives
\(y^\top B^{-1}y\ge(y^\top x)^2/(x^\top Bx)\). Combine these two
inequalities with Lemma~\ref{thm:kl}.
\end{proof}

Optimizing a quadratic trial along \(x\) gives the full-system lower bound \cite{artemev2021}. Related quadrature methods bound inverse quadratic forms \cite{lisrajegelka2016}. We combine this lower bound with upper bounds on the residual trace, \(\log\det A-\log\det B\) and the ridge objective. An approximate solution suffices for either trial, and we can reuse \(x\) and its kernel action across all designs at the same frozen target.

\paragraph{Budget intervals.}
At fixed model and tolerance we can compute the shared spectral bounds and a full-system trial by blockwise covariance products, then solve the smaller ridge problem and enclose the trace, determinant and quadratic terms for each proposed design. A certified upper bound at or below the tolerance establishes feasibility, while a uniform lower bound above it excludes the budget. All other cases remain undecided.

\paragraph{Signed differences.}
For two designs $j=p,s$ fitted conditionally at the same frozen target, write $A_j=Q_j+vI$, $q_{A_j}=y^\top A_j^{-1}y$, $t_j=\tr(K-Q_j)/v$ and $\Delta_j=q_{A_j}-y^\top B^{-1}y$. The full-system terms cancel from their signed difference. The absolute bounds follow from Corollary~\ref{cor:dec02-baselines}.
\begin{equation}
\begin{aligned}
2(\mathcal K_{*,p}-\mathcal K_{*,s})
={}&t_p-t_s+q_{A_p}-q_{A_s}+\log\det A_p-\log\det A_s,\\
\frac{\Delta_j}{2}+\frac{t_j^2}{4(N+t_j)}
\le{}&\mathcal K_{*,j}\le\frac{\Delta_j+t_j}{2},\qquad j\in\{p,s\}.
\end{aligned}
\label{eq:matched-kl-difference}
\end{equation}
Section~\ref{sec:matched-free-pairs} uses these bounds for each arm and evaluates signed contrasts after canceling the shared terms.

The block updates and deletions in Appendix~\ref{sec:response-aware-inversion} depend on the centered response only through a quadratic term. Omitting that term during selection leaves the scoring rule and admissible sites fixed.

\input{sections/design_updates}

\subsection{Directional enclosures}\label{app:directional}

\input{sections/moment_setup}

\begin{theorem}[Observed-data two-sided certificate]\label{thm:bounds}
For the quantities above,
\begin{equation}
 \frac{t-\rho+\beta/(1+\rho)}{2}
 \le\mathcal K_*
 \le\frac{t-\log(1+\rho)+\beta}{2}.
\label{eq:auto-c2-08}
\end{equation}
\end{theorem}
\begin{proof}
Since \(0\le d_i\le\rho\), the response sum in
\eqref{eq:dec02-dir} lies between \(\beta/(1+\rho)\) and \(\beta\).
The product \(\prod_i(1+d_i)\) is at least \(1+\rho\), while
\(\log(1+d_i)\le d_i\). Substitution proves the claim.
\end{proof}

For comparison, a fixed-response upper bound from
\cite[Lemma 3]{burt2020} is
\begin{equation}
 \mathcal K_*\le \frac12\left(t+
   \frac{\|y\|^2}{v}\frac{\delta}{1+\delta}\right),
 \qquad \delta=\|E\|_{\mathrm{op}}/v.
\label{eq:auto-c2-09}
\end{equation}
This bound uses a residual spectral cap and the full response energy. We can replace that energy by the mass of the response in the preconditioned residual spectrum while retaining the log determinant correction.

\begin{theorem}[Rank- and cap-conditioned enclosure]
\label{thm:dec02-moments}
Suppose \(a>0\) satisfies \(E\preceq aA\) and
\(1\le k\le N\) is an upper bound on \(\operatorname{rank}E\). Then
\begin{equation}
 \max\left\{\log(1+\rho),\frac{\rho}{a}\log(1+a)\right\}
 \le\ell\le k\log(1+\rho/k)
\label{eq:auto-c2-10}
\end{equation}
and
\begin{equation}
 \frac{\beta}{1+a}\le\Delta\le
 \min\left\{\beta,\frac{as}{1+a},\frac{\beta s}{s+\beta}\right\}.
\label{eq:auto-c2-11}
\end{equation}
The last quotient is zero if its denominator vanishes. In addition,
for \(u=as-\beta\) and \(b=a\beta-\gamma\),
\begin{equation}
 \beta^2\le(\beta+\gamma)\Delta,\qquad
 u^2\le(u+b)\bigl(as-(1+a)\Delta\bigr).
\label{eq:dec02-twomom}
\end{equation}
For positive denominators, these give the two-moment enclosure
\begin{equation}
 \frac{\beta^2}{\beta+\gamma}\le\Delta
 \le\frac{as-u^2/(u+b)}{1+a}.
\label{eq:auto-c2-13}
\end{equation}
If \(\beta=0\), then \(\Delta=0\). If \(u=0\), then
\(\Delta=as/(1+a)\).
\end{theorem}

\begin{proof}
The cap gives \(0\le d_i\le a\). The logarithm lies above its
chord on \([0,a]\), and its concavity gives the upper bound by
Jensen's inequality over the nonzero eigenvalues padded to length
\(k\). The remaining log determinant lower bound follows as in
Theorem~\ref{thm:bounds}. Similarly \(d/(1+d)\) lies above
\(d/(1+a)\), below \(d\) and \(a/(1+a)\), and is concave. Applying
Jensen with weights \(p_i/s\) gives the rational upper bound for
\(s>0\). If \(s=0\) all response quantities are zero.

For nonnegative \(z_i\), weighted Cauchy--Schwarz gives
\begin{equation}
 \left(\sum_i z_i\right)^2
 \le\left(\sum_i z_i(1+d_i)\right)
     \left(\sum_i\frac{z_i}{1+d_i}\right).
\label{eq:auto-c2-14}
\end{equation}
Taking \(z_i=p_id_i\) gives the three sums \(\beta\), \(\beta+\gamma\) and \(\Delta\), whereas \(z_i=p_i(a-d_i)\) gives \(u\), \(u+b\) and \(as-(1+a)\Delta\). This proves \eqref{eq:dec02-twomom}, including the endpoint cases by nonnegativity of the summands.
\end{proof}

Once \(x=A^{-1}y\) is available, the directional moments \(\beta,\gamma\) require one full kernel action \(Kx\), a subtraction \(Ex=Kx-Qx\) and solves with the inducing system for \(A^{-1}(Ex)\). The trace \(\rho\) requires separate information about \(A^{-1}E\). We can use \(a=\rho>0\) or \(a=t>0\), though an independently verified operator cap may be smaller. If \(t=0\), then \(E=0\) and \(\mathcal K_*=0\). These bounds use classical matrix moment and variational quadratic-form estimates \cite{golub1994,lisrajegelka2016,artemev2021}. For a nonoptimal variational Gaussian, add the same optimizer gap to both divergence endpoints.

\subsection{Inverse quadratic certificates}
\begin{proposition}[Inverse quadratic certificate]\label{prop:inverse}
For \(B\succeq\mu I\), \(\mu>0\), and any trial vector \(x\),
\begin{equation}
 2y^\top x-x^\top Bx
 \le y^\top B^{-1}y
 \le2y^\top x-x^\top Bx+\norm{y-Bx}^2/\mu.
\label{eq:auto-appendix-19}
\end{equation}
\end{proposition}
\begin{proof}
Completing the square around \(B^{-1}y\) gives a difference of \((y-Bx)^\top B^{-1}(y-Bx)\), a nonnegative quadratic form bounded by \(\mu^{-1}\norm{y-Bx}^2\).
\end{proof}
Entrywise matrix enclosures propagate into the trial quadratic form
and residual by the triangle inequality. For \(\Delta\), subtract
a certified lower bound for the full-model inverse quadratic form from
an upper bound for the sparse-model form. If the resulting value is \(U\)
and \(\norm{\varphi}^2\le\kappa_0\) throughout a prediction region, Corollary~\ref{thm:mean} bounds the uniform absolute error of the conditionally optimal mean by \(\sqrt{\kappa_0U}\), since \(v_{\rm exact}\le\|\varphi\|^2\). For a fitted mean \(w\in\mathcal S\), replace \(U\) by \(U+\|w-p\|_R^2\).
The same evidence expression in Lemma~\ref{thm:kl} permits shared
determinant and inverse-quadratic certificates for nested models.

\subsection{Sufficient budgets from full-model response energy}\label{app:response-energy}

The full-model response energy is the same for all designs. In the notation of Lemma~\ref{thm:kl} we have
\begin{equation}
s_y=y^\top B^{-1}y,\qquad t=\operatorname{tr}(E)/v,\qquad
\rho_E=\operatorname{tr}(A^{-1}E),\qquad
2\mathcal K_*\le t-\log(1+\rho_E)+\rho_E s_y\le t(1+s_y).
\label{eq:full-energy-trace}
\end{equation}
Diagonalize \(A^{-1/2}EA^{-1/2}\) with eigenvalues \(d_i\ge0\). If \(c_i\) are the coordinates of \(A^{-1/2}y\) in that basis, then \(s_y=\sum_i c_i^2/(1+d_i)\). Since every \(d_i\) is bounded by \(\rho_E\), the inverse-quadratic difference is at most \(\rho_Es_y\). The log determinant increment is at least \(\log(1+\rho_E)\) and \(\rho_E\le t\). The bound improves on the norm test because \(s_y\le\|y\|^2/v\). For numerical use, substitute a certified upper bound on \(s_y\).

Applied to covariance feature columns, the subset bound of Guruswami and Sinop \cite{guruswami2011column} gives a Nystr\"{o}m design of at most \(k\) observed scalar rows with trace residual at most \((k+1)T_r/(k+1-r)\), or an exact design at saturation. Hence
\begin{equation}
\frac{k+1}{k+1-r}\,\frac{T_r(1+s_y)}{2v}\le\kappa
\quad\Longrightarrow\quad
r_{\rm free}(y,\kappa)\le\min(k,\rank K),\qquad 0\le r\le k .
\label{eq:full-energy-nystrom}
\end{equation}
Minimizing over admissible integer pairs gives the least sufficient \(k\) from this test, and completing the selected rows to pairs yields a design with at most \(k\) sites.

For S13 Mat\'ern at 101 geometries, \(\|y\|^2/v=224{,}005{,}952.4386\) and \(s_y\le9{,}637.61218\). At \(0.01\) nats per observation the allowable \(t\) rises from about \(0.00001082114\) to \(0.25148849\), a factor of at least 23,240. In a separate comparison, even this test left two designs undecided (\(t\) about 4,845 and 5,516).

%% file: sections/design_updates.tex
\subsection{Rank-one and rank-two changes}\label{sec:response-aware-inversion}

Work in noise-whitened coordinates, including the response $y$. For an existing design let $Q$ denote its whitened inducing covariance, $A=I+Q$, and $U$ a factor of the covariance increment after conditioning the proposed rows on the current design. A Free component gives one column and a complete site at most two. With $D_U=I+U^\top A^{-1}U$, the determinant lemma and Woodbury identity give the change in the Gaussian variational bound \cite{titsias2009},

\begin{equation}
\begin{aligned}
 2\bigl[\mathcal K_*(Q;y)-\mathcal K_*(Q+UU^\top;y)\bigr]
 ={}&\operatorname{tr}(UU^\top)-\log\det D_U\\
 &+(U^\top A^{-1}y)^\top D_U^{-1}(U^\top A^{-1}y).
\end{aligned}
\label{eq:c2-pair-gain}
\end{equation}

For one column $u$, twice the gain is $\|u\|^2-\log(1+u^\top A^{-1}u)+(u^\top A^{-1}y)^2/(1+u^\top A^{-1}u)$, the usual one-step score \cite{cao2015cholqr,schaub2026vfe}.

For deletion write $Q_+=Q_-+UU^\top$ and take $A_+=I+Q_+$, $H=I-U^\top A_+^{-1}U$. Since $I+Q_-\succ0$, $H\succ0$. The reverse change in the objective is
\[
 2[\mathcal K_*(Q_-;y)-\mathcal K_*(Q_+;y)]
 =\tr(UU^\top)+\log\det H+
 (U^\top A_+^{-1}y)^\top H^{-1}(U^\top A_+^{-1}y).
\]
A greedy step adds the row or pair with the largest gain, or deletes the one with the smallest loss. For a fixed candidate dictionary we can evaluate these scores in the smaller inducing system. Sections~\ref{sec:matched-free-pairs} and~\ref{sec:million} use the scores to propose designs whose KL is then bounded on the full training set.

%% file: sections/moment_setup.tex
Define \(D=A^{-1/2}EA^{-1/2}\succeq0\) and \(h=A^{-1/2}y\).
If \(d_i\) are the eigenvalues of \(D\), let \(p_i\) be the squared
coordinates of \(h\) in the associated orthonormal basis. Put
\begin{equation}
\begin{aligned}
 t&=\operatorname{tr}E/v,\quad \rho=\operatorname{tr}D,\quad
 s=y^\top A^{-1}y,\\
 \beta&=x^\top Ex,\quad
 \gamma=(Ex)^\top A^{-1}(Ex),\qquad x=A^{-1}y .
\end{aligned}
\label{eq:auto-c2-06}
\end{equation}
Then \(0\le\rho\le t\), \(s=\sum_i p_i\),
\(\beta=\sum_i p_id_i\), and \(\gamma=\sum_i p_id_i^2\). The determinant
ratio and the inverse difference are
\begin{equation}
 2\mathcal K_*=t-\ell+\Delta,\qquad
 \ell=\sum_i\log(1+d_i),\qquad
 \Delta=\sum_i\frac{p_id_i}{1+d_i}.
\label{eq:dec02-dir}
\end{equation}
Here \(\Delta=\Delta_y(Q)\). In particular, \(\beta\) and \(\gamma\)
retain response information lost by a bound based only on the trace
of \(E\) and the norm of \(y\).

%% file: sections/tensor_details.tex
\section{Point measurements and tensor bounds}\label{app:tensors}

\input{sections/equal_energy_proof}

\input{sections/response_laws}

\subsection{A relaxation with two rank constraints}\label{sec:joint-capacity}

\begin{theorem}[Value of the relaxation]\label{thm:joint-capacity}
For \(D=D_y\) or \(D=\phi(C_0)\), the bound \eqref{eq:joint-capacity} satisfies

\[
 J_{M,m}(D)\ge
 \max\{\operatorname{Tail}_M(D),\operatorname{Tail}_m(\tr_f D)\}.
\]

The subtracted minimum in \eqref{eq:joint-capacity} is the exact maximum of the following relaxation. Write \(D=\sum_i\lambda_i e_i\otimes e_i\) on its positive spectrum and \(A_i=\tr_f(e_i\otimes e_i)\). For a positive contraction \(W\) on the span of the observed geometry features and real weights \(p_i\), maximize
\begin{equation}
 \sum_i\lambda_i p_i,\qquad
 \tr W\le m,\quad 0\le p_i\le\tr(W A_i),\quad \sum_i p_i\le M .
 \label{eq:joint-relax}
\end{equation}
\end{theorem}

\begin{proof}
The eigenvectors lie in the observed geometry span tensored with the frequency space. Compressing the projection onto the selected geometry span to the observed geometry span gives an admissible \(W\), even for exterior sites. As in Theorem~\ref{thm:response-sites}, \(p_i=\ip{e_i}{Pe_i}\le\tr(WA_i)\), so \eqref{eq:joint-relax} relaxes every physical design.

Give the mass constraint \(\sum_i p_i\le M\) a nonnegative multiplier \(\tau\). For fixed \(W\), the maximum of \(\sum_i(\lambda_i-\tau)p_i\) without that constraint equals \(\tr(W\sum_i(\lambda_i-\tau)_+A_i)\). Maximizing over \(W\) retains the top \(m\) eigenvalues by Lemma~\ref{lem:tail}, since the diagonal entries of a positive contraction lie in \([0,1]\) and sum to at most \(m\).

To see equality, write \(V(b)\) for the maximum in \eqref{eq:joint-relax} with real mass budget \(b\ge0\). The feasible sets are compact and increase with \(b\), so \(V\) is nondecreasing. Taking convex combinations of feasible choices shows concavity. Choose a supporting slope \(\tau\ge0\) at \(M>0\), or \(\tau=\|D\|\) at zero. Then every choice obeying the other constraints has
\(
 \sum_i\lambda_i p_i\le V(\sum_i p_i)\le V(M)+\tau(\sum_i p_i-M).
\)
Maximizing the penalized sum shows that this multiplier attains the bound.

Setting \(\tau=0\) gives the geometry tail, while replacing \(\Top_m\) by the full trace and cutting at the first omitted eigenvalue gives the ordinary rank tail. The KL conclusions follow from Theorems~\ref{prop:projection-cost} and~\ref{thm:response-sites}.
\end{proof}

For a fixed \(W\), filling the capacities \(\tr(WA_i)\) in descending eigenvalue order until the budget is exhausted or the capacities run out gives feasible weights. Thus a single threshold can exclude a cost, whereas a single feasible allocation can show that even the best threshold cannot exclude it. The latter does not produce a physical design. When \(m\) reaches the number of observed geometries, the site constraint in \eqref{eq:joint-relax} is redundant, and only the rank tail remains.

Conversely, if \({\rm ran}\,D\subset\mathcal H_g\otimes F\) with \(\dim F=l\) and \(M\ge lm\), only the geometry tail remains. Indeed \(\sum_i e_i\otimes e_i\preceq I_g\otimes\Pi_F\), with \(\Pi_F\) the orthogonal projection onto \(F\). Taking the frequency trace gives \(\sum_i A_i\preceq l I_g\), so \(\sum_i p_i\le l\tr W\le M\) automatically. Filling all capacities and optimizing \(W\) attains the geometry bound in the relaxation.

\paragraph{A strict improvement from separating the mean.}\label{app:reverse-capacity}
For comparison with the example in Section~\ref{sec:geometry}, take two geometry coordinates \(a,b\) and three frequency coordinates \(f_1,f_2,f_3\). Specify \(D_0=\phi(C_0)\) by three geometry blocks in the frequency basis,
\[
 \begin{pmatrix}3.28&0.96\\0.96&2.72\end{pmatrix},\qquad
 \begin{pmatrix}3.28&-0.96\\-0.96&2.72\end{pmatrix},\qquad
 \begin{pmatrix}3&0\\0&0\end{pmatrix}.
\]
All decimals here are exact. Take \(U\) with columns \((a+b)/2,(a-b)/2,0\), so \(UU^*=I/2\). Each block eigenvector gives a product row after scaling by \(\sqrt{\phi^{-1}(\lambda)}\) at its positive eigenvalue \(\lambda\). The chosen \(u\) lies in their span, so \(T^*\bar y=Ru\) is solvable.

The first two blocks have eigenvalues \(4,2\), with leading geometry directions \((4a\pm3b)/5\). At \(M=2,m=1\), the multiplier \(\tau=3\) gives an upper bound \(6+1.28\) on the captured score, since the partial trace above the threshold is \(\operatorname{diag}(1.28,0.72)\). Projection onto \(a\) allows weights \(0.64,0.64,0.72\) on the scores \(4,4,3\), attaining the bound. Thus \(J_{2,1}(D_0)=15-7.28=7.72\), rising to \(8.22\) on adding the mean tail.

In the basis \(a\otimes(f_1+f_2)/\sqrt2,\ b\otimes(f_1-f_2)/\sqrt2\), the affected block of \(D_y\) is the first displayed block plus \(0.5\) in every entry. Its leading eigenvalue is \(3.5+\sqrt{2.21}\), with squared weight \(p=0.5+0.14/\sqrt{2.21}\) on geometry \(a\). The complementary block with the two signs interchanged retains scores \(4,2\). Taking weights \(p,0.64,2-p-0.64\) on the altered leading mode, the unaltered leading mode and the score at three is feasible for the same projection onto \(a\). Hence
\[
 J_{2,1}(D_y)\le16-\big[6+0.64+(0.5+\sqrt{2.21})p\big]<8.18 .
\]
The comparison of these two relaxations leaves the ordering of optimal physical designs open.

\subsection{Covariance bounds on frequency slices}\label{sec:slices}

When computing \(u\) would require a full solve, we can use the joint covariance bound on its own. In any one frequency direction, both rows of a site project onto the same geometry line. On a product grid this limits the spectral mass a pair can capture. For coupled inputs we instead compress the observation operator to a fixed collection of slices. Since both arguments bound only \(\mathcal C(P)\), we may add the response tail in \eqref{eq:response-site-tail} in the tensor setting. Appendix~\ref{app:slice-proofs} gives the proofs.

\paragraph{Finite product covariance.}
For this product calculation return to unwhitened observation coordinates. Write \(K=LL^*\) for the observation Gram of the unwhitened observation map \(L\), \(P\) for orthogonal projection onto an inducing span, \(Q=LPL^*\), and \(E=K-Q\succeq0\). By~\eqref{eq:dec02-collapse}, the collapsed divergence satisfies \(2\Kstar(Q;y)\ge\tr\phi(K/v)-\tr\phi(Q/v)\).

For a Cartesian geometry--frequency design, suppose that \(L^*L\)
has a complete finite positive spectral system
\(e_{ji}=u_i\otimes f_j\) and eigenvalues \(g_i\eta_j\), where
\(g_1\ge\cdots\ge g_G\ge0\) are the geometry Gram eigenvalues
and \(\eta_j\ge0\) are those of the real paired frequency Gram.
Zeros may be appended to these lists. The factors include the
weights of the observation design. For unweighted observations
they are the eigenvalues of the unnormalized finite Grams.
Let \(a_{ji}=g_i\eta_j/v\).
Each physical site \((x,t)\) supplies
\(a(x)\otimes b_0(t)\) and \(a(x)\otimes b_1(t)\),
where \(a\) and \(b_0,b_1\) are the geometry and real frequency
features. The two induced rows must have this factorization,
but their sites need not lie in the observation support.

\newpage
\begin{proposition}[Per-frequency capacity]\label{prop:dec02-cap}
Let \(r=\rank P\le2m\), where \(m\) is the number of physical
inducing sites. Set \(w_{ji}=\langle e_{ji},Pe_{ji}\rangle\) on the positive spectrum and \(w_{ji}=0\) on padded indices.
Then
\begin{equation}
 0\le w_{ji}\le1,\qquad
 \sum_{j,i}w_{ji}\le r,\qquad
 \sum_i w_{ji}\le m \quad\text{for each }j.
\label{eq:auto-c1-15}
\end{equation}
For any nonnegative scores \(s_{ji}\) that are nonincreasing in \(i\),
\begin{equation}
 \begin{aligned}
 \sum_{j,i}s_{ji}w_{ji}
 &\le \inf_{\tau\ge0}\left\{r\tau+
       \sum_j\sum_{i\le\min(m,G)}(s_{ji}-\tau)_+\right\}\\
 &=\Top_r\{s_{ji}:i\le\min(m,G)\},
 \end{aligned}
\label{eq:dec02-cap}
\end{equation}
where \((z)_+=\max(z,0)\), and \(\Top_r\) sums the \(r\)
largest values, padding with zeros if necessary.
\end{proposition}

\begin{theorem}[Paired nonlinear spectral-tail bound]\label{thm:dec02-pair}
Under the finite product and paired-site hypotheses above, every
inducing set of \(m\) physical sites and every \(y\in\R^N\) satisfy
\begin{equation}
 2\Kstar(Q;y)\ \ge\
 C_m:=\sum_{j,i}\phi(a_{ji})
     -\Top_{2m}\{\phi(a_{ji}):i\le\min(m,G)\}.
\label{eq:dec02-nonlinear}
\end{equation}
The corresponding trace residual satisfies
\begin{equation}
 \tr(E)/v\ge \sum_{j,i}a_{ji}
             -\Top_{2m}\{a_{ji}:i\le\min(m,G)\}.
\label{eq:auto-c1-18}
\end{equation}
Writing \(B_m=\sum_{j,i}\phi(a_{ji})-\Top_{2m}\{\phi(a_{ji})\}\),
one has \(C_m\ge B_m\), with equality if \(m\ge G\).
\end{theorem}

For the product grid, \(J_{2m,m}(\phi(C_0))=C_m\). Indeed, the eigenvalues of the partial trace of the positive part in \eqref{eq:joint-capacity} are \(\sum_j(\phi(a_{ji})-\tau)_+\), decreasing in \(i\). Keeping the leading \(m\) and minimizing over \(\tau\) gives exactly \eqref{eq:dec02-cap} with \(r=2m\). The product calculation therefore needs only a sorted list. The coupled certificate below needs only small compressions and also applies without a global tensor factorization.

The unrestricted nonlinear tail \(B_m\) is the rank-\(2m\) necessary bound of Burt, Rasmussen and van der Wilk \cite[Lemma 27]{burt2020}. Equation~\eqref{eq:dec02-nonlinear} improves it precisely when the slice restriction displaces a leading score in favor of a strictly smaller one. The cap becomes inactive once the number of sites \(m\) reaches the number of geometries \(G\).

\paragraph{Coupled observations.}
Geometry-dependent frequency warping generally destroys the product eigensystem, yet both rows of a pair can still share one geometry direction in each native frequency slice. Compressing the actual observation covariance to these slices preserves the capacity argument under coupling.

\begin{theorem}[Coupled slice certificate]\label{thm:coupled-slice}
Let \(L:\mathcal H\to\R^N\) be the noise-whitened finite observation
operator, \(C=L^*L\). Suppose that a finite family of mutually orthogonal
finite-dimensional subspaces \(H_j\subset\mathcal H\) has the property
that for each allowable physical site \(z\) and each \(j\), the
projections of its two feature rows onto \(H_j\) span at most
one direction. Put \(C_j=\Pi_{H_j}C|_{H_j}\), and order its
eigenvalues decreasingly (padding with zeros if necessary).
If \(P\) projects onto the span of any \(m\) physical site pairs,
then
\begin{equation}
 2\Kstar(Q;y)\ge
 \sum_j\sum_{i>m}\phi(\lambda_i(C_j)),\qquad
 Q/v=LPL^*,\quad K/v=LL^* .
\label{eq:auto-c1-21}
\end{equation}
Here \(L=T\) in the notation of Section~\ref{sec:queries}. The response and noise follow the conventions of
\eqref{eq:dec02-collapse}. Site locations may be outside the
observed support if the stated feature property holds there.
\end{theorem}

In the signed tensor feature map, let \(G_X\) span the finitely many observed geometry features. Each member \(f_j\) of an orthonormal frequency family gives a finite slice \(H_j=G_X\otimes{\rm span}\{f_j\}\). The two projected rows from any site are multiples of \(\Pi_{G_X}a(x)\otimes f_j\), whether or not transformed frequencies form a common grid. A finite choice of orthogonal frequency directions suffices, using the actual compressions \(C_j\) of the observation operator. Taking the maximum of this certificate and the full rank-only tail avoids double-counting.

\input{sections/slice_proofs}

%% file: sections/equal_energy_proof.tex
\subsection{Spectral pairs and perturbation in Theorem~\ref{thm:equal-energy}}\label{app:energy-proof}

For \(k=2L\) choose \(k\) distinct frequencies in the interior of the allowed positive interval. For large \(m\), cross them with the \(m\) uniform cell midpoints of \([0,1/10]\) and take two copies of each complete observation. Here \(n=2mk\), \(N=2n\), \(v=1\), \(T\) is the unscaled observation map and \(B=I+TT^*\).

Let \(G_m=\sum_{i=1}^m a(x_i)\otimes a(x_i)\) and \(H_f\) be the analogous sum over the \(2k\) frequency features, so \(C_0=2G_m\otimes H_f\). The geometry feature covariance \(G\) for the uniform law on this interval has positive eigenvalues \(\gamma_i\sim A i^{-6}\) with \(A>0\) by rescaling Lemma~\ref{lem:matern}. In operator norm
\[
 \|m^{-1}G_m-G\|=O(m^{-2}).
\]
In one dimension the finite fourth moment of \eqref{eq:scalar-gap-transfer-1} permits two derivatives of the Fourier feature in Hilbert norm by dominated convergence. The outer product has bounded second derivative in operator norm, so integrating the Taylor remainder over each cell gives the midpoint estimate. By min--max the eigenvalues of \(G_m\) are \(m\gamma_i+O(m^{-1})\) uniformly in \(i\), with zero padding.

We can choose \(k\) orthonormal frequency eigenvectors \(f_j\) with eigenvalues \(\eta_j>0\) because the \(k\) real frequency rows are independent. Indeed, after removing \(e^{-\alpha r}\), the first \(k\) even derivatives at zero of a vanishing cosine combination give a Vandermonde system in the distinct \(t_i^2\). For each \(j\) and \(a\in\{1/3,3/4\}\), take a geometry index asymptotic to \((2mA\eta_j/a)^{1/6}\). Rounding and shifting by at most \(2k\) makes all \(2k\) indices distinct, even for coincident eigenvalues. For sufficiently large \(m\), the corresponding orthonormal product eigenvectors
\[
 h_{j,\pm}=g_{j,\pm}\otimes f_j,\qquad
 C_0h_{j,\pm}=\lambda_{j,\pm}h_{j,\pm}
\]
have \(1/4<\lambda_{j,-}<1/2<\lambda_{j,+}<1\), since the two eigenvalues tend to \(1/3\) and \(3/4\). All geometry vectors \(g_{j,\pm}\) are mutually orthogonal.

\emph{Removing repeated coordinates.}
Keeping the two compact parameter intervals and the observation-space vectors in the paths fixed, recompute \(B\) and the normalizations for perturbed sites. Both paths still give \(y^\top B^{-1}y=N\). The opposite strict endpoint signs of the remaining energy constraint persist, as do the uniform strict inequalities for the specified feasible spans and the two spectral tails.

For continuity, work in the common tensor feature space. The finite sums defining \(T\) vary continuously in operator norm and \(B\succeq I\), so the means vary continuously in Hilbert norm and their matricizations in Hilbert--Schmidt norm. Thus \(UU^*\) varies continuously in trace norm, as does \(D_y\) by continuous functional calculus and a common finite rank bound. The leading eigenspace is isolated at amplitude one, and the nonzero trial vectors defining the spans remain independent whenever two are used. Compactness makes these controls uniform along each path. We can therefore perturb every record into the interior with all geometries distinct and all frequencies distinct, then solve the remaining scalar equality anew on each path.

%% file: sections/response_laws.tex
\subsection{Model-generated responses on compact and expanding domains}\label{app:response-laws}

\begin{proposition}[The role of the observation domain]\label{prop:typical}
Let the centered \(y\) have law \(\mathcal N(0,B)\), with fixed \(v>0\) and \(N=2n\). In both statements the design may depend on \(y\).
\begin{enumerate}
\item If all observation feature pairs, across all sample sizes and designs under consideration, belong to a common totally bounded subset of \(\mathcal H\oplus\mathcal H\) and all observed sites are admissible, then for every \(\epsilon,\delta>0\) there is a finite \(m\) such that for each \(n\) and each such sample, there is a Borel event of probability at least \(1-\delta\) on which \(m_*(y,N\epsilon)\le m\).
\item Use the kernel of Theorem~\ref{thm:fixed-budget-separation} but set \(v=4\) and take \(x_i=t_i=n^2 i\), \(1\le i\le n\). Permit arbitrary physical locations with this tensor kernel. At \(\kappa=0.01N\), on Borel events with probability tending to one,
\[
  r_{\rm cov}=0,\qquad r_{\rm lin}=1,\qquad
  r_{\rm free}>n/5,\qquad m_*>n/5 .
\]
\end{enumerate}
\end{proposition}
\begin{proof}
The covering proof following Theorem~\ref{thm:equal-energy} gives the first claim by taking \(2\eta^2\le v\epsilon\delta\), using the model-averaged trace bound \cite{burt2020}. This part requires only a centered response with covariance \(B\). For each sample the passing event for the fixed design is Borel by continuity in \(y\).

For the second claim, let \(G_n\) be the geometry Gram, \(H_n\) the frequency Gram of the \(2n\) rows before noise scaling, and \(X_n=TT^*\) the whitened observation Gram. As \(n\to\infty\), in operator norm,
\[
 G_n=I_n+o(1),\qquad H_n=\tfrac12 I_{2n}+o(1),\qquad
 X_n=\tfrac18 I_{2n}+o(1).
\]
The off-diagonal geometry entries decay exponentially up to a quadratic factor. In frequency, \eqref{eq:auto-preliminaries-01} bounds the reflected terms and the ordinary terms between distinct sites uniformly by \(O(n^{-2})\), while the ordinary kernel equals one at the same site. Summing absolute row errors gives \(o(1)\) in all three displays, using \(v=4\) for the last. Hence \(\tr\phi(X_n)=2n(\phi(1/8)+o(1))<0.04n\) eventually, and the oracle gives \(r_{\rm lin}\le1\).

Put \(B_0=B/v=I+TT^*\). Take \(\xi\sim\mathcal N(0,I_{2n})\), \(\bar y=B_0^{1/2}\xi\), \(z=B_0^{-1/2}\xi\). The feature mean \(u=T^*z\) is a sum of \(n\) tensors. Its matrix \(U\) is the product of the geometry synthesis map, the \(n\times2n\) block matrix with disjoint rows \(z_i^\top/2\) (each \(z_i\) contains the two coefficients at site \(i\)), and the frequency analysis map. Their outside Gram matrices are \(G_n,H_n\). Thus for every \(m\le n\),
\[
 \operatorname{Tail}_m(UU^*)\ge
 \frac{\lambda_{\min}(G_n)\lambda_{\min}(H_n)}4
 \min_{|I|=n-m}\sum_{i\in I}\|z_i\|^2 .
\]
Indeed, removing the frequency map first costs its smallest Gram eigenvalue by positive semidefinite order. For the geometry map use the equal nonzero spectra of \(LL^*\) and \(L^*L\) and the same argument. The middle matrix has squared singular values \(\|z_i\|^2/4\).

Now \(\|z-\sqrt{8/9}\,\xi\|=o_{\mathbb P}(\sqrt n)\) by the spectral bound and \(\|\xi\|=O_{\mathbb P}(\sqrt n)\). Cauchy--Schwarz bounds the sum of absolute differences of the squared block norms by \(o_{\mathbb P}(n)\), simultaneously controlling every subset. By the weak law, the fraction of blocks with \(\|\xi_i\|^2\ge1\) converges in probability to \(e^{-1/2}\) since the squared norms are independent \(\chi^2_2\). Discarding at most \(n/5\) blocks therefore leaves
\[
 n^{-1}\operatorname{Tail}_{\lfloor n/5\rfloor}(UU^*)
 \ge (e^{-1/2}-1/5)/9-o_{\mathbb P}(1).
\]
The constant exceeds \(0.04\). By finite-dimensional continuity, the event that the displayed normalized tail exceeds \(0.04\) is Borel, and its probability tends to one. On this event Theorem~\ref{thm:response-sites} excludes every such site budget, including the empty design. Every rank-zero span has \(Q=0\) and hence the same loss as the empty design.
\end{proof}

Here \(O_{\mathbb P}\) and \(o_{\mathbb P}\) refer only to the Gaussian response for the specified deterministic triangular array. The construction relies on expanding geometry and frequency scales and falls outside the fixed frequency window of the interconnect experiments.

%% file: sections/slice_proofs.tex
\subsection{Proofs of the slice bounds}\label{app:slice-proofs}

\begin{proof}[Proof of Proposition~\ref{prop:dec02-cap}]
Orthogonal projection and Bessel's inequality give the first two bounds. For fixed \(j\), the two rows of a site project onto at most one geometry direction in \(\mathcal H_g\otimes f_j\), so the image of the inducing span in that slice has dimension at most \(m\). The slice compression of \(P\) is a positive contraction on this image, hence has trace at most \(m\). Restriction to the listed spectral coordinates preserves that bound.

For any \(\tau\ge0\), the captured score is at most \(r\tau+\sum_{j,i}(s_{ji}-\tau)_+w_{ji}\). In each slice, fractional mass at most \(m\), with every weight at most one, maximizes its sum on the largest \(\min(m,G)\) nonnegative scores. This proves the inequality. For equality take \(\tau\) between the \(r\)-th and \((r+1)\)-st largest truncated values, or \(\tau=0\) if at most \(r\) values are positive. For \(r=0\), choose \(\tau\) at least the maximum score.
\end{proof}

\begin{proof}[Proof of Theorem~\ref{thm:dec02-pair}]
The nonzero spectrum of \(Q/v\) equals that of
\(P(L^*L/v)P\) on the inducing span. Let
\(\{v_l\}_{l=1}^r\) be an orthonormal eigenbasis of that compression,
with eigenvalues \(q_l\). Since the weights
\(|\langle v_l,e_{ji}\rangle|^2\) sum to at most one, any missing
mass can be assigned to eigenvalue zero. Scalar convexity and
\(\phi(0)=0\) give
\begin{equation}
 \phi(q_l)\le\sum_{j,i}\phi(a_{ji})
                         |\langle v_l,e_{ji}\rangle|^2 .
\label{eq:auto-c1-19}
\end{equation}
Summing over \(l\) and applying Proposition~\ref{prop:dec02-cap}
with score \(s_{ji}=\phi(a_{ji})\) shows
\begin{equation}
\tr\phi(Q/v)\le\Top_{2m}\{\phi(a_{ji}):i\le\min(m,G)\},
\label{eq:auto-c1-20}
\end{equation}
because \(\phi\) is nonnegative and increasing. Substitution in \eqref{eq:dec02-collapse} proves the claim. In fact the argument bounds \(\mathcal C(P)\) alone, so \(\Delta_y\) can be retained on the right. Using the linear score \(a_{ji}\) gives the trace certificate, while removing the slice constraint gives \(B_m\). If \(m\ge G\), the truncated list already contains every score.
\end{proof}

\begin{proof}[Proof of Theorem~\ref{thm:coupled-slice}]
Write \(S=\operatorname{ran}P\). In each \(H_j\), the subspace
\(W_j=H_j\ominus\Pi_{H_j}S\) has codimension at most \(m\)
and satisfies \(W_j\perp S\). The \(i\)-th eigenvalue of the
compression onto \(W_j\) is at least
\(\lambda_{i+m}(C_j)\) by the compression min--max principle
\cite{fanpall1957}. Collect the compressed eigenbases from
these mutually orthogonal slices into one orthonormal family.
For every member \(u_l\), the Rayleigh quotient of
\(R=(I-P)C(I-P)\) coincides with that of \(C\). Scalar Jensen's inequality \cite{hansenpedersen2003} gives
\begin{equation}
 \sum_l\phi(\langle u_l,Ru_l\rangle)\le\tr\phi(R)
\label{eq:auto-c1-22}
\end{equation}
since \(\phi(0)=0\). The nonzero eigenvalues of \(R\) are those of
\(E/v=L(I-P)L^*\). The determinant identity
\eqref{eq:dec02-dir} gives \(2\Kstar\ge\tr\phi(E/v)\). Indeed,
\(E^{1/2}(Q+vI)^{-1}E^{1/2}\preceq E/v\),
so its log determinant increment is at most
\(\log\det(I+E/v)\). Combining these inequalities and
monotonicity of \(\phi\) gives the claimed slice sum.
\end{proof}

%% file: sections/prior_details.tex
\section{Prior approximation for composite kernels}\label{app:prior-all}

\subsection{Real features and the frequency spectrum}

For a finite set of sites \(A\) write \(P_A\) for the orthogonal projection onto all its rows and \(J_\mu(A)=J_\mu(P_A)\). For a set of individual components \(S\), \(P_S\) projects onto just those components. We use \(+\infty\) for an infeasible minimum.

\begin{lemma}[Positive covariance and Schur residual]\label{lem:gram}
The kernel \eqref{eq:blocks} is positive semidefinite. The residual after
conditioning on the selected rows is a positive semidefinite Gram matrix.
\end{lemma}
\begin{proof}
Use the frequency feature \(f_t(r)=e^{-\alpha r-itr}\) on \(r\ge0\), with
complex inner product linear in its first argument. Integration gives
\(\ip{f_t}{f_u}=k_f(t,u)\) and \(\norm{f_t}^2=V\).
Tensoring with a real feature representation of \(g\) and separating the real and imaginary parts of the frequency feature yields a real Gram with the four blocks in \eqref{eq:blocks}. In particular the pseudo-covariance is \(\widetilde C\). The two squared row norms sum to
\(Vg(x,x)\).

For a finite collection of rows, decompose each feature into its projection
and orthogonal remainder. Orthogonality yields \(K=Q+E\), where both
matrices are Gram matrices. If the selected Gram is nonsingular, the normal
equations give \(Q=K_{:A}K_{AA}^{-1}K_{A:}\), with the index \(A\) here
understood as the selected scalar rows. The projection definition also
applies to singular selected Grams.
\end{proof}

Equivalently, the unitary change of coordinates between \((R,I)\) and \((R+iI,R-iI)/\sqrt2\) identifies the signed complex covariance, with equal weight on two labelled copies at \(t\) and \(-t\), as the complexification of \eqref{eq:blocks}. Identifying coincident points under the scalar pushforward can change the nullspace but preserves every nonzero eigenvalue, since the feature covariance is unchanged.

The Green-capacity argument for the frequency factor is closely related to classical Hardy-space width theory \cite{li2014}.
\begin{lemma}[Cauchy--Schur factorization]\label{lem:schur}
For distinct real nodes \(u_1,\ldots,u_m\), the residual of the normalized
kernel \(\widehat k=ck_f\) is
\begin{equation}
 R_m(t,s)=B_m(t)\overline{B_m(s)}\widehat k(t,s),\quad
 B_m(t)=\prod_{j=1}^m\frac{i(t-u_j)}{c+i(t-u_j)}.
\label{eq:auto-appendix-01}
\end{equation}
In particular, the original kernel has residual diagonal
\begin{equation}
 V|B_m(t)|^2=V\prod_{j=1}^m\frac{(t-u_j)^2}{c^2+(t-u_j)^2}.
\label{eq:auto-appendix-02}
\end{equation}
\end{lemma}
\begin{proof}
A common denominator in the Schur complement gives the one-node formula. If the formula holds at step \(m\), the next Schur complement is
\begin{equation}
R_{m+1}(t,s)=R_m(t,s)-
\frac{R_m(t,u_{m+1})R_m(u_{m+1},s)}{R_m(u_{m+1},u_{m+1})}.
\label{eq:auto-appendix-03}
\end{equation}
The previous product factors cancel in the quotient because the new node
is distinct. Applying the one-node identity to the remaining normalized
kernel proves the induction. At a selected node the residual is zero.
\end{proof}

\begin{lemma}[Frequency spectral rate and Fekete construction]\label{lem:freq}
Let \(I\) be a nondegenerate compact interval, and define
\begin{equation}
 G_c(h)=-\tfrac12\log\frac{h^2}{h^2+c^2},\quad G_c(0)=+\infty,\qquad
 W_I=\inf_{\nu\in\mathcal P(I)}\iint G_c(t-u)\,d\nu(t)d\nu(u).
\label{eq:auto-appendix-04}
\end{equation}
For every \(0<q<W_I\) there is a constant \(D_q\), independent of \(m\), such that for every integer \(m\ge1\) there are \(m\)
distinct nodes in \(I\) with \(\sup_I|B_m|^2\le D_qe^{-2mq}\).
If a finite measure \(\nu_0\) supported on \(I\) dominates a positive multiple of
Lebesgue measure there, then the ordered eigenvalues and trace tails of the \emph{scalar complex} integral operator with kernel \(k_f\) on \(L^2(I,\nu_0;\mathbb C)\) have logarithmic slope \(-2W_I\).
\end{lemma}
\begin{proof}
Fix \(q<W_I\). For some finite height \(T\) the minimum energy for \(G_c\wedge T\) exceeds \(q\). Otherwise, by compactness of probability measures on \(I\), we could take a weakly convergent subsequence of approximate minimizers as \(T\to\infty\). Testing against each fixed continuous truncation and then applying monotone convergence would give a limit of untruncated energy at most \(q\), contradicting the definition of \(W_I\). Positivity follows from the positive minimum of \(G_c\) on nonzero differences in the bounded interval. The uniform law has finite energy because the difference of two independent draws has bounded density and the singularity of \(G_c\) is logarithmic.

For the lower integral bound, let \(I=[a,a+\ell]\).
A finite-energy probability \(\nu\) has no atoms. For \(\delta>0\)
small, shrink its support by \(s=1-2\delta/\ell\) and smooth via
\(x\mapsto a+\delta+s(x-a)+\delta U\), with \(U\) independent
uniform on \([-1,1]\). The smoothed law remains on \(I\) and is bounded
by \((2\delta)^{-1}\) times restricted Lebesgue measure, hence by
a finite multiple of the reference measure. Its actual pair energy
is the original pair integral of the average
\(G_c(sh+\delta(U-U'))\), where \(h=x-x'\) and \(U'\) is independent.
The logarithmic smoothing estimate
\begin{equation}
 0\le {\mathbb E}G_c(sh+\delta(U-U'))
 \le G_c(h)+\log 4+1+\log 2
\label{eq:auto-appendix-05}
\end{equation}
holds for \(h\ne0\) along the sequence \(\delta=\ell/[8(n+1)]\). The average converges pointwise to \(G_c(h)\). Indeed \(G_c(z)-G_c(h)\le\log_+(|h|/|z|)\). If \(|h|\ge4\delta\) then \(|sh+\delta(U-U')|\ge |h|/4\). Otherwise scale by \(\delta\) and use the density bound \(1/2\) for \(U-U'\) and \(\int_{-1}^1-\log|r|\,dr=2\). Dominated convergence gives bounded-density probabilities with energy arbitrarily close to the minimum. Jensen's inequality for their product law yields the lower exponential rate for the Fredholm integral, since density domination costs only a factor exponential in \(n\). Truncation gives the matching upper rate.

Choose \(m+1\) nodes maximizing the product of the squared Cauchy distance factors. The product is continuous on a compact Cartesian product and positive for distinct nodes, so a maximizer exists and its nodes are distinct. Applying the truncated-energy estimate with \(q<W_I\) and height \(T\) to their empirical probability measure shows that the largest untruncated off-diagonal row energy is at least \((m+1)q-T\). Delete the corresponding point. Replacing it by any \(t\in I\) cannot increase the maximizing product, so the remaining product is bounded by \(e^{-2((m+1)q-T)}\). Lemma~\ref{lem:schur} then bounds the integrated residual for every finite measure supported on \(I\).

For the spectral statement, the Cauchy determinant identity gives the
Fredholm coefficient of the integral operator for the scalar kernel and reference measure \(\nu_0\) as
\[
 e_n=\frac{V^n}{n!}\int_{I^n}
  \exp\Big(-\sum_{i\ne j}G_c(t_i-t_j)\Big)\,d\nu_0^{\otimes n}.
\]
Indeed the integrated Gram determinant divided by \(n!\) equals the elementary symmetric sum of order \(n\). For finite feature truncations this follows by Cauchy--Binet and orthogonalization, and the limit follows from bounded diagonal and convergence of the positive trace tails. Truncating at height \(T\) gives the upper bound with exponent \(-n^2q+nT\) besides factors of order \(e^{O(n\log n)}\). For a probability of energy \(\le W_I+\eta\) dominated by \(D_\eta\nu_0\), Jensen gives the lower bound \(V^nD_\eta^{-n}\exp[-n(n-1)(W_I+\eta)]/n!\). Let \(q\uparrow W_I\) and \(\eta\downarrow0\) after taking the limit in \(n\). Hence \(\log e_n/n^2\to-W_I\).

Index from zero and put \(P_n=\prod_{j<n}\lambda_j\). For fixed \(0<q<W_I\), the point construction and Lemma~\ref{lem:tail} for the complex scalar features give \(\sum_{j\ge m}\lambda_j\le C e^{-2mq}\). In the symmetric sum, terms with an index at least \(m=\lceil Ln^2\rceil\) total at most \((\sum_{j\ge m}\lambda_j)(\sum_j\lambda_j)^{n-1}/(n-1)!\). For \(2Lq>W_I\) this contribution is \(o(e_n)\).

At most \(m^n=e^{O(n\log n)}\) terms remain, each bounded by \(P_n\). Since \(P_n\le e_n\), we get \(\log P_n/n^2\to-W_I\).
Consequently, for \(a_j=-\log\lambda_j\),
\(\sum_{j<n}a_j/n^2\to W_I\).
Monotonicity implies
\begin{equation}
 \sum_{j<n}a_j-\sum_{j<n-k}a_j\le ka_n
 \le\sum_{j<n+k}a_j-\sum_{j<n}a_j.
\label{eq:auto-appendix-06}
\end{equation}
Take \(k=\lfloor n/h\rfloor\) for fixed \(h\ge2\) and then
\(h\to\infty\). This gives \(a_n/n\to2W_I\).
The trace tail is bounded below by its first term and above by a geometric
series of slope arbitrarily close to \(-2W_I\), proving the assertion.
\end{proof}

Uniform mass on \([0,W]\) in the two-component problem, for example, gives uniform mass on \([-W,W]\) in the scalar complex representation, changing the interval in the energy problem.

For upper bounds we can use the Cayley expansion, whose complex coefficients in a real orthonormal basis are \(\sqrt c\,(it)^j/(c+it)^{j+1}\), \(j\ge0\). Summing the geometric series recovers \(k_f\), and reversing \(t\) conjugates the coefficients. Each retained index gives one real direction in the paired model. The squared error after \(n\) terms on \(|t|\le W\) is at most \(Vq_f^n\), with \(q_f=W^2/(c^2+W^2)<1\).

\subsection{Spectral tails and ordinary points}

The spectral identity in \eqref{eq:free-scalar-residual-budget} and the following transfer argument complement Lemma~\ref{lem:dpp}.

\begin{lemma}[Optimal spectral residual]\label{lem:tail}
Suppose the paired feature rows are measurable with integrable squared
norms. Let \(\Sigma=\int\sum_b\phi_b(z)\otimes\phi_b(z)\,d\mu(z)\)
and let its positive eigenvalues, with multiplicities, be
\(\lambda_1\ge\lambda_2\ge\cdots\).
Then
\begin{equation}
 \inf_{\rank P\le r}J_\mu(P)=T_r:=\sum_{j>r}\lambda_j .
\label{eq:auto-appendix-07}
\end{equation}
In particular \(T_{2|A|}\le J_\mu(A)\).
\end{lemma}
\begin{proof}
The rank-one Bochner integral defines a positive self-adjoint trace-class
operator. For an orthonormal eigenbasis, the residual trace is
\(\sum_j\lambda_j(1-\norm{Pe_j}^2)\).
The coefficients \(\norm{Pe_j}^2\) lie in \([0,1]\) and sum to at most \(r\), so their weighted sum is largest when the \(r\) leading eigenvalues each receive unit mass. Projection onto the corresponding eigenvectors attains the tail. A paired set has rank at most \(2|A|\).
\end{proof}

\begin{lemma}[Continuous transfer]\label{lem:transfer}
If \(X\) is compact, the feature rows are continuous, and \(\mu\) is a
probability measure, a finite-rank feature approximation with rank \(r\)
and uniformly bounded integrated residual can be converted to actual
paired locations with at most \(2r\) locations and a residual within twice
that bound plus an arbitrary positive quadrature error.
\end{lemma}
\begin{proof}
For any orthogonal complement projection \(R\),
\begin{equation}
 |\norm{Ru}^2-\norm{Rv}^2|\le(\norm{u}+\norm{v})\norm{u-v}.
\label{eq:auto-appendix-09}
\end{equation}
Compactness gives a uniform bound and a common modulus of continuity for all paired residual functions, including the fixed feature truncation. A finite ball cover and a continuous partition of unity yield a weighted quadrature that approximates these functions simultaneously. Approximating its weights by rational numbers and repeating representatives gives an equal-weight sample. Apply Lemmas~\ref{lem:tail} and~\ref{lem:dpp} to the normalized sample Gram, complete the selected physical pairs and use the same uniform quadrature bound to transfer the residual to \(\mu\). The number of selected points is independent of the size of the auxiliary sample.
\end{proof}

\subsection{Geometric spectral laws}\label{app:geo}
The radial Mat\'ern asymptotics follow the classical spectral theory of stationary kernels \cite{widom1963,widom1964,seeger2008,seeger2019addendum}. We record the leading constant for our Fourier convention and unit-box normalization.

\begin{lemma}[Radial Mat\'ern spectral law]\label{lem:matern}

For Lebesgue measure on \([0,1]^d\), the radial kernel
\begin{equation}
 g(x,x')=s(1+\kappa h+\kappa^2h^2/3)e^{-\kappa h},
 \quad h=\norm{x-x'},\quad \kappa,s>0
\label{eq:auto-appendix-10}
\end{equation}
has ordered eigenvalues
\begin{equation}
 \lambda_n\sim \omega_d^{1/p}c_d n^{-1/p},\quad p=\frac d{d+5},
 \qquad
 c_d=\frac{s\kappa^5(4\pi)^{d/2}\Gamma((d+5)/2)}
 {\Gamma(5/2)(4\pi^2)^{(d+5)/2}},
\label{eq:auto-appendix-11}
\end{equation}
where \(\omega_d\) is the Euclidean unit-ball volume.
\end{lemma}
\begin{proof}
Under the convention \(e^{2\pi i\xi\cdot x}\), Gaussian integration of the Gamma representation of \((\kappa^2+4\pi^2\|\xi\|^2)^{-(d+5)/2}\) gives the density \eqref{eq:scalar-gap-transfer-1} with \(a=\kappa,s_g=s\), asymptotic to \(c_d\|\xi\|^{-(d+5)}\). To transfer the count from a torus to a box, write \(N_A(t)\) for the number of eigenvalues of a positive operator \(A\) greater than \(t\). On the torus of side \(L>1\) with Lebesgue measure, periodization gives eigenvalues \(f(\|k\|/L)\) for \(k\in\mathbb Z^d\). Thus \(t^pN_{\rm per}(t)\to L^d\omega_dc_d^p\) by lattice counting.

Compression to the unit box can only decrease the count. For a lower bound, take \(0<\theta<L^{-d}\) and restrict the span of the \(m=N_{\rm per}(t/\theta)\) modes above \(t/\theta\) to this box. Its concentration matrix has spectrum in \([0,1]\) and trace \(mL^{-d}\), so at least \(m(L^{-d}-\theta)/(1-\theta)\) eigenvalues exceed \(\theta\). The compression dominates \(t/\theta\) times the restriction of the spectral projector, whose nonzero eigenvalues are those of the concentration matrix. This gives a lower count at \(t\).

For fixed \(L>1\), the sum of nonzero images is smooth on a neighborhood of the box difference set, with uniform convergence of all derivatives by exponential decay and separation from zero. Its singular-value count is \(o(t^{-p})\). Indeed, partition the first variable into cubes of side \(1/j\) and use a Taylor polynomial of degree \(r-1\) in each, with fixed \(r>d/p\). The uniform remainder gives rank \(O_{L,r}(j^d)\) and operator error \(O_{L,r}(j^{-r})\), so it suffices to take \(j\) of order \(t^{-1/r}\) with a large enough constant.

The min--max inequalities for adding this perturbation compare counts at \((1\pm\eta)t\) up to its singular count at \(\eta t\), \(0<\eta<1\). Let \(t\downarrow0\), then \(\eta\downarrow0\), then \(L\downarrow1\) with fixed \(\theta<1\), and finally \(\theta\uparrow1\). Both bounds yield \(t^pN(t)\to\omega_dc_d^p\), giving the formula by inversion.
\end{proof}

\begin{lemma}[Bounded-interval Gaussian spectrum]\label{lem:rbf}
For \(g(x,x')=e^{-(x-x')^2/2}\) on a bounded interval with a finite
measure dominating a fixed positive multiple of Lebesgue measure on a nondegenerate
subinterval, \(-\log\lambda_n\sim n\log n\).
\end{lemma}
\begin{proof}
After standardizing the support, the inner products of the Taylor features \(a_j(x)=e^{-x^2/2}x^j/\sqrt{j!}\) reproduce the Gaussian kernel, with a factorial tail \(C B^m/m!\) after rank \(m\). For the lower bound, separated sampling on the subinterval
and the Lagrange coefficient formula give a polynomial norm comparison with constant \(C_0/(n^3C_1^n)\). To see this, choose one point in the middle third of each of \(n\) equal subintervals where the squared polynomial is bounded by its average on that third. The values are bounded by \(C\sqrt n\) times its Lebesgue \(L^2\) norm. At point \(j\) the interpolation denominator has modulus at least \((c_1/n)^{n-1}(j-1)!(n-j)!\ge c_2^n\) for fixed \(c_2>0\). The sum of absolute numerator coefficients is at most \((1+\sup|x|)^{n-1}\). Summing the \(n\) interpolation terms proves the comparison for the squared coefficient norm. The Gaussian envelope is uniformly
positive on the subinterval and coefficient normalization costs at most
\((n-1)!\). Hence the covariance on the first \(n\) feature directions has coercivity at least \(C_2/[n^3 C_1^n(n-1)!]\). The min--max principle gives the required eigenvalue lower bound, and Stirling's formula applied to both bounds gives the logarithmic limit.
\end{proof}

\begin{lemma}[Radial RQ spectral rate]\label{lem:rq}
For \(g(x,x')=(1+a\norm{x-x'}^2)^{-p}\), \(a,p>0\), and unit-box
Lebesgue measure in dimension \(d\ge1\), the actual radial operator
satisfies \(-\log\lambda_n=\Theta(n^{1/d})\).
\end{lemma}
\begin{proof}
The Gamma mixture
\begin{equation}
 (1+ah^2)^{-p}=\Gamma(p)^{-1}\int_0^\infty
 u^{p-1}e^{-u}e^{-auh^2}\,du
\label{eq:auto-appendix-12}
\end{equation}
gives its Fourier density through Gaussian transformation. Up to fixed
positive factors the density is
\(\int_0^\infty u^{p-1-d/2}
 e^{-u-\pi^2\norm{\xi}^2/(au)}\,du\).
For large \(r=\|\xi\|\) the density admits two-sided exponential envelopes. Integrating over \(r\le u\le2r\) gives the lower bound. For the upper bound use half the exponent to obtain \(e^{-\pi r/\sqrt a}\) by the arithmetic--geometric mean inequality, then bound the remaining integral by its finite value at \(r=1\). The total mass equals the unit diagonal.

The mass outside \(\|\xi\|\le H\) is exponentially small, while on the retained ball the order-\(m\) Taylor remainder for \(e^{2\pi i\xi\cdot x}\) is bounded by \((2\pi\sqrt d\,H)^m/m!\). Taking \(m=\lceil D H\rceil\) with a sufficiently large fixed \(D\) and using monomials of total degree below \(m\) gives rank \(O(H^d)\) and residual \(O(e^{-cH})\), proving the upper eigenvalue envelope.

For the lower envelope, extend a test function by zero outside the box. On the radius-\(R\) ball the RQ density is bounded below by a constant times \(e^{-kR}\) (use the same integral on \(1\le u\le2\) near the origin). Outside that ball the Mat\'ern density is \(O(R^{-(d+5)})\). Plancherel and the density comparison with a
Mat\'ern kernel therefore give, for \(R\ge1\),
\begin{equation}
 \ip{f}{Uf}\le A e^{kR}\ip{f}{Tf}
       +B R^{-(d+5)}\norm{f}^2,
\label{eq:auto-appendix-13}
\end{equation}
where \(U\) is the unit-scale radial Mat\'ern operator and \(T\) the RQ
operator on the same box. On the first \(n\) eigendirections of \(U\),
Lemma~\ref{lem:matern} supplies coercivity \(c_0n^{-(d+5)/d}\).
Take \(R=D n^{1/d}\) with \(D\) large enough that the remainder is at
most half this value. Rearranging yields coercivity of \(T\) at least
\begin{equation}
 \frac{c_0}{2A}n^{-(d+5)/d}e^{-kDn^{1/d}}
 \ge e^{-C n^{1/d}}
\label{eq:auto-appendix-14}
\end{equation}
for sufficiently large \(n\). Min--max and the upper envelope give the
result.
\end{proof}

\subsection{Rates for the three geometry kernels}\label{app:rate-proofs}

The lower bounds hold even for unrestricted linear information, while the upper bounds use complete pairs. Together they give the common orders in Table~\ref{tab:kernel-budget}.

\begin{theorem}[Mat\'ern--\Szego{} budget]\label{thm:matern}
Use the radial Mat\'ern-\(5/2\) kernel \eqref{eq:scalar-gap-matern} with \(a,s_g>0\). Assume \(d\ge1\), the geometry marginal is Lebesgue measure on the unit
box, and \(|t|\le W\). Then every paired design attaining error \(\eps\)
uses \(\Omega(\eps^{-d/5})\) physical points.
If the admissible inducing domain contains the geometry box crossed
with the bounded frequency band used in the construction (including its
required physical representatives), then
\(m_\mu(\eps)=\Theta(\eps^{-d/5})\).
\end{theorem}

For Mat\'ern geometry the order is that of the radial phase-space count \cite[Appendix III]{seeger2008}. The analytic cases use the compact-domain estimates of Appendix~\ref{app:geo} and a product subbox for the lower bound \cite{bach2002,belkin2018}.

\begin{theorem}[Gaussian--\Szego{} budget]\label{thm:rbf}
Let \(X\) be compact, let the geometry and transformed-frequency maps
be continuous, and let their joint pushforward measure dominate a
positive multiple of Lebesgue product measure on a nondegenerate
frequency interval crossed with a full-dimensional geometry subbox.
For \(d\ge1\), the whitened kernel \(g(x,x^\prime)=\exp(-\|x-x^\prime\|^2/2)\) and \(L=\log(1/\eps)\),
\begin{equation}
 m_\mu(\eps)=\Theta\left(\frac{L^{d+1}}{(\log L)^d}\right).
\label{eq:auto-c1-06}
\end{equation}
\end{theorem}

\begin{theorem}[Radial RQ--\Szego{} budget]\label{thm:rq}
Under the hypotheses of Theorem~\ref{thm:rbf}, with a radial RQ
geometry kernel \(g(x,x^\prime)=(1+a\|x-x^\prime\|^2)^{-p}\), \(a,p>0\),
\begin{equation}
 m_\mu(\eps)=\Theta(L^{d+1}),\qquad L=\log(1/\eps).
\label{eq:auto-c1-07}
\end{equation}
\end{theorem}

\begin{proof}[Proof of Theorem~\ref{thm:matern} (Mat\'ern geometry)]
For necessity, let \(h=\sqrt c f_0\), whose squared overlaps with the
two real frequency rows sum to
\(c/(c^2+t^2)\ge b=c/(c^2+W^2)>0\).
This test direction does not require zero frequency to be observed.
Embed each geometry eigendirection into the joint feature space by
tensoring with \(h\). Integration against the geometry marginal shows
that the joint covariance quadratic form on this subspace dominates
\(b\) times the geometry form, even when the joint measure couples
geometry and frequency. Intersect the span of the first \(n\) geometry
eigendirections with the kernel of a rank-\(r\) joint projection. This
intersection has dimension at least \((n-r)_+\), and Bessel's
inequality gives \(J_\mu(P)\ge(n-r)_+b\lambda_n\), where \(\lambda_n\)
is the geometry eigenvalue. The radial Mat\'ern spectral law
(Lemma~\ref{lem:matern}) gives \(\lambda_n\asymp n^{-(d+5)/d}\).
Take \(n=2(r+1)\) to obtain
\(J_\mu(P)\ge C(r+1)^{-5/d}\). For a paired design \(r\le 2m\),
which proves the necessary order.

For sufficiency, take nested geometry grids at level \(j\), of size
\(O(2^{dj})\) and squared feature approximation error \(O(2^{-5j})\).
The latter estimate follows from local degree-two polynomial reproduction
and the order-five remainder of the radial Mat\'ern expansion. For example, a tensor product of three-point Lagrange stencils on a nested mesh, with one-sided stencils at the boundary, has uniformly bounded coefficients. In the double residual sum the terms of degrees zero, two and four in the displacement vanish, since each monomial has degree at most two in at least one argument. All stencil distances are \(O(2^{-j})\), giving the stated remainder.
If \(W=0\), take only the pair at \(t=0\) at each level-\(J\) grid point. The imaginary feature vanishes, so the residual is \(O(V2^{-5J})\) at cost \(O(2^{dJ})\) sites. Suppose now \(W>0\).
Differences of consecutive orthogonal projections produce orthogonal
layers of energy \(O(2^{-5j})\). Since each layer has a different
remaining energy, a rectangular tensor grid is unnecessary. The
frequency construction of Lemma~\ref{lem:freq}, completed under
conjugation, uses \(O(n)\) nodes for squared residual \(O(q^n)\) with
\(q<1\). At level \(J\), assign \(n_j=a(J-j)+1\) nodes to layer \(j\),
where \(a\) is an integer satisfying \(q^a<2^{-5}\). The resulting
approximation lies in the span of the actual selected joint sections.
Orthogonality of the geometry layers gives
\begin{equation}
 J_\mu(P)\le C\left(2^{-5J}+
             \sum_{j=0}^J2^{-5j}q^{a(J-j)}\right)=O(2^{-5J}).
\label{eq:auto-c1-05}
\end{equation}
The nonrectangular allocation uses at most
\(C\sum_{j=0}^J2^{dj}(J-j+1)=O(2^{dJ})\) physical locations.
Conjugate sections are realized by the two real rows at each physical
frequency. Choosing the smallest level that attains \(\eps\) proves
sufficiency.
\end{proof}

For both analytic kernels, subbox domination gives \(\mu(X)>0\), and \(\mu(X)<\infty\) by the standing assumption of Section~\ref{sec:c1}. Applying Lemma~\ref{lem:transfer} to \(\mu/\mu(X)\) with tolerance \(\eps/\mu(X)\) changes \(\log(1/\eps)\) by only a fixed additive constant.

\begin{proof}[Proof of Theorem~\ref{thm:rbf} (Gaussian geometry)]
On the compact domain \(\norm{x}^2\le B\) and \(|t|\le W\).
The Gaussian Taylor truncation with \(p\) terms per coordinate and the
frequency expansion with \(n\) terms give joint feature rank
\(O(p^dn)\) and squared residual bounded by a constant times
\(V(B^p/p!+q_f^n)\). Choose \(p=O(L/\log L)\) and \(n=O(L)\)
so that both errors are at most a fixed fraction of \(\eps\), and
apply Lemmas~\ref{lem:dpp} and \ref{lem:transfer} to obtain actual
paired locations.

For necessity, restrict to the dominated product subbox. At the threshold \(e^{-H}\), Lemma~\ref{lem:rbf} and the product of the coordinate Gaussian kernels give \(\Omega((H/\log H)^d)\) geometry eigendirections, while Lemma~\ref{lem:freq} gives \(\Omega(H)\) frequency directions. Their products give \(\Omega(H^{d+1}/(\log H)^d)\) directions above \(e^{-2H}\).
A real rank-\(r\) paired fit complexifies to a space of complex
dimension at most \(r\). The combined squared residual of the unreflected
and reflected complex rows is twice that of the real paired rows.
Restricting to the unreflected row on the dominated subbox therefore
bounds its residual by a fixed multiple of the original paired
residual. Take~\(H=L/4\). For large \(L\), the threshold \(e^{-2H}\)
exceeds this multiple of \(\eps\). A rank smaller than the dimension
of the high spectral space leaves at least one high direction and
cannot attain the tolerance. Hence \(2|A|\) has the necessary order.
\end{proof}

\begin{proof}[Proof of Theorem~\ref{thm:rq} (Rational-quadratic geometry)]
A bounded-domain radial RQ feature truncation of rank \(O(L^d)\)
and the exponential frequency truncation of rank \(O(L)\) give
a joint rank \(O(L^{d+1})\) with squared residual at most a fixed
fraction of \(\eps\). The same ordinary sampling and transfer
lemmas yield the sufficient paired budget. On the dominated subbox,
the radial RQ law in Lemma~\ref{lem:rq} supplies
\(\Omega(H^d)\) geometry directions above \(e^{-H}\), while
Lemma~\ref{lem:freq} supplies \(\Omega(H)\) frequency directions.
Their products give \(\Omega(H^{d+1})\) directions above
\(e^{-2H}\). The real-to-complex comparison of
Theorem~\ref{thm:rbf}, with \(H=L/4\), proves necessity.
\end{proof}

\subsection{A strict gap between points and spectral information}\label{app:scalar-gap}

Comparisons of standard and linear information include average sampling rates for periodic functions \cite{huangwang2013,huangwang2016} and results for randomized least squares, landmark projection and Brownian-bridge kernels \cite{dolbeault2021,schreiber2026,santin2022}. The nonperiodic result here permits arbitrary exterior sites.

\begin{theorem}[Point evaluations in nonperiodic radial geometry]\label{thm:scalar-gap}
Let \(d\ge1\), take uniform measure on \([0,1]^d\), and let \(k_g=g\) be the kernel in \eqref{eq:scalar-gap-matern}, with \(a,s_g>0\). Define
\[
 b=1+5/d,\qquad A_g=\omega_d^b c_d,\qquad
 c_d=\frac{s_g a^5(4\pi)^{d/2}\Gamma((d+5)/2)}
 {\Gamma(5/2)(4\pi^2)^{(d+5)/2}},
\]
where \(\omega_d\) is the volume of the Euclidean unit ball.

\par\smallskip\noindent\emph{(i) Pure-geometry point gap.} Let \((\lambda_j)_{j\ge0}\) be the ordered positive geometry Mercer spectrum and \(J_k^g\) the integrated squared projection residual of any \(k\) geometry point feature rows. Then
\begin{equation}
T_k=\sum_{j\ge k}\lambda_j,\qquad
k^{b-1}T_k\longrightarrow \frac{A_g}{b-1},\qquad
J_k^g\ge (1+\gamma_g)T_k
\label{eq:scalar-gap-geometry}
\end{equation}
where one admissible choice of \(\gamma_g\) is given by
\[
 u=11/12,\qquad \zeta=20^{-(d+5)},\qquad
 \gamma_g=g_d=\frac{b-1}{48}\min\{u^{-b}-1,\zeta/2\}.
\]
The inequality holds uniformly over every sufficiently large integer \(k\) and arbitrary points in \(\mathbb R^d\), including exterior and repeated points.

\par\smallskip\noindent\emph{(ii) Composite narrowband gap.} For every \(\alpha>0\), there exists \(\rho\in(0,1)\) such that the independent product of the uniform geometry measure and the uniform probability measure on \((0,2\alpha\rho]\), with counting measure on the real and imaginary component labels, has the following property for the bare signed Szeg\H{o}--Mat\'ern composite. Write \((\eta_j)_{j\ge0}\) for the ordered positive frequency eigenvalues, \(T_k^{\rm prod}\) for the tail of the descending positive product spectrum, and \(J_k^{\rm scalar}\) for the integrated squared projection residual of any \(k\) scalar composite feature rows. There exists \(\gamma\ge g_d/(4+2g_d)>0\) such that
\begin{equation}
k^{b-1}T_k^{\rm prod}\longrightarrow
\frac{A_g}{b-1}\left(\sum_j\eta_j^{1/b}\right)^b,\qquad
J_k^{\rm scalar}\ge(1+\gamma)T_k^{\rm prod},
\label{eq:scalar-gap-product}
\end{equation}
uniformly over every sufficiently large integer \(k\) and arbitrary scalar point evaluations, without a support or pairing restriction. The feature realization is assumed square integrable and strongly measurable almost everywhere for the product measure. In particular, for the minimal scalar-point budget,
\begin{equation}
\liminf_{\eps\downarrow0}\frac{s_\mu(\eps)}{r_\mu(\eps)}
\ge (1+\gamma)^{d/5}>1 .
\label{eq:scalar-gap-inverse}
\end{equation}
\end{theorem}

\begin{proof}
\emph{A periodic comparison.}
In this proof use the Fourier convention \(e^{2\pi i \xi\cdot x}\). For the radial kernel in Eq.~\eqref{eq:scalar-gap-matern}, let
\begin{equation}
f(r)=\frac{s_g a^5 (4\pi)^{d/2}\Gamma((d+5)/2)}
{\Gamma(5/2)(a^2+4\pi^2r^2)^{(d+5)/2}},\qquad
P_L(h)=\sum_{\ell\in\mathbb Z^d}k_g(h+L\ell,0).
\label{eq:scalar-gap-transfer-1}
\end{equation}
On the torus of side \(L\) with normalized Haar measure, the Fourier weights of \(P_L\) are \(w_L(n)=L^{-d}f(\norm n/L)\) for \(n\in\mathbb Z^d\). Order them nonincreasingly as \(\ell_{j,L}\), \(j\ge0\), by increasing lattice radius, breaking ties arbitrarily. Since every finite radius contains only finitely many lattice points, this enumeration works for every \(L\). Let \(H\) be the first \(m\) lattice frequencies and \(R\) the radius of the first omitted one. Assume \(R\ge\max(1,16\sqrt d,aL/(2\pi))\).

Take \(m\) distinct torus points and form the \(m\times m\) matrix \(A\) with rows indexed by \(H\), columns by points and entries the unweighted Fourier characters. To compare the same point values on distant modes, choose an integer vector \(h_\star\) with \(3R<\|h_\star\|\le4R\), for instance along a coordinate axis. The translated blocks \(H\pm h_\star\) lie at radii between \(2R\) and \(5R\) and have matrices \(AD\) and \(AD^{-1}\) for a unitary diagonal matrix \(D\).

For one of these signs there is a subspace of dimension at least \(m/2\) on which
\(\|Ac\|\le\|AD^{\pm1}c\|\).
Indeed the Hermitian form \(D^*A^*AD-A^*A\) has a nonnegative or a nonpositive subspace of that dimension. In the latter case apply \(D\) to the subspace. No invertibility of \(A\) is required.

Set the coordinates of \(Ac\) with radius less than \(R/4\) to zero. This imposes at most \(m/3\) constraints. Covering lattice points by unit cubes bounds the core count by \(\omega_d(R/4+\sqrt d)^d\), whereas \(m\ge\omega_d(R-\sqrt d)^d\) since \(H\) contains the entire open ball of radius \(R\). Now \(3(R/4+\sqrt d)\le R-\sqrt d\). A subspace of dimension at least \(m/6\) remains.

Let \(S\) denote the selected translated block, and \(V\) the span of the \(m\) Fourier feature vectors weighted by \(\sqrt{w_L}\). The synthesis map into \(V\) is injective. Indeed a point measure with every Fourier coefficient zero vanishes by density of the characters' linear span. Write \(P_H,P_S\) for coordinate projections. On the image of the surviving subspace,
\begin{equation}
       \|P_S v\|^2\ge\zeta\|P_H v\|^2,\qquad
       \zeta=20^{-(d+5)} .
 \label{eq:scalar-gap-transfer-2}
\end{equation}
For the weight ratio set \(z=(aL/(2\pi R))^2\le1\). By \eqref{eq:scalar-gap-transfer-1} the ratio is at least \(((z+1/16)/(z+25))^{(d+5)/2}\ge\zeta\). Each weight in \(S\) is at most \(\ell_{m,L}/2\), since \((z+1)/(z+4)\le 2/5\).

Let \(p_j=\|P_V e_j\|^2\) for the ordered coordinate vectors, \(D_r=\sum_{j<r}(1-p_j)\) and \(F=\sum_{j\in S}p_j\), indexing \(S\) in the same order. Since \(\dim V=m\), the total projector mass outside \(H\) equals \(D_m\). Sum \eqref{eq:scalar-gap-transfer-2} over an orthonormal basis of the surviving image. Its total mass in \(H\) is at least \(m/6-D_m\). For \(r\le m\) it follows that
\begin{equation}
          F/\zeta+D_r\ge m/6-(m-r).
 \label{eq:scalar-gap-periodic-deficit}
\end{equation}
By Parseval the periodic residual is \(\sum_j\ell_{j,L}(1-p_j)\). Subtract the tail after \(m\) terms and use \(\sum_jp_j=m\). Suppressing \(L\), the excess is
\begin{align}
 &\sum_{j<m}(\ell_j-\ell_m)(1-p_j)+\sum_{j\ge m}(\ell_m-\ell_j)p_j \notag\\
 &\qquad\ge(\ell_r-\ell_m)D_r+\ell_m F/2 \notag\\
 &\qquad\ge\min\{\ell_r-\ell_m,\,\zeta\ell_m/2\}\,[m/6-(m-r)].
 \label{eq:scalar-gap-transfer-3}
\end{align}
Since taking the complex span can only improve the approximation of the real Gram and repeated points can be padded to \(m\) distinct points, the lower bound applies to the real residual of every list of \(m\) torus sites.

\emph{Transfer to the unit box.}
Fix a design of \(k\) real-space sites, possibly exterior to \([0,1]^d\) or repeated. Its union with the box has a bounded difference set on which \(P_L\to k_g\) uniformly as integer \(L\to\infty\) by exponential Mat\'ern decay. Indeed, for \(\norm h\le B\) the nonzero images are bounded by a constant depending on \(B,a\) times \(\sum_{\ell\ne0} k_g(L\ell,0)\), which tends to zero by domination by the absolutely summable image series at \(L=1\).

To express the original real feature projection with coefficients uniformly bounded on the box, choose an orthonormal basis of the design span, fix one expansion of each basis vector in the rows and use the bounded norm of the target feature. This works even for singular Gram matrices and repeated sites. Use these \emph{same} coefficients as a trial predictor in the periodic feature space. The squared trial residual, a quadratic form on the augmented target and site Gram matrix, differs uniformly from the original loss by \(o_L(1)\) for this fixed design. Thus the average periodic loss over the original box with the sites taken modulo \(L\) is at most \(J_k^g+o_L(1)\).

Replicate the design by all \(L^d\) integer translates on the torus of side \(L\), giving \(m=L^dk\) rows with multiplicity. In each translated cell the full design contains the local translated rows, so stationarity and projection monotonicity bound the loss there by the original cell's local periodic loss after translation. The normalized Haar integral averages over the \(L^d\) disjoint half-open unit cells, whose boundaries have measure zero. Hence the full-torus residual is at most \(J_k^g+o_L(1)\). The rate of convergence may depend on the fixed original design.

For fixed \(k\) and \(r=\lfloor um\rfloor\), \(0<u<1\), lattice-radius counting implies
\begin{equation}
L^d\ell_{r,L}\longrightarrow f\bigl((uk/\omega_d)^{1/d}\bigr),\qquad
L^d\ell_{m,L}\longrightarrow f\bigl((k/\omega_d)^{1/d}\bigr).
\label{eq:scalar-gap-transfer-4}
\end{equation}
For example, the radius \(R_j\) at index \(j\) differs from \((j/\omega_d)^{1/d}\) by at most \(\sqrt d+1\). Division by \(L\) yields the limits even in the presence of ties. The radius requirements for the finite bound hold eventually in \(L\) for sufficiently large \(k\).

For the full periodic tail we need only a lower bound, which avoids assuming an exact fixed-\(k\) Riemann-sum limit. For \(0<\tau<1\), set \(\theta=(1-\tau)/(1+\tau)^{d+5}\). The density satisfies \(f(r)\sim c_dr^{-(d+5)}\). For large \(j\) the radius estimate gives \(R_j\le (1+\tau)(j/\omega_d)^{1/d}\), while the corresponding lower estimate forces \(R_j/L\) to infinity as \(k\to\infty\), uniformly for \(L\ge1\) and \(j\ge L^dk\). Combining the estimates yields
\begin{equation}
\ell_{j,L}\ge\theta A_g L^5 j^{-b}\qquad(j\ge L^dk)
\label{eq:scalar-gap-transfer-5}
\end{equation}
for all sufficiently large \(k\), independently of \(L\). With \(m=L^dk\), we have \(L^5\sum_{j\ge m} j^{-b}\to k^{1-b}/(b-1)\) as \(L\to\infty\). Write \(f_k=f((k/\omega_d)^{1/d})\), take \(u=11/12\), and let \(L\to\infty\) with \(k\) and the original design fixed. Equations \eqref{eq:scalar-gap-transfer-3}--\eqref{eq:scalar-gap-transfer-5} give
\begin{equation}
 J_k^g\ge\theta\frac{A_g k^{1-b}}{b-1}
    +\frac{k}{12}\min\{f_{uk}-f_k,\,\zeta f_k/2\}.
 \label{eq:scalar-gap-transfer-6}
\end{equation}
The right side is independent of the design. Divide by \(A_g k^{1-b}/(b-1)\), take the lower limit as \(k\to\infty\), then let \(\tau\downarrow0\). Since \(f_k\sim A_g k^{-b}\), the lower limit is at least
\[
        1+\frac{b-1}{12}\min\{u^{-b}-1,\,\zeta/2\}=1+4g_d .
\]
Lemma~\ref{lem:matern} gives \(T_k\sim A_gk^{1-b}/(b-1)\). This proves \eqref{eq:scalar-gap-geometry} with the stated \(g_d\).

\emph{The composite process.}
Compress the frequency feature onto its leading real unit covariance eigenvector \(q_0\). The positive spectrum is infinite on any band of positive width since the frequency measure is nonatomic, and the Cayley Vandermonde independence of distinct frequency sections rules out finite-dimensional support of the paired real feature rows. With \(g\) the real geometry feature and \(v\) the frequency row on the frequency/component space, each scalar row at \((x,t)\) compresses to \(\langle q_0,v(t)\rangle g(x)\). Orthogonal compression of the joint feature cannot increase the residual for fixed coefficients. The compressed inducing span is contained in the span of the selected \(k\) geometry sections. The product measure and \(\int\langle q_0,v(t)\rangle^2\,d\nu(t)=\eta_0\) then give \(J_k^{\rm scalar}\ge\eta_0 J_k^g\). Equivalently this follows by positive-semidefinite Gram domination of the compressed scalar product kernel, so it is independent of feature realization.

For the bare signed kernel on the band \((0,2\alpha\rho]\), Cayley truncation and the trace normalization give \(2\alpha\sum_j\eta_j=1\) and \(2\alpha\sum_{j\ge n}\eta_j\le\rho^{2n}\). Thus \(2\alpha\eta_0\ge 1-\rho^2\) and \(2\alpha\eta_j\le\rho^{2j}\). In particular the \(1/b\)-root sum converges, and
\begin{equation}
\frac{\eta_0}{(\sum_j\eta_j^{1/b})^b}\ge
(1-\rho^2)(1-\rho^{2/b})^b.
\label{eq:scalar-gap-frequency-mass}
\end{equation}
The right-hand side tends to one as \(\rho\downarrow0\), ensuring a strictly positive-width band with
\((1+g_d/2)\eta_0>(\sum_j\eta_j^{1/b})^b\).

The independent product covariance has the positive eigenvalues \(\lambda_i\eta_j\), with multiplicities, in its actual real feature space. For the geometry strict counting function \(N_g(t)=\#\{i:\lambda_i>t\}\) one has \(t^{1/b}N_g(t)\to A_g^{1/b}\) and \(N_g(t)\le C_0t^{-1/b}\) for \(t>0\). Hence dominated convergence in \(\sum_jN_g(t/\eta_j)\) gives the joint counting constant \(A_g^{1/b}\sum_j\eta_j^{1/b}\). Ordering, inversion and summing the tail yield the first limit in \eqref{eq:scalar-gap-product}. Its tail is the exact attained rank-\(k\) real projection optimum by the Mercer coordinate representation. By the geometry gap and the compression inequality, the lower limit of \(J_k^{\rm scalar}/T_k^{\rm prod}\) is at least \((1+g_d)\eta_0/(\sum_j\eta_j^{1/b})^b\). Half the excess of this bound over one is an admissible \(\gamma\ge g_d/(4+2g_d)\).

Finally, if \(r_\mu(\eps)=m+1\), the first passing spectral rank, then \(T_m^{\rm prod}>\eps\). A feasible free scalar count \(k\) satisfies \((1+\gamma)T_k^{\rm prod}\le\eps\) eventually. Both counts diverge as \(\eps\downarrow0\), because the positive product spectrum is infinite and ordinary point information has rank at most its scalar count. Feasibility of point designs at arbitrary positive tolerance follows, for example, from the matched-order complete-pair upper construction. Dividing the two exact product-tail asymptotics proves Eq.~\eqref{eq:scalar-gap-inverse}. 
\end{proof}

\subsection{Direct comparison of paired and free designs}\label{app:direct-gap}
\begin{proof}[Proof of Theorem~\ref{thm:pair-free}]
Let \(G(m)\) be the infimum of integrated geometry loss over lists of at most \(m\) ordinary geometry sites in \(\mathbb R^d\), including exterior sites. Enlarging the paired span to the tensor product of its geometry span with the full frequency space leaves exactly \(V\) times its geometry loss, since the two frequency row energies sum to \(V\). Thus every paired design has loss at least \(V G(m)\), including under coupling.

Write \(p=5/d\). For one-based indices the geometry eigenvalue bound gives an \(A>0\) with \(\lambda_j\ge A j^{-(1+p)}\), while a nested uniform stencil gives \(G(m)\le C_0m^{-p}\) for large \(m\). Put \(k=\lfloor m/4\rfloor,\ n=3m,\ T=2C_0m^{-p}\). Start with a list arbitrarily close to \(G(m)\). After at most \(k\) insertions, compress the residual covariance to the first \(n\) geometry modes. Removing the current span leaves at least \(n-m-k\) directions. Bessel's inequality and integration of the squared conditional kernel give an ordinary box point whose insertion decreases the integrated loss by at least
\[
 a_m=\frac{(n-m-k)(A/n^{1+p})^2}{8T}.
\]
To justify the insertion, let \(b(x)\) be the residual geometry feature and \(D=\int b(x)\otimes b(x)\,dx\). Adding a point \(x\) with \(b(x)\ne0\) gains \(\ip{b(x)}{Db(x)}/\|b(x)\|^2\). Its average weighted by \(\|b(x)\|^2\) is \(\tr(D^2)/\tr D\). On the surviving subspace every Rayleigh quotient of \(D\) is at least \(A/n^{1+p}\), so the average is at least \(8a_m\). This also ensures \(\tr D>0\). Choose the initial slack below both \((T-G(m))/2\) and \(ka_m/2\). After \(k\) insertions the list \(L\) has length at most \(m+k\), with \(E_g(L)\le G(m)-Bm^{-p}\) and \(B=A^2/[256 C_0(3^{1+p})^2]\).

Place a real-component anchor at frequency \(W/2\) at each geometry of \(L\). On \(|t|\le W\), set \(q_W=(2W)^2/((2W)^2+(2\alpha)^2)\). For \(q_W\le1/64\) the anchor is nonzero, and projecting off its unit frequency direction leaves two frequency rows of total squared norm at most \(2Vq_W\). Indeed, by evenness and the complex feature displacement bound, the squared imaginary norm at \(t\) is at most \(2V(W/c)^2\) and the real row differs from the anchor row in squared norm by at most \(2V(W/(2c))^2\).

For the frequency correction use distinct positive frequency nodes at successive levels of the nested geometry grid. The signed Schur product in \eqref{eq:auto-c1-02} reduces the frequency residual geometrically in the node count. On layer \(j\le J\) use \(J-j+1\) nodes with both components and project their span off the common anchor. Contraction leaves at most \(Vq_W^{J-j+1}\) of the original frequency error per unit geometry norm. Summing over the orthogonal layers gives a bound proportional to \(\sum_{j\le J}2^{-5j}q_W^{J-j+1}\), with a further \(O(q_W2^{-5J})\) from the unrepresented geometry tail. Since \(32q_W\le1/2\), the correction set at level \(J\) has size \(O(2^{dJ})\) and anchored residual at most \(C_{\rm err}q_W2^{-5J}\).

Each corrected row is a real combination of the original evaluation and the common-frequency anchor at its geometry. Counting both components of each correction pair and all required anchors, the last affordable level costs at most \(k\) further real-scalar rows and bounds the error by \(Hq_Wm^{-p}\), with \(H\) independent of \(W,m\).

The anchor direction is orthogonal to the corrected frequency space, so integrating the pointwise estimate gives \(J_{\rm free}\le VE_g(L)+Hq_Wm^{-p}\) using only the geometry marginal. Taking \(W_0=\alpha\sqrt{\min(1/64,VB/[2(H+1)])}\) gives \(J_{\rm free}<VG(m)\) with \(M\le m+2k\) positive-frequency real evaluations. The real Gram ensures that real coefficients attain the projection minimum.

The positive infinite geometry spectrum gives \(G(m_0)>0\) at finite \(m_0\). For \(0<\eps<VG(m_0)\) any feasible pair budget must therefore lie in the large-budget regime, even if the paired count is only a budget ceiling. Finally \(M\le m+2\lfloor m/4\rfloor\) implies \(4M/3\le 2m\).
\end{proof}

\begin{proof}[Proof of Corollary~\ref{cor:pair-free-near-two}]
Keep \(p=5/d\) and \(q_W=W^2/(W^2+\alpha^2)\). The proof above allocates \(k=\lfloor m/4\rfloor\) extra rows to each of two tasks. Instead take any integer \(k_0\le k\le m\), where \(k_0\) is a fixed minimum correction budget. With \(n=3m\), the geometry insertion argument still has at least \(n-m-k\ge m\) available directions. After \(k\) insertions the integrated geometry loss decreases below \(G(m)\) by at least a fixed positive constant times \(k m^{-1-p}\). This uses an initial slack smaller than half the guaranteed cumulative gain. In the frequency correction, take the largest dyadic level \(J\) with \(C_1 2^{dJ}\le k\), where \(C_1\) bounds the cost including the anchor rows and \(k_0\ge C_1\). Then \(2^{-5J}\le (C_1 2^d/k)^p\). Thus there are constants \(b,H>0\) such that the free design uses at most \(m+2k\) rows and has
\[
 J_{\rm free}\le VG(m)-b k m^{-1-p}+Hq_W k^{-p}.
\]
The bounds hold uniformly in the law because the geometry gain uses its geometry marginal and the frequency residual is bounded pointwise on the support.

Choose \(D>0\) with \(bD^{1+p}>H\) and set \(k=\max\{k_0,\lceil Dm q_W^{1/(1+p)}\rceil\}\). For sufficiently small \(W\) and large \(m\) this is at most \(m\), and the last two terms have strictly negative sum. The upper geometry estimate \(G(m)=O(m^{-p})\) then gives finite feasible free budgets, and completing the selected sites gives finite paired budgets. For the smallest feasible \(m=m_\mu(\eps)\), the pair lower bound yields \(\eps\ge VG(m)\). Taking \(k=m\) in the geometry insertion bound and using nonnegativity gives \(VG(m)\ge bm^{-p}\) for sufficiently large \(m\). Positivity at each fixed budget excludes small \(m\) at sufficiently small \(\eps\), uniformly in the law. Hence \(m^{-1}\le(\eps/b)^{1/p}\). Pair completion and the free construction give \(m\le s_\mu(\eps)\le m+2k\), whence
\[
 0\le 2-\frac{2m}{s_\mu(\eps)}\le \frac{4k}{m}
 \le C'\bigl[m^{-1}+q_W^{1/(1+p)}\bigr].
\]
Using \(q_W\le(W/\alpha)^2\) proves the bound. Counting distinct sites or distinct site--component rows after the construction cannot increase the budget.
\end{proof}

\newpage
\subsection{Mixture, five-dimensional, and coupled-law extensions}\label{app:extensions}

Positive weighted Szeg\H{o} mixtures are already used in KARMA
\cite[Eq.~(12)]{ullrick2026}. We study the corresponding shared-point
budget across the component scales and a separate class of
geometry-dependent phase rotations.

\begin{proposition}\label{prop:mixture-phase}
On a compact domain with a finite Borel measure and continuous feature rows, suppose finitely many kernels have rank-\(r_\ell\) feature projections with residuals at most \(\epsilon_\ell\). For weights \(a_\ell\ge0\) their sum admits a shared design of at most \(2\sum_\ell r_\ell\) pairs with residual at most \(2\sum_\ell a_\ell\epsilon_\ell+\eta\) for any \(\eta>0\). A measurable unit-modulus phase gate preserves the paired
projection residual and covariance spectrum.
\end{proposition}

\begin{proof}
Represent \(\sum_\ell a_\ell K_\ell\), \(a_\ell\ge0\), by the
Hilbert direct sum of \(\sqrt{a_\ell}\phi_\ell\). The direct sum of
the truncations has rank bounded by their sum and residual equal
to the weighted sum. Apply Lemma~\ref{lem:transfer} to this direct sum, normalizing and rescaling any finite nonzero measure. The zero measure is immediate.

For a phase \(D(z)\) with \(|D(z)|=1\), transform the covariance and
pseudo-covariance to \(D C D^*\) and \(D P D^\top\), respectively.
This is an orthogonal two-dimensional rotation of each real paired
row. The selected spans are unchanged, and the sum of the two
query residuals is invariant. A finite Gram undergoes
block-orthogonal similarity and the continuous operator is
conjugated by the corresponding pointwise unitary multiplication.
\end{proof}

At fixed parameters the spectral budget is therefore invariant under such phase rotations. The response-dependent fit need not be invariant when the physical observations are held fixed.

A pair spans at most one geometry direction in any given frequency mode. For the five-dimensional box the geometry eigenvalues decay as \(j^{-2}\), so the cost of this restriction can be computed from the leading frequency mode and the remaining modes. The comparison below uses the linear oracle as its denominator.

\begin{theorem}[Five-dimensional narrow-band gap]\label{thm:gap}\label{thm:pair-gap}
Take a uniform five-dimensional unit geometry box with an isotropic
radial Mat\'ern-5/2 factor of positive parameters and an independent
uniform frequency in \([0,c/10]\), \(c>0\).
Allow ordinary paired inducing points anywhere in the extended
geometry--frequency domain. Then
\begin{equation}
 \liminf_{\eps\downarrow0}\frac{2m_\mu(\eps)}{r_\mu(\eps)}
 \ge\frac{113}{64}.
\label{eq:auto-c1-08}
\end{equation}
\end{theorem}

\begin{proof}[Proof of Theorem~\ref{thm:pair-gap}]
Let \(\eta_j\), indexed from zero, be the real paired frequency spectrum and \(g_i\) the geometry spectrum. Their products \(g_i\eta_j\), with multiplicity, form the joint positive spectrum. The frequency spectrum is infinite. Indeed, a finite covariance range would contain almost every section, impossible since the frequency measure is nonatomic and distinct sections are independent by the Cayley Vandermonde representation. By Lemma~\ref{lem:matern}, \(g_i\sim A i^{-2}\), and the frequency envelope gives \(\sum_j\sqrt{\eta_j}<\infty\). Classical product counting \cite{rastegaev2018}, tail integration and inversion yield
\begin{equation}
 r_\mu(\eps)\sim \frac{A}{\eps}
                  \left(\sum_j\sqrt{\eta_j}\right)^2.
\label{eq:auto-c1-09}
\end{equation}

With \(m\) paired points the projection mass is at most \(2m\), but the mass in any single frequency mode is at most \(m\). Projected onto that mode, the two rows of each location are multiples of the same geometry section, even off the observation support. Write \(H=\sqrt{c\eta_0}\), \(R=\sum_{j\ge1}\sqrt{c\eta_j}\) and let \(u\le m\) be the projection mass in the principal mode. Let \(T_0^{\rm frac}\) and \(T_+^{\rm frac}\) interpolate the ordered spectral tails of the principal mode and its complement linearly between successive integer ranks. At any finite budget,
\[
 J_\mu(P)\ge T_0^{\rm frac}(u)+T_+^{\rm frac}(2m-u).
\]
Indeed, each spectral coordinate receives projection weight in \([0,1]\). Within each group, filling the largest weights first maximizes captured variance for a given total mass. The second group has at most \(2m-u\) units, and its tail decreases with this allocation.

Consider only feasible designs along \(\eps\downarrow0\). Both groups have infinite rank, so \(u\to\infty\) and \(2m-u\to\infty\). Apply the product-tail calculation separately to the two groups. Linear interpolation preserves each asymptotic equivalent, hence along this sequence
\begin{equation}
 J_\mu(P)\ \ge\ (1-o(1))\,\frac{A}{c}
       \left(\frac{H^2}{u}+\frac{R^2}{2m-u}\right).
\label{eq:auto-c1-10}
\end{equation}
When \(H>R\), the unconstrained minimizer of the parenthesized expression,
\(u=2mH/(H+R)\), exceeds \(m\), so the constraint places the minimum
at \(u=m\). Inverting the resulting tail bound gives
\begin{equation}
 \liminf_{\eps\downarrow0}\frac{2m_\mu(\eps)}{r_\mu(\eps)}
 \ge \frac{2(H^2+R^2)}{(H+R)^2}.
\label{eq:auto-c1-11}
\end{equation}

The narrow-band Cayley truncation supplies
\(c\sum_{j\ge n}\eta_j\le 10^{-2n}/3\) for every \(n\ge1\). On the uniform rescaled interval \(u\in[0,1]\), its residual
attenuation satisfies
\((u^2/(100+u^2))^n\le u^2\,10^{-2n}\).
Since the total frequency trace is \(1/c\), it follows that
\(H^2\ge299/300\) and
\(R\le\sum_{j\ge1}10^{-j}/\sqrt3=1/(9\sqrt3)\).
In particular \(R/H\le1/15<1\).
Substitution in the decreasing function
\(2(1+r^2)/(1+r)^2\) on \(0\le r<1\)
yields the stated \(113/64\) lower limit.
Feasible ordinary designs exist by Theorem~\ref{thm:matern}
and the optimal rank tail is attained by Lemma~\ref{lem:tail}.
\end{proof}

Under coupling the joint covariance generally loses its product spectrum, changing the linear benchmark. Separation still follows if little geometry-weighted mass lies outside a narrow frequency core. We use the native Cayley radius \(h(t)=|t|/\sqrt{(2\alpha)^2+t^2}\), \(b=1+5/d\), \(q=1/b\) and \(V=1/(2\alpha)\). The second moments below refer to the observed geometry marginal. For the Gram at exterior inducing sites we may retain orthogonal feature directions with zero second moment on the box.

\begin{theorem}[Free points versus linear information under coupling]\label{thm:coupled-continuum}
Use the nonperiodic radial geometry of \eqref{eq:scalar-gap-matern} in fixed \(d\ge1\) and bare signed frequency rows with their true joint Gram. Let \(\mu\) be a joint probability law with uniform unit-box geometry marginal. Take real coordinates \(\psi_i\) along the positive geometry covariance axes, with \(\int\psi_i\psi_j=\lambda_i\mathbf1_{i=j}\) under that marginal. These coordinates exhaust the geometry feature almost surely on the box. For exterior points include the orthogonal remainder, of zero observed second moment, when computing the true Gram. Let \(\gamma_g>0\) satisfy the eventual uniform geometric point-loss bound in Eq.~\eqref{eq:scalar-gap-geometry}. Assume \(0<r,R<1\), \(\delta\ge0\), \(h(t)\le R\) almost surely and, for every \(i\),
\[
 \int_{\{h(t)>r\}}\psi_i(x)^2\,d\mu(x,t)\le\delta\lambda_i,\qquad
 \frac{1}{1-r^{2q}}+\frac{\delta^q}{1-R^{2q}}<(1+\gamma_g)^q .
\]
Assume joint integrability of each geometry coordinate square, its restriction to \(h(t)>r\), its product with each squared native Cayley coefficient, and each true point design loss used below. Along a sequence of tolerances \(\eps_\ell\), take \(k=k_\ell\to\infty\), \(m=m_\ell\to\infty\). For every sufficiently large \(\ell\), assume that a specified free design of \(k_\ell\) real evaluations has residual at most \(\eps_\ell\) and \emph{all} real oracle spans of dimension at most \(m_\ell\) have residual strictly above \(\eps_\ell\). Set
\[
 A_j=V(r^{2j}+\delta R^{2j}),\qquad
 c_*=\left[\frac{V(1+\gamma_g)}{(\sum_{j\ge0} A_j^q)^b}\right]^{1/(b-1)}>1 .
\]
For every \(t_0<c_*\), eventually \(k/(m+1)>t_0\). For the same-tolerance budget ratio choose \(m_\ell=r_\mu(\eps_\ell)-1\) and \(k_\ell=s_\mu(\eps_\ell)\) as \(\eps_\ell\downarrow0\). This gives \(\liminf_{\eps\downarrow0}s_\mu(\eps)/r_\mu(\eps)\ge c_*\) for this law.
\end{theorem}

The weighted test controls each geometry coordinate where the frequency leaves the core. A conditional out-of-core probability at most \(\delta\) for almost every geometry suffices by integration. If \(\delta=0\), the criterion includes arbitrary dependence within a sufficiently narrow core. Appendix~\ref{app:coupled-continuum} explains the comparison operator and the role of the divergent budgets.

\subsection{Proof of the coupled-law separation}\label{app:coupled-continuum}
\begin{proof}[Proof of Theorem~\ref{thm:coupled-continuum}]
Write \(a_j(t)\) for the native complex Cayley coefficient in the frequency feature. Its real and imaginary parts supply real coordinates with the exact signed Gram. Their squared norms add to \(|a_j(t)|^2\le V h(t)^{2j}\). Expand a joint trial in the real coordinates indexed by \((i,j)\) from the geometry and frequency features. Splitting the integral at \(h(t)=r\) gives
\[
 \int\psi_i(x)^2 |a_j(t)|^2\,d\mu(x,t)
 \le V\lambda_i r^{2j}+V R^{2j}\delta\lambda_i=\lambda_i A_j.
\]
Projecting onto the \(m\) coordinates with largest \(\lambda_i A_j\) leaves at most the tail of this comparison sequence. Even with nondiagonal joint coordinate covariance, orthogonality of the axes gives a pointwise sum of omitted squares to which Tonelli's theorem applies.

To carry the trial over to any feature realization, first project the selected coordinate axes onto the closed span of the admissible joint feature rows. For a target in that span, projection of the approximant can increase neither the distance to the target nor the rank. Equal Gram matrices induce an isometry between the closed row spans, first on finite linear combinations with the same coefficients and then by continuity. Transporting the projected trial through this isometry also justifies the ambient tensor trials in the earlier rank comparisons.

For a point design, enlarging its geometry span by the full frequency space gives the lower bound \(V\) times its actual geometry loss. Apply the assumed uniform strict geometry bound. If a \(k\)-point design passes and every rank-\(m\) trial fails, \(V(1+\gamma_g)T_k^g\) lies below the comparison tail at \(m\). Since \(0<q<1\), subadditivity gives
\(\sum_j A_j^q\le V^q[(1-r^{2q})^{-1}+\delta^q(1-R^{2q})^{-1}]\).

The geometry counting law and summation of the sorted comparison products, using dominated convergence with summable majorant proportional to \(A_j^q\) as in Appendix~\ref{app:scalar-gap}, give tail coefficient \(A_g(\sum_j A_j^q)^b/(b-1)\), against \(A_g/(b-1)\) for the geometry tail. Dividing along the two divergent budget families proves the assertion for every \(t_0<c_*\). Only the comparison sequence has been rearranged.

For the budget specialization, \(h\le R<1\) forces a bounded frequency band. The rank lower bound in the proof of Theorem~\ref{thm:matern} implies divergence of the oracle rank and hence the free budget. Finite free designs suffice at positive tolerance because the observed row image is contained in the continuous tensor image of the compact box and closed band. A finite net with representatives among those rows gives arbitrarily small residual. Lemma~\ref{lem:tail} attains the first passing oracle rank, and all spans of rank at most its predecessor fail. The statement about conditional probabilities follows by integrating the conditional bound against \(\psi_i^2\) under the uniform geometry marginal.
\end{proof}

\newpage
\subsection{Finite samples and the accuracy limit}\label{app:finite-aux}\label{sec:joint-limit}

Corollary~\ref{cor:pair-free-near-two} varies bandwidth and accuracy in a population problem. A fixed sample has finite row rank \(r_n\), so restricting candidate sites to observed locations forces the minimum pair count \(m_n(\eps)\) eventually to equal \(m_n(0)\), between \(\lceil r_n/2\rceil\) and \(r_n\) (Proposition~\ref{prop:fixed}). Transferring a population rate as accuracy increases therefore requires a second joint limit, with the sample itself changing.

For \(n\) complete records let \(J_n(A)=J_{\mu_n}(A)\), minimizing over subsets of observed sites to obtain \(m_n\). Take a population probability measure \(\mu\).

\begin{theorem}[Joint data--accuracy limit]\label{thm:joint}
Under the hypotheses of Theorem~\ref{thm:rbf} or
Theorem~\ref{thm:rq}, suppose \(\eps_n\downarrow0\) along a data
sequence and that
\begin{equation}
 \sup_{A\subseteq\{z_1,\ldots,z_n\}}|J_n(A)-J_\mu(A)|\le\delta_n,\qquad \delta_n=O(\eps_n).
\label{eq:auto-c1-12}
\end{equation}
Then \(m_n(\eps_n)\) has the corresponding order in
Theorem~\ref{thm:rbf} or Theorem~\ref{thm:rq}.
\end{theorem}

\begin{proof}
An empirical feasible set has population residual at most
\(\eps_n+\delta_n=O(\eps_n)\), giving the necessary order.
For sufficiency, apply the bounded-input feature approximation to
the empirical Gram itself, followed by Lemma~\ref{lem:dpp}. This
selects actual data positions and gives the matching upper order.
\end{proof}

Weak convergence alone supplies no such uniform rate. Proposition~\ref{prop:cell} gives a deterministic check and a one-sided alternative.

\begin{proposition}[Computable cell certificate]\label{prop:cell}
For a probability measure, in the conventions of Section~\ref{sec:joint-limit}, partition the domain into measurable cells
\(C_i\) with representatives \(z_i\), and put
\(b_n=\sum_i|\mu(C_i)-1/n|\).
Suppose within each cell almost everywhere
\(\norm{x(z)-x(z_i)}^2\le S\) and \(|t(z)-t(z_i)|\le w\).
For the unit-amplitude whitened Gaussian geometry of Theorem~\ref{thm:rbf} set \(\mathcal Q=S/2+w^2/c^2\). For radial
RQ of the form \((1+a\norm{x-x'}^2)^{-p}\) set
\(\mathcal Q=paS+w^2/c^2\).
Then all paired sets satisfy
\begin{equation}
 |J_\mu(A)-J_n(A)|\le4V\sqrt{\mathcal Q}+Vb_n,\qquad
 J_\mu(A)\le2J_n(A)+4V\mathcal Q+2Vb_n .
\label{eq:auto-c1-13}
\end{equation}
\end{proposition}

For a uniform product box in \((x,t)\) with equal-mass midpoint cells and \(q\) divisions per
coordinate, \(n=q^{d+1}\) and \(\mathcal Q=O(q^{-2})\).
The one-sided comparison therefore suffices for the necessary
budget order if \(q=\Omega(\eps^{-1/2})\). The empirical
sufficient bound is independent of this comparison.

\begin{proposition}[Fixed-data saturation]\label{prop:fixed}
For a fixed data set with total real row rank \(r_n\) and \(n_*\)
distinct physical locations,
\begin{equation}
 \lceil r_n/2\rceil\le m_n(0)\le\min(r_n,n_*) .
\label{eq:auto-c1-14}
\end{equation}
For sufficiently small positive \(\eps\), \(m_n(\eps)=m_n(0)\).
\end{proposition}

\begin{proof}[Proof of Proposition~\ref{prop:cell}]
The kernel identities and \(1-e^{-s}\le s\),
\(1-(1+s)^{-p}\le ps\) bound the combined squared feature
displacement by \(2V\mathcal Q\). The sum of squared row norms
equals \(V\). Cauchy--Schwarz and the contraction inequality in
Lemma~\ref{lem:transfer}, applied cellwise and with the cell
mass difference, give the first inequality.
Using \(\norm{u+v}^2\le2\norm{u}^2+2\norm{v}^2\) instead
gives the second.
\end{proof}

\begin{proof}[Proof of Proposition~\ref{prop:fixed}]
Zero residual is equivalent to spanning all observation rows. Each location supplies at most two independent directions, while a scalar row basis uses at most \(r_n\) locations. Taking all distinct locations is also feasible. Since there are finitely many subsets, the smallest positive residual, if any exists, bounds every nonzero residual away from zero.
\end{proof}

%% file: sections/experimental_details.tex
\section{Interconnect models and controlled comparisons}\label{app:diagnostic}

\subsection{Geometry, electromagnetic data and response scaling}\label{app:protocol-details}

\begin{figure}[htbp]
\centering
\includegraphics[width=.95\linewidth]{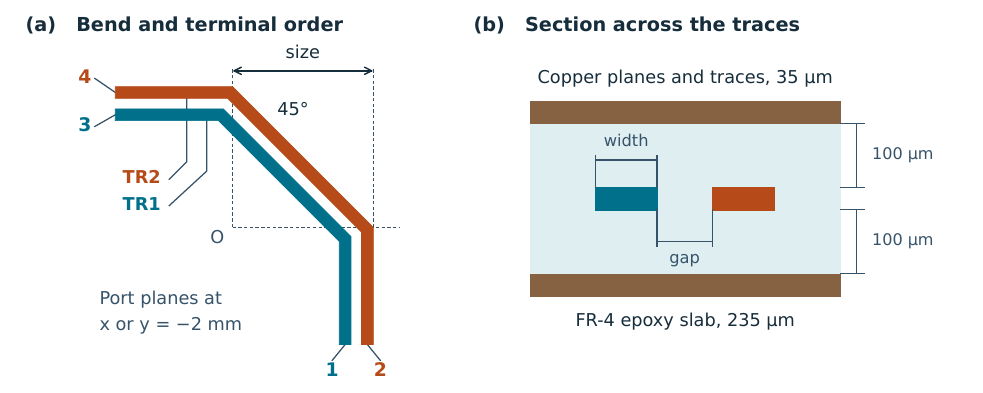}
\caption{Four-port interconnect used for prospective validation (schematic). Terminal numbers give the row and column order of the exported scattering matrix.}
\label{fig:em-layout}
\end{figure}

Figure~\ref{fig:em-layout} shows the interconnect used for the 128-geometry study. In plan view the outer path follows \(x=\mathrm{size}\) to \(y=0\), turns along \(x+y=\mathrm{size}\) and exits along \(y=\mathrm{size}\). The two copper tracks lie between copper planes.

In the 1,266 historical geometries, trace width and gap each ranged from \(0.1\) to \(0.3\)~mm and bend \emph{size} from \(1\) to \(3\)~mm. The corresponding ranges for the 128 new geometries were \(0.108\)--\(0.292\)~mm and \(1.08\)--\(2.91\)~mm.

At each geometry and frequency, S11, S22, S12, S13, S14 and S24 average the complex entries in
\[
 \{11,33\},\quad\{22,44\},\quad\{12,21,34,43\},\quad
 \{13,31\},\quad\{14,41,23,32\},\quad\{24,42\}.
\]
Here \(ij\) denotes \(S_{ij}\). We recovered all six channels for all 1,394 geometries from the four-port exports. Pooling across terminals is separate from conjugate symmetry across signed frequencies.

For the new cohort, HFSS used adaptive refinement of the terminal solution at 60~GHz (maximum change in scattering parameters \(0.005\), two converged passes, 50 passes at most). An interpolating sweep gave 600 positive frequencies spaced 100~MHz apart. All 128 geometries passed the checks in \texttt{SUPPLEMENTARY.md}, which also gives the material model and export convention. The saved port settings specify \(50\,\Omega\) and \(-10\)~mm de-embedding. The historical project file was unavailable for direct verification of its reference plane.

Latin hypercube sampling set aside 253 of the original 1,266 geometries for testing. We verified the partition and found no geometry triples common to this set and the 126 development cases among the remaining 1,013. The separate 128-geometry cohort used a maximin design. Bootstrap intervals measure sensitivity to reweighting whole geometries within each fixed cohort.

The frozen models retain the original normalization and a shared scalar intercept. Since this intercept can violate conjugate symmetry, we compare their means only at positive frequencies. In Section~\ref{sec:matched-training} we use a real-only intercept compatible with conjugate symmetry and fit scales on training data alone. We freeze predictions before scoring on the previously released cohorts of 253 and 128 geometries.

Including the 25 validation cases in the original maximum-modulus fit on 126 geometries raises the S11 and S22 scales by 0.3067\% and 0.1713\% over training alone. The other four are unchanged.

\subsection{Predictive scores}\label{app:predictive-details}

Let \(\Sigma_f(z)\) denote the conditional latent covariance in standardized response units and \(v\) the fitted observation variance. In the original prospective comparison, the structured model used the raw-unit scoring covariance
\begin{equation}
 \Sigma_y(z)=s^2\bigl[\Sigma_f(z)+(v+J)I_2\bigr],
\label{eq:auto-experiments-02}
\end{equation}
where \(s\) is the response scale and \(J=10^{-6}\) the numerical output jitter. The same value of \(J\) applies to the frozen panel (Tables~\ref{tab:matched-kl} and~\ref{tab:panel}) and joint training in Section~\ref{sec:matched-training}, whereas Table~\ref{tab:certified-prediction} and the four-deletion check in Appendix~\ref{app:dyadic} use the fitted observation variance with \(J=0\). Output jitter is separate from inducing jitter \(j\) and absent from latent query variances.

With raw-unit residual \(e(z)\), the joint negative log predictive
density and the area of a nominal \(p\)-level prediction ellipse are
\begin{equation}
 \operatorname{NLPD}(z)=\log(2\pi)+\frac12\left[
 \log\det\Sigma_y(z)+e(z)^\top\Sigma_y(z)^{-1}e(z)\right],
\label{eq:auto-experiments-03}
\end{equation}
\begin{equation}
 \mathcal A_p(z)=\pi\,\chi^2_2(p)\sqrt{\det\Sigma_y(z)}.
\label{eq:auto-experiments-04}
\end{equation}
The ellipse covers the observed pair if
\(e(z)^\top\Sigma_y(z)^{-1}e(z)\le\chi^2_2(p)\), where
\(\chi^2_2(p)\) is the corresponding chi-squared quantile. Each ellipse is for one complex response at a single geometry and frequency.

For the original prospective comparison of a structured GP with independent real and imaginary GPs on 128 geometries, see Tables S1 and S2 and Figure S1 in the supplement.

\subsection{Real-conjugate means}\label{app:physical}

To isolate the effect of the mean, we hold the six signal kernels, likelihoods and inducing designs fixed and recompute the analytic conditional posterior under four intercept choices. We estimate the real-only generalized least-squares (GLS) intercept on the 101 training geometries and retain the development-pool normalization for all four choices. Table~\ref{tab:mean-symmetry} reports scores on the 25 validation geometries.

\begin{table}[ht]
\centering\small
\caption{Validation scores for four intercepts at fixed signal kernels and inducing sites.}
\label{tab:mean-symmetry}
\begin{tabular}{lccc}
\toprule
Mean specification & Macro complex RMSE & Joint NLPD & 95\% cov. (\%)\\
\midrule
Shared historical & .002893775 & -8.987316 & 98.9711\\
\addlinespace[2.5pt]
Zero & .002893201 & -8.987367 & 98.9667\\
\addlinespace[2.5pt]
Real-only historical & .002893198 & -8.987368 & 98.9667\\
\addlinespace[2.5pt]
Real-only GLS & .002894736 & -8.987225 & 98.9700\\
\bottomrule
\end{tabular}
\TableNote{All four choices give identical predictive covariances. Joint NLPD is in nats per complex observation.}
\end{table}

For all six non-phase models and all 25 validation geometries, we evaluated the latent process at DC and at both signs of the 600 frequencies. With zero or real-only intercepts, the real-part mirror difference, imaginary-part mirror sum and imaginary DC mean were numerically zero, as were the corresponding variances. Restricting the shared intercept to the real component removed the deterministic mirror defect of a nonzero imaginary intercept with little change in positive-frequency validation error. Each choice of intercept defines its own centered response and hence its own KL target.

\FloatBarrier

\newpage
\subsection{Selection on the common dictionary}\label{app:selection}

The absolute KL intervals for Trace and observed VFE overlap within channels (Table~\ref{tab:e25-channels}), which is why Section~\ref{sec:matched-free-pairs} compares designs through signed differences.

\begin{table}[htbp]\centering\small
\caption{Certified KL at \(M=2{,}000\) on the observed response (nats per real observation).}\label{tab:e25-channels}
\begin{tabular}{@{}lcccc@{}}\toprule
Channel & Trace pair & Trace free & VFE pair & VFE free \\\midrule
S11 & [.01434,.03374] & [.01501,.03458] & [.01159,.03177] & [.01093,.03137] \\
S22 & [.01196,.03111] & [.01277,.03202] & [.01011,.02999] & [.00964,.02968] \\
S12 & [.07575,.11989] & [.07339,.11776] & [.04830,.09719] & [.04522,.09405] \\
S13 & [.01196,.03911] & [.01222,.03959] & [.00947,.03755] & [.00884,.03728] \\
S14 & [.09079,.14499] & [.08806,.14235] & [.05734,.11624] & [.05300,.11237] \\
S24 & [.02326,.06037] & [.02401,.06128] & [.01849,.05740] & [.01675,.05600] \\
\bottomrule\end{tabular}

\end{table}

\input{sections/selection_details}

\FloatBarrier

\input{sections/completion_details}

\FloatBarrier

\input{sections/panel_method}

\input{sections/geometry_method}

\FloatBarrier

\input{sections/numerical_certificates}

\input{sections/training_details}

%% file: sections/selection_details.tex
\paragraph{Reconstructing the two contributions.}
At each geometry we partition the ordered frequency indices into 16 consecutive bins with integer endpoints \(\lfloor 600j/16\rfloor\). We draw one index uniformly per bin using NumPy's default generator seeded with 20261204, restarting the sequence for each channel. All three searches use the same jitter in the candidate Gram. With \(\delta\) denoting the first design minus the second, the two parts of each contrast are
\[
 \frac{\delta\Delta_y}{2N}=\frac{\delta q_A}{2N},\qquad
 \frac{\delta\mathcal C}{2N}=\frac{\delta t+\delta\log\det A}{2N}.
\]

After canceling the full-model terms within each target, we subtract the unrounded interval endpoints using rational arithmetic.

\begin{table}[htbp]\centering\small
\caption{KL contributions for masked minus observed VFE (\(10^{-3}\) nats per real observation).}\label{tab:components}
\begin{tabular}{@{}lcccc@{}}\toprule
&\multicolumn{2}{c}{Paired}&\multicolumn{2}{c}{Free}\\
\cmidrule(lr){2-3}\cmidrule(l){4-5}
Channel & Direction & Covariance & Direction & Covariance\\\midrule
\input{tables/components_rows.tex} 
\bottomrule\end{tabular}
\TableNote{Direction gives \(\delta\Delta_y/(2N)\) and covariance \(\delta\mathcal C/(2N)\). Unrounded endpoints sum to those used for the last two columns of Table~\ref{tab:e25-mask}.}
\end{table}

%% file: tables/components_rows.tex
S11 & $[2.819,2.861]$ & $[-0.736,-0.730]$ & $[4.123,4.166]$ & $[-0.800,-0.794]$ \\
S22 & $[1.876,1.917]$ & $[-0.665,-0.659]$ & $[2.888,2.930]$ & $[-0.737,-0.731]$ \\
S12 & $[26.947,27.005]$ & $[-4.924,-4.918]$ & $[30.944,31.003]$ & $[-4.606,-4.599]$ \\
S13 & $[2.580,2.605]$ & $[-0.840,-0.834]$ & $[3.280,3.305]$ & $[-1.030,-1.023]$ \\
S14 & $[32.959,33.025]$ & $[-4.995,-4.990]$ & $[37.666,37.733]$ & $[-5.409,-5.404]$ \\
S24 & $[4.791,4.823]$ & $[-1.886,-1.879]$ & $[7.498,7.529]$ & $[-1.928,-1.921]$ \\

%% file: sections/completion_details.tex
\subsection{Exhaustive two-scalar completions}\label{app:completions}

The common Paired prefixes contain 255 and 999 sites. At \(M=512\) the remaining 1,361 sites give 1,361 Paired choices and \(\binom{2722}{2}=3{,}703{,}281\) Free choices. At \(M=2{,}000\) the 617 remaining sites give 617 and \(\binom{1234}{2}=760{,}761\) choices, respectively. Each Free list includes every Paired choice. All evaluations use the same frozen model, jitter and training records as in Table~\ref{tab:e25-mask}.

\begin{table}[htbp]\centering\small
\caption{KL differences for the last two scalars on a common prefix (\(10^{-3}\) nats per real observation).}\label{tab:completions}
\begin{tabular}{@{}lrrrrr@{}}
\toprule
Channel & \(M\)& \(G_0\) & \(G_y\) & \(R_P\) & \(R_F\) \\\midrule
\input{tables/completions_rows.tex} 
\bottomrule
\end{tabular}
\TableNote{As in Table~\ref{tab:e25-mask}, \(G\) is Paired minus Free and \(R\) masked minus observed VFE. Entries are floating-point differences rounded to nearest. Zero on S11 denotes an identical masked completion.}
\end{table}

\paragraph{Computing all gains.}
Let \(D\) be the jittered candidate Gram, \(C=K_{X,\mathrm{cand}}/\sqrt v\) the noise-scaled cross matrix and \(\bar y=y/\sqrt v\). Order the existing prefix \(S\) before the unused rows \(J\). Set \(H=D+C^\top C\), \(b=C^\top\bar y\). Write \(D_c,H_c\) for the Schur complements of the \(SS\) blocks, and set
\[
 C_c=C_J-C_S D_{SS}^{-1}D_{SJ},\quad T_c=C_c^\top C_c,
 \qquad b_c=b_J-H_{JS}H_{SS}^{-1}b_S .
\]
For any two remaining rows \(I\), restrict these matrices and vectors to \(I\), denoting the restrictions by a subscript \(I\). Twice the \emph{total} observed VFE gain is
\[
 \tr(D_I^{-1}T_I)-\log(\det H_I/\det D_I)+b_I^\top H_I^{-1}b_I .
\]
Block elimination in the ridge optimum and determinant in \eqref{eq:c2-pair-gain} gives this expression, whose last term vanishes under masking. For a common prefix, differencing gains reverses the order of the KL subtraction. We divide the displayed doubled gains by \(2N\) for the per-observation comparison.

We first reduced \([C,\bar y]\) by streamed QR, then eliminated the prefix using triangular factors for \(D\) and the augmented ridge system. A second enumeration on the same reduced data used a whitened prefix, a new QR factorization for the ridge residual and successive scalar Schur complements. Both found the same winners and runners-up in all searches, and the trace-only Paired step recovered the next archived pair in every case. The maximum disagreement on retained doubled scores was below \(10^{-7}\) nats, compared with a minimum first-to-second margin above \(7\times10^{-4}\) nats. These checks do not bound errors in forming the shared reduced data.

We enumerated the completions after the full-path comparison. The benefit of using the response exceeded \(G_y\) in all twelve Free comparisons and ten Paired comparisons. Only S13 and S24 at \(M=512\) gave \(R_P<G_y\).

%% file: tables/completions_rows.tex
S11 & 512 & $2.80916$ & $23.87641$ & $39.89698$ & $60.96423$ \\
S11 & 2{,}000 & $0$ & $0.06254$ & $0.18805$ & $0.25059$ \\
S22 & 512 & $3.28046$ & $26.25504$ & $38.54453$ & $61.51911$ \\
S22 & 2{,}000 & $0.00120$ & $0.05051$ & $0.08944$ & $0.13876$ \\
S12 & 512 & $-10.65242$ & $75.25620$ & $87.76106$ & $173.66968$ \\
S12 & 2{,}000 & $0.01179$ & $0.95530$ & $1.16188$ & $2.10538$ \\
S13 & 512 & $14.23379$ & $57.17022$ & $52.23488$ & $95.17130$ \\
S13 & 2{,}000 & $0.01104$ & $0.11156$ & $0.15463$ & $0.25515$ \\
S14 & 512 & $-0.17483$ & $79.40597$ & $132.49409$ & $212.07489$ \\
S14 & 2{,}000 & $0.15182$ & $0.86124$ & $3.26937$ & $3.97879$ \\
S24 & 512 & $-13.72511$ & $48.21016$ & $41.77186$ & $103.70713$ \\
S24 & 2{,}000 & $0.01981$ & $0.24269$ & $0.25369$ & $0.47657$ \\

%% file: sections/panel_method.tex
\subsection{Prediction on the external panel}\label{app:physical-panel}

The 128-geometry analysis compares all 36 designs at the same 600 frequencies. The four Trace and observed VFE scores per channel were known before we added the two masked designs and the comparison with the full GP. Every sparse posterior used the observed response after selection.

\paragraph{The query class.}
For a geometry--frequency pair \(q\), let \(d_q\) be the two-component sparse minus full mean and \(V_q\) the full \emph{latent} covariance. We examine
\begin{equation}
 \eta=\frac{\max_{q} d_q^\top V_q^{-1}d_q}{\Delta_{\rm lat}}
 \label{eq:panel-fraction}
\end{equation}
when \(\Delta_{\rm lat}>0\). Each pair has positive definite covariance here. By \eqref{eq:block-fidelity} the numerator permits the best real linear combination at a single site, whereas the denominator allows arbitrary combinations across sites and all other latent linear queries. Both exclude the auxiliary inducing noise.

\paragraph{Bounding the latent covariance.}
We can bound every \(V_q\) without a full posterior solve for each query. For a scalar feature \(\varphi\), completing squares gives
\begin{equation}
 v_{\rm exact}(\varphi)
 =\max_{h}\{2\ip{\varphi}{h}-\|h\|_R^2\}
 =\min_z\{\|\varphi-T^*z\|^2+\|z\|^2\}.
 \label{eq:variance-dual}
\end{equation}
The gap between any two trials is \(\|\varphi-T^*z-h\|^2+\|z-Th\|^2\), with both residuals zero at \(h=R^{-1}\varphi,\ z=Th\). We can therefore restrict \(h\) to a tractable span for a lower bound and \(z\) to a subset of the observations for an upper bound.

Use all 3,232 dictionary rows \(Z\), which are training rows. Let \(D=K_{ZZ}+jI\), \(H_Z=D+K_{ZX}K_{XZ}/v\) and \(\rho_q\) be the residual fraction of the geometry variance at \(q\) after orthogonal projection onto all training geometry features. Then
\begin{align}
 V_q^-&=\rho_q K_{qq}+K_{qZ}H_Z^{-1}K_{Zq}\ \preceq V_q,\nonumber\\
 V_q&\preceq V_q^+=K_{qq}-K_{qZ}(K_{ZZ}+vI)^{-1}K_{Zq}.
 \label{eq:panel-covariance}
\end{align}
Apply \eqref{eq:variance-dual} to each combination of the two components, extending the feature space by independent noise coordinates for \(Z\). The restricted precision form on the noisy dictionary rows has Gram \(H_Z\). Since \(T\) annihilates the query part with geometry orthogonal to all training geometries, that part is also orthogonal to these rows in the \(R\)-inner product. Including it in the trial span adds exactly \(\rho_q K_{qq}\) because the two rows at \(q\) share a geometry factor. For the upper bound retain only the observations at \(Z\) with their original noise variance.

Distinct test and training geometries and strict positive definiteness of the geometry kernel give \(\rho_q>0\). Together with positive query frequencies this implies \(V_q^-\succ0\). Inversion reverses the matrix inequalities, so substituting \(V_q^+\) and \(V_q^-\) gives lower and upper bounds, respectively, on \(\eta\) (Table~\ref{tab:panel}). The two maximizing sites may differ.

\paragraph{Reference means and error checks.}
The full mean uses all \(121{,}200\) training rows. For an approximate solve \(x\) of \(Bx=y\), the squared \(R\)-norm of the mean error is \(r^\top K B^{-1}r/v\le\|r\|^2/v\), \(r=y-Bx\). This follows by substituting \(x-B^{-1}y=-B^{-1}r\) in the feature representation. We refined the archived trial by preconditioned conjugate gradients using signed-grid FFT products and a dictionary preconditioner. We checked the residual on a finer grid and compared individual values by direct kernel multiplication. For each sparse solution we recomputed the two terms in \eqref{eq:latent-direction} and the auxiliary noise norm, and compared their sum with \(q_A-q_B\).

The largest residual norm on the finer grid was below \(2.1\times10^{-10}\), and the largest difference from direct multiplication on the sampled entries was below \(6.1\times10^{-13}\) in standardized mean units. All 36 sparse and six full quadratic values fell in their respective archived enclosures. The two ways of evaluating \(\Delta_y\) differed by at most \(1.7\times10^{-7}\) in total. Because the geometry Gram matrices can be ill-conditioned, we repeated the computations of \(\rho_q\) using 60 decimal digits. The maximum relative discrepancy was below \(4.1\times10^{-7}\). These checks do not bound every floating-point operation by interval arithmetic.

\begin{table}[p]\centering\small
\caption{Direction loss and predictive scores for the frozen designs on 128 geometries.}\label{tab:panel}
\setlength{\tabcolsep}{3.1pt}
\begin{tabular}{@{}lllrrrrrrrr@{}}
\toprule
 & & & \multicolumn{2}{c}{Direction loss} &\multicolumn{2}{c}{\(\eta\) (\%)} &\multicolumn{2}{c}{\(\times 10^3\)} & &\\
\cmidrule(lr){4-5}\cmidrule(lr){6-7}\cmidrule(lr){8-9}
 & Rule & & \(\Delta_{\rm lat}\) & \(j\|\beta\|^2\) & Lower & Upper & \(D_{\rm GP}\) & RMSE & NLPD & Cov.\ (\%)\\
\midrule
\input{tables/panel_rows.tex} 
\bottomrule
\end{tabular}
\TableNote{P and F denote Paired and Free, Mask and Obs.\ the two VFE rules. Entries are numerical, rounded to nearest. The direction columns sum to \(\Delta_y\) before rounding. Bounds on \(\eta\) use \eqref{eq:panel-covariance} for the latent process. The last four columns use unstandardized responses, with joint NLPD in nats per complex observation. Coverage uses the joint 95\% prediction ellipse with observation noise and output jitter.}
\end{table}
\FloatBarrier

The auxiliary coordinates can change the ordering of the designs. For masked S13, Paired has the smaller \(\Delta_y\) and Free the smaller \(\Delta_{\rm lat}\). On every channel in both families, using the response reduced \(D_{\rm GP}\) by more than three times the absolute difference between families under observed VFE.

A comparison by individual geometry followed the analysis of aggregate errors. Relative to masking, using the response improved mean-square agreement with the full GP in all \(12\times128=1{,}536\) whole-spectrum comparisons, agreement with simulation in 1,142 and joint NLPD in 1,053. These counts reuse the same geometries and channels. For S22 under observed VFE, joint NLPD was \(-6.71719\) for Free and \(-6.71818\) for Paired.

\FloatBarrier

%% file: tables/panel_rows.tex
S11 & Trace & P & 2757.7 & 632.8 & 0.077 & 1.067 & 1.0295 & 11.4496 & -6.7653 & 87.88 \\
 & Trace & F & 2901.8 & 650.0 & 0.074 & 0.969 & 1.0394 & 11.4544 & -6.7642 & 87.93 \\
 & Mask & P & 2772.2 & 633.0 & 0.079 & 1.121 & 1.0304 & 11.4519 & -6.7649 & 87.90 \\
 & Mask & F & 2922.3 & 636.9 & 0.086 & 1.183 & 1.0468 & 11.4519 & -6.7648 & 87.97 \\
 & Obs. & P & 2042.5 & 674.4 & 0.041 & 1.178 & 0.8323 & 11.4500 & -6.7662 & 87.99 \\
 & Obs. & F & 1874.1 & 680.5 & 0.036 & 1.213 & 0.7795 & 11.4408 & -6.7678 & 88.05 \\
\addlinespace
S22 & Trace & P & 2259.4 & 557.6 & 0.042 & 2.651 & 0.9469 & 11.6655 & -6.7152 & 87.49 \\
 & Trace & F & 2448.1 & 562.4 & 0.112 & 2.606 & 1.0106 & 11.6723 & -6.7139 & 87.45 \\
 & Mask & P & 2270.9 & 550.1 & 0.038 & 2.749 & 0.9597 & 11.6682 & -6.7146 & 87.53 \\
 & Mask & F & 2389.5 & 560.1 & 0.101 & 2.628 & 0.9901 & 11.6700 & -6.7142 & 87.43 \\
 & Obs. & P & 1807.6 & 553.7 & 0.044 & 3.065 & 0.8006 & 11.6542 & -6.7182 & 87.53 \\
 & Obs. & F & 1651.8 & 592.6 & 0.044 & 3.464 & 0.7506 & 11.6564 & -6.7172 & 87.49 \\
\addlinespace
S12 & Trace & P & 16992.9 & 904.2 & 0.102 & 1.619 & 0.6133 & 1.4442 & -10.8589 & 96.28 \\
 & Trace & F & 16358.1 & 960.8 & 0.090 & 1.178 & 0.5873 & 1.4346 & -10.8646 & 96.44 \\
 & Mask & P & 16761.2 & 913.0 & 0.101 & 1.589 & 0.6114 & 1.4474 & -10.8571 & 96.27 \\
 & Mask & F & 16962.8 & 935.5 & 0.127 & 1.401 & 0.6001 & 1.4296 & -10.8684 & 96.63 \\
 & Obs. & P & 9769.8 & 1365.3 & 0.086 & 1.355 & 0.4278 & 1.3697 & -10.9054 & 96.79 \\
 & Obs. & F & 8992.3 & 1398.0 & 0.087 & 1.370 & 0.4008 & 1.3598 & -10.9146 & 96.86 \\
\addlinespace
S13 & Trace & P & 2323.3 & 400.6 & 0.059 & 1.408 & 1.6420 & 7.4803 & -6.9364 & 100.00 \\
 & Trace & F & 2362.2 & 421.3 & 0.050 & 0.813 & 1.6462 & 7.4976 & -6.9350 & 100.00 \\
 & Mask & P & 2320.0 & 417.0 & 0.057 & 1.325 & 1.6356 & 7.4793 & -6.9364 & 100.00 \\
 & Mask & F & 2312.8 & 435.2 & 0.054 & 0.765 & 1.6412 & 7.4935 & -6.9352 & 100.00 \\
 & Obs. & P & 1627.1 & 481.5 & 0.048 & 1.100 & 1.3055 & 7.3881 & -6.9406 & 100.00 \\
 & Obs. & F & 1483.6 & 466.3 & 0.053 & 1.346 & 1.2203 & 7.3612 & -6.9415 & 100.00 \\
\addlinespace
S14 & Trace & P & 20476.9 & 828.0 & 0.084 & 1.645 & 0.2358 & 0.9046 & -11.7082 & 84.62 \\
 & Trace & F & 19819.5 & 820.2 & 0.088 & 1.847 & 0.2373 & 0.9076 & -11.6943 & 84.55 \\
 & Mask & P & 20254.2 & 810.3 & 0.080 & 1.484 & 0.2379 & 0.9049 & -11.7050 & 84.67 \\
 & Mask & F & 20352.5 & 789.3 & 0.082 & 1.723 & 0.2386 & 0.9075 & -11.6970 & 84.66 \\
 & Obs. & P & 11912.6 & 1154.7 & 0.059 & 1.453 & 0.1713 & 0.8930 & -11.7334 & 84.79 \\
 & Obs. & F & 10766.2 & 1237.3 & 0.059 & 1.346 & 0.1595 & 0.8890 & -11.7591 & 85.02 \\
\addlinespace
S24 & Trace & P & 4837.6 & 470.5 & 0.025 & 0.661 & 2.5075 & 8.1178 & -6.8898 & 100.00 \\
 & Trace & F & 4988.0 & 499.8 & 0.032 & 0.607 & 2.5569 & 8.1714 & -6.8860 & 100.00 \\
 & Mask & P & 4798.0 & 487.3 & 0.026 & 0.681 & 2.5016 & 8.0978 & -6.8910 & 100.00 \\
 & Mask & F & 5029.0 & 484.9 & 0.035 & 0.583 & 2.6020 & 8.1761 & -6.8856 & 100.00 \\
 & Obs. & P & 3479.1 & 640.9 & 0.031 & 0.740 & 2.0250 & 7.9431 & -6.8982 & 100.00 \\
 & Obs. & F & 3056.7 & 635.9 & 0.030 & 0.862 & 1.8847 & 7.8710 & -6.9020 & 100.00 \\

%% file: sections/geometry_method.tex
\subsection{Numerical checks of the rank and site bounds}\label{app:geometry-diagnostic}

For a positive operator \(D\), write \(r(D),g(D),j(D)\) for the first \(m\ge0\) at which the rank tail at \(2m\), the geometry tail at \(m\), and \(J_{2m,m}(D)\), respectively, fall to \(2N(0.01)\) or below. Subscripts \(0,y\) use \(D_0=\phi(C_0)\) and \(D_y\). Use \(s\) for the first non-exclusion when adding \(\operatorname{Tail}_m(UU^*)\) to the larger of the rank and geometry tails of \(D_0\), and \(a\) when adding it to \(J_{2m,m}(D_0)\).

\begin{table}[htbp]\centering\small
\caption{Full-band mean tails and site bounds at 600 separate frequencies per channel.}\label{tab:geometry}
\setlength{\tabcolsep}{4.4pt}
\begin{tabular}{@{}lrrrrrr@{}}\toprule
Channel & Full & \(g_y>g_0\) & \(g_y>s\) & \(j_0>\max(r_0,g_0)\) & \(j_y>j_0\) & \(j_y>\max(r_y,g_y,a)\)\\\midrule
\input{tables/geometry_rows.tex} 
\bottomrule\end{tabular}
\TableNote{Full gives the first \(m\) not excluded by the mean tail alone on all \(121{,}200\) training rows. The last five columns count frequencies satisfying each strict inequality (\(N=202\) per problem). The additive count \(a\) equaled \(j_0\) throughout.}
\end{table}

\paragraph{Dependence among comparisons.}
Incorporating the response raised \(g_0\) in 2,769 problems, yet \(g_y\) exceeded \(s\) in only 233 and was smaller in 2,744. This comparison of the separate bounds motivated the joint relaxation, which we tested on the same problems. Against \(\max(r_y,g_y)\) alone it gained a site in 704 cases. Adding \(a\) to the comparison removes one gain. On S24 at 48.5 GHz, \(j_y=j_0=a=15\) while \(r_y=14\) and \(g_y=12\). The supplement gives both protocols and the per-frequency records.

\paragraph{Full-band mean.}
For \(\beta=B^{-1}y\), group \(u\) by geometry, \(u=\sum_i a(x_i)\otimes h_i\), where \(h_i=\sum_{l,b}\beta_{ilb} b_b(t_{il})\). If \(A_g^*A_g\) is the geometry Gram and \(H\) the Gram of the \(h_i\), the nonzero eigenvalues of \(UU^*\) are those of \(A_g H A_g^*\). We used the full solves from Appendix~\ref{app:physical-panel} and a real representation of the complex frequency features with coordinates
\[
 \frac{\sqrt{2b}}{\alpha+b+it}
 \left(\frac{\alpha-b+it}{\alpha+b+it}\right)^l,\qquad
 b=\sqrt{\alpha^2+\max t^2},\quad l\ge0 .
\]
Summing the geometric series recovers \eqref{eq:auto-preliminaries-01}. With \(\rho=(b-\alpha)/(b+\alpha)\), the squared ratio is at most \(\rho\). We kept \(L\) terms with \(\rho^L\le10^{-32}\) and checked the frequency Gram calculation by signed FFT products at two spacings. The maximum absolute tail difference was below \(4\times10^{-8}\) in total squared norm.

\paragraph{Separate frequency problems.}
Take \(TT^*=V\Lambda V^*\) on the positive spectrum and \(E=T^*V\Lambda^{-1/2}\). In these orthonormal feature coordinates the two score matrices are \(\phi(\Lambda)\) and \(\phi(\Lambda)+dd^\top\), with \(d=\Lambda^{1/2}(I+\Lambda)^{-1}V^*\bar y\). For any feature vector expressed as a linear combination of physical rows, we computed the geometry partial trace of its outer product by contracting its coefficients with the frequency Gram. We also recomputed the scores using a Cholesky factor \(K=LL^\top\), the eigenvectors of \(L^\top L/v\) and a separately assembled signed kernel.

For each joint test we retained a threshold at the last exclusion and a feasible weight calculation from \eqref{eq:joint-relax} at the next count. The latter uses the leading geometry eigenspace at a trial threshold and assigns zero weight to scores at or below \(10^{-8}\). A single eigenspace need not suffice at a tie, but the search resolved every recorded test.

Across 10,800 crossings the largest discrepancy between factorizations in the normalized endpoints was below \(2\times10^{-12}\), compared with a smallest threshold margin above \(6\times10^{-8}\). In nine problems a computed capacity lay just outside \([0,1]\), by less than \(3\times10^{-9}\). After clipping those weights we repeated all 54 endpoint checks for those problems with explicit frequency features and a thin QR factorization. The largest normalized difference was below \(9\times10^{-13}\). These floating-point consistency checks neither certify rounding errors nor imply independence across frequencies.

%% file: tables/geometry_rows.tex
S11 & 2 & 458 & 9 & 36 & 195 & 84 \\
S22 & 2 & 460 & 27 & 38 & 257 & 146 \\
S12 & 3 & 574 & 47 & 85 & 263 & 171 \\
S13 & 3 & 300 & 10 & 18 & 186 & 49 \\
S14 & 4 & 588 & 23 & 49 & 207 & 103 \\
S24 & 4 & 389 & 117 & 53 & 285 & 150 \\
\midrule All & -- & 2769 & 233 & 279 & 1393 & 703 \\

%% file: sections/numerical_certificates.tex
\section{Numerical bounds for prior and posterior budgets}\label{app:controlled-details}

\subsection{Finite prior designs and bandwidth controls}\label{app:prior-mechanism}\label{sec:prior-mechanism}

\paragraph{Positive-band point designs.}
Let $c=2\alpha=1$. We use uniform geometry on $[0,1]^d$ with normalized radial Mat\'ern-$5/2$ covariance of length scale \(\ell=0.25\), so \(a=\sqrt{5}/\ell\) in \eqref{eq:scalar-gap-matern}. Frequency is independent and uniform on $[W/4,W]$. Candidates combine the three frequencies $W/4$, $W/2$ and $W$ with 129 grid points in one dimension or 128 Sobol points in three. The alternative pool doubles the grid density in one dimension and changes both the size and the scramble in three.

The greedy rules maximize the reduction in integrated prior variance at each step by adding one scalar component (Free) or a complete site (Paired). Table~\ref{tab:prior-band} compares the first stored prefixes to reach a common tolerance in each dimension with the crossing of the quadrature spectral tail.

\begin{figure}[tb]
\centering
\includegraphics[width=.94\linewidth]{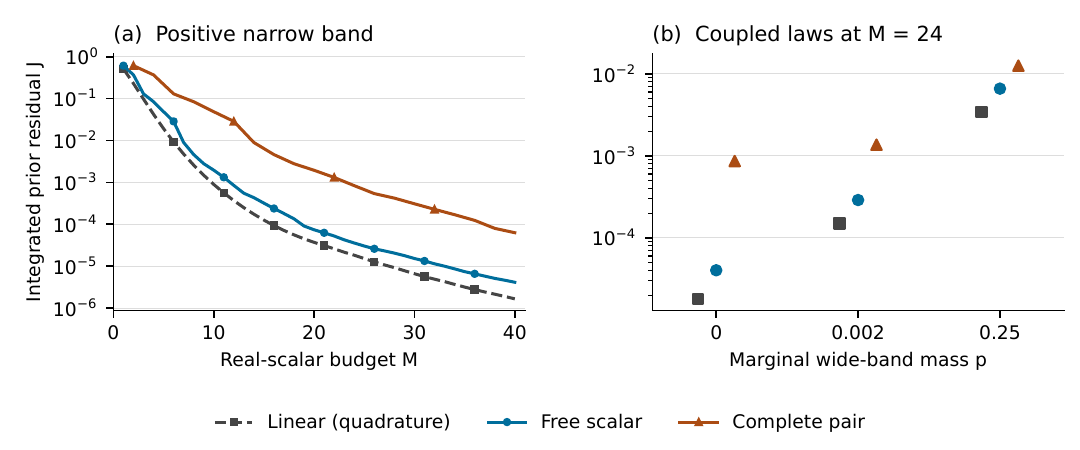}
\caption{Prior residuals for the quadrature spectrum and two greedy designs. (a) Independent $t\in[W/4,W]$, $W/(2\alpha)=0.005$. (b) Coupled inputs with wide-band mass $p$.}\label{fig:prior-mechanism}
\end{figure}

On a narrow band, Free can devote more scalars to distinct geometries. For the unit interval in Figure~\ref{fig:prior-mechanism}(a), the first tested crossings of $J\le10^{-3}$ occur at spectral rank 10, at 12 Free scalars and at 24 Paired scalars (12 sites). Since Theorem~\ref{thm:pair-free} gives an existential bandwidth threshold $W_0$, we also bound the optimum over continuous sites at this particular bandwidth.

\begin{table}[htbp]\centering\small
\caption{First tested scalar budgets reaching each prior tolerance on a positive band.}\label{tab:prior-band}
\begin{tabular}{@{}ccccccc@{}}\toprule
$d$ & $W/c$ & tolerance & $L$ & $(F,P)$ & alternate $(F,P)$ & $J_{\rm anchor}/J_{\rm pair}$\\\midrule
1 & 0.005 & 0.001 & 10 & (12,24) & (12,24) & 0.157 \\
1 & 0.05 & 0.001 & 13 & (15,24) & (15,24) & 0.681 \\
1 & 0.5 & 0.001 & 24 & (30,32) & (30,34) & 11.229 \\
3 & 0.005 & 0.4 & 13 & (22,44) & (22,44) & 0.782 \\
3 & 0.05 & 0.4 & 13 & (22,44) & (22,44) & 0.784 \\
3 & 0.5 & 0.4 & 16 & (27,46) & (27,44) & 0.886 \\
\bottomrule\end{tabular}
\TableNote{$L,F,P$ give the rank for the quadrature tail and the scalar counts for Free and Paired. The last column compares a separate 24-scalar anchor design with a 32-scalar Paired design.}
\end{table}

To test the allocation in Theorem~\ref{thm:pair-free} against 16 paired sites, the anchor design spends 20 scalars on real evaluations at frequency $W/2$ at distinct geometries and four on positive-frequency corrections.

In one dimension the anchor design has smaller residual at $W/c=0.005$ and larger residual at $0.5$. These finite designs leave the theorem's bandwidth and tolerance thresholds unspecified.

We recomputed the residuals with triangular solves and independent Laguerre frequency features at zero jitter. The final two integrations differ by at most $0.028\%$ for the point designs, while the last spectral refinement changes the three-dimensional $M=64$ tail by about $0.64\%$ at the narrowest bandwidth.

\paragraph{Finite budgets over continuous sites.}
Even with arbitrary continuous sites, pairing costs at least $20/11$ times as many scalars at $J\le10^{-3}$ for the law in panel~(a) ($\ell=1/4$, $2\alpha=1$, $W=1/200$). The minimum scalar budgets are $10$ for Linear, $10$--$11$ for Free and $20$--$22$ for Paired.

Two interval-arithmetic Galerkin calculations bound the continuous geometry tail after nine modes from below by $1.455\times10^{-3}$ and $1.452\times10^{-3}$. This excludes every design using only nine geometries and, by independence and unit frequency trace, every rank-nine linear design. At the positive anchor $t=1/400$, ten- and eleven-site real-component designs have upper bounds $1.431\times10^{-3}$ and $9.441\times10^{-4}$, with pair completion preserving feasibility. A ten-dimensional linear trial attains $9.655\times10^{-4}$. These bounds also fix the three budgets at $(10,10,20)$ throughout $[0.001431,0.001452]$, including the exploratory tolerance $0.00144$.

\paragraph{Continuous-site certificate.}\label{app:continuous}
In the unit interval use \(a=\sqrt{80}\), \(s_g=c=1\), uniform frequency on \([W/4,W]\) with \(W=1/200\), and the normalized real frequency row at \(W/2\). A compression of the geometry integral operator to normalized cell indicators has eigenvalues bounded above by the corresponding full eigenvalues. The principal calculation uses analytic cell integrals on 48 and 96 equal cells, enclosing the eigensystem by a residual and an orthogonality bound. Independently, on 96 cells, integer inertia tests give lower bounds for eigenvalues 10 through 35, whose sum already excludes rank nine. Independence makes each product eigenvalue \(g_i\eta_j\). Any nine such terms sum to at most \(\sum_{i\le9}g_i\), since \(\sum_j\eta_j=1\) and at most nine distinct geometry indices occur. A design on nine sites is also excluded by enlarging its geometry span to include all frequency directions.

The point trials use \(x_i=(4i+1)/(4q-2)\), \(0\le i<q\), \(q=10,11\). For geometry cell \(b\), let \(v_b\) contain the cell means of the cross-covariances with the \(q\) sites. For fixed \(w_b\), the mean captured geometry variance is at least \(2w_b^\top v_b-w_b^\top K_{ZZ}w_b\). We average over cells and multiply by a lower bound on the captured frequency variance.

The linear trial uses ten dyadic vectors in a 256-cell indicator basis, correcting for the norm of their Gram matrix. The numerical crossings in Figure~\ref{fig:prior-mechanism} use different locations.

The two piecewise-constant Galerkin lower bounds are $0.001455456722$ and $0.001452857056$. The ten- and eleven-site real-component upper bounds are $0.001430327739$ and $0.000944008767$, and the ten-dimensional linear upper bound is $0.000965469084$.

\paragraph{Geometry-dependent frequency laws.}
Use the same one-dimensional geometry kernel and set $s=2x-1$. Conditional on $x$, the probability of the wide branch is $p(1+hs)$. On the core branch take $t=W(1/4+3v/4)$ with $W=0.005$ and on the wide branch take $t=0.5+v$, where $0\le v\le1$. Write $\mu_b$ for the mean of $s$ within branch $b$. The conditional density of $v$ is
\[
  1+a(s-\mu_b)(2v-1)/(1+|\mu_b|).
\]
On branches of positive mass, $\mu_{\rm wide}=h/3$ and $\mu_{\rm core}=-ph/[3(1-p)]$. Product controls use $a=h=0$, while coupled cases use \(a=0.85\) throughout, with \(h=0\) for \(p=0\) and \(h=0.7\) for \(p>0\). Here \(a\) denotes only the density coefficient. Centering by $\mu_b$ preserves the continuous frequency marginal and leaves the geometry marginal uniform. Midpoint geometry quadrature approximates the matching frequency marginals to order $n_x^{-2}$.

\begin{table}[htbp]\centering\small
\caption{Prior residuals at $M=24$ and first tested crossings of $J\le0.003$.}\label{tab:prior-coupled}
\begin{tabular}{@{}llcccc@{}}\toprule
$p$ & law & $J_L$ & $J_F$ & $J_P$ & crossing $(L,F,P)$\\\midrule
0 & product & $1.821\times10^{-5}$ & $4.03\times10^{-5}$ & 0.000865 & (8,12,20) \\
0 & coupled & $1.807\times10^{-5}$ & $4.03\times10^{-5}$ & 0.000865 & (8,12,20) \\
0.002 & product & 0.0001605 & 0.0002968 & 0.001369 & (12,12,20) \\
0.002 & coupled & 0.0001509 & 0.0002895 & 0.001369 & (12,12,20) \\
0.25 & product & 0.003897 & 0.008062 & 0.01368 & (28,36,40) \\
0.25 & coupled & 0.003426 & 0.006608 & 0.0126 & (28,36,40) \\
\bottomrule\end{tabular}
\TableNote{At each wide-band mass $p$ the two laws have identical continuous marginals. Residuals use the fine joint quadrature. Crossings are in real scalars on $M=4,8,\ldots,40$, in Linear, Free, Paired order.}
\end{table}

At fixed budget the Free design loses accuracy as frequency mass moves outside the narrow core. In Figure~\ref{fig:prior-mechanism}(b) a broad component of mass $0.002$ raises the residual from $4.03\times10^{-5}$ to $2.90\times10^{-4}$, and at mass $0.25$ it reaches $6.61\times10^{-3}$. Matching both continuous marginals isolates the effect of dependence on the joint prior covariance without using response data.

The quadrature spectral tail uses the full signed joint Gram matrix. Both selection rules use the same $39\times6$ candidate lattice, which allows sites outside the observation support. Refining the integration from $90\times6$ to $160\times7$ changes the reported curves by at most $1.66\%$ and preserves the reported crossings. A second covariance calculation agrees with the conditional residuals to $2.11\times10^{-13}$ in absolute value.

For the weighted leakage test for free points versus linear rank, take $r=W/\sqrt{1+W^2}$ and $R=1.5/\sqrt{1+1.5^2}$. Use $\delta=p(1+h)$, which bounds the conditional tail uniformly in geometry and hence against every squared coordinate weight. With $q=1/6$ and the conservative choice $\gamma_g=5/(192\cdot20^6)$, all six cases in Table~\ref{tab:prior-coupled} fail the sufficient inequality, including the core-only case at this $W$. As a separate arithmetic control, $W=10^{-36}$, $p=10^{-75}$ and $h=0.7$ give positive slack $6.10\times10^{-11}$ at 100-digit precision. The tail at that mass is unresolved in double-precision residual curves. This checks the scalar inequality in Theorem~\ref{thm:coupled-continuum}, whose other hypotheses include integrability and divergence of the budgets.

\paragraph{Scaling at fixed bandwidth.} With independent uniform geometry and frequency we varied the scalar budget at each of $W/c=0.005,0.05,0.5$, where $c=2\alpha$.

\begin{figure}[!ht]
\centering
\includegraphics[width=.84\linewidth]{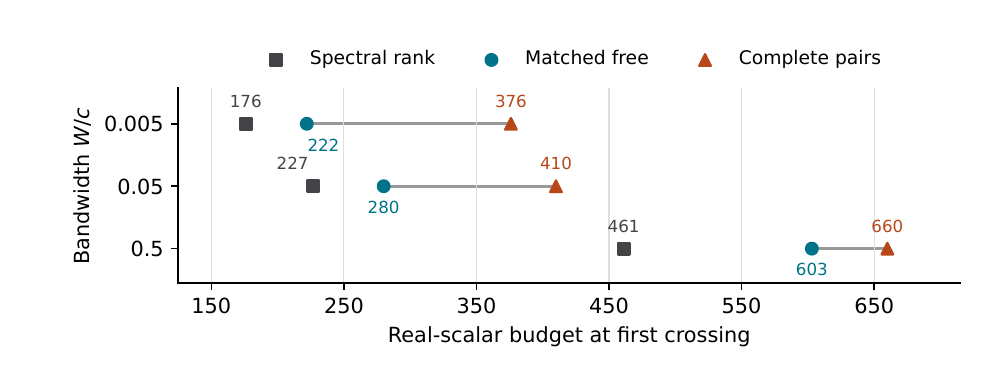}
\caption{First numerical crossings of $J\le10^{-9}$ for the one-dimensional product law ($\ell=1/4$). Point budgets use prescribed frequency anchors and geometry prefixes.}\label{fig:finite-prior-crossings}
\end{figure}

Both designs use the same ordered frequency anchors and nested geometry sites, but Free can select a different prefix length for each component. As the band widens in Figure~\ref{fig:finite-prior-crossings}, the Paired/Free ratio falls from $376/222$ to $410/280$ and then $660/603$ (about $1.694$, $1.464$ and $1.095$).

Over both length scales ($\ell=0.25,0.5$) and all three bands, one-dimensional log--log fits at $M=512$--$2048$ give decay exponents $5.003$--$5.035$ for the spectral tail, $5.028$--$5.069$ for matched Free and $5.009$--$5.120$ for Paired. In three dimensions the spectral estimates range from $1.284$ to $1.775$ at $M=128$--$512$, with no uniform approach to $5/3$. The frequency construction leaves positive mass beyond its twelve real directions, which limits extrapolation to larger budgets.

\FloatBarrier

\subsection{Frequency slices of the S13 covariance}\label{sec:matched-representation}

At \(0.1\)~GHz the fitted S13 warp still varies with geometry. To apply Theorem~\ref{thm:coupled-slice} to this frozen covariance, set \(d_f=2\alpha\). The squared paired coefficients of the first six native real Cayley modes are
\begin{equation}
  w_j(t)=\frac{d_f}{d_f^2+t^2}
           \left(\frac{t^2}{d_f^2+t^2}\right)^j,\qquad j=0,\ldots,5.
\label{eq:auto-experiments-01}
\end{equation}
The slice eigenvalues are those of the geometry Gram matrix with weights \(w_j(t)/v\) for noise variance \(v\). The rank bound uses the full covariance on this subdomain.

\begin{table}[!ht]
\centering\small
\caption{Rank and slice lower bounds on \(\Kstar/N\) for S13 with the fitted warp at \(0.1\)~GHz.}
\label{tab:warped}
\begin{tabular}{cccc}
\toprule
Geometry factor and count & Pairs & Rank-only interval & Paired-slice interval\\
\midrule
Mat\'ern, 700 & 8  & [.0146943,.0147048] & [.0532695,.0532722]\\
              & 9  & [.0094895,.0094987] & [.0341956,.0341981]\\
              &12  & [.0017064,.0017124] & [.0105197,.0105217]\\
              &13  & [.0010248,.0010299] & [.0081355,.0081373]\\
\addlinespace[2.5pt]
RQ, 1{,}013      & 5  & [.0264127,.0264300] & [.1328184,.1328218]\\
              & 6  & [.0082921,.0083066] & [.0328108,.0328139]\\
              & 8  & [.0018866,.0018961] & [.0101428,.0101452]\\
              & 9  & [.0006316,.0006389] & [.0031251,.0031271]\\
\bottomrule
\end{tabular}
\TableNote{Each pair costs two scalars. For \(G\) geometries we divide the sums bounding \(2\Kstar\) by \(4G\). Adjacent rows bracket the end of exclusion at \(0.01\) nats per real observation for each test. A bound below the threshold leaves feasibility open.}
\end{table}

At $0.01$ nats per real observation the slice bound raises the first site count it cannot exclude from 9 to 13 sites for Mat\'ern and from 6 to 9 for RQ (Table~\ref{tab:warped}). On the full S13 RQ band, taking the maximum with the contribution of 16 native modes adds nothing to the rank exclusion. At just eight sites the truncated bound lies in \([0.001523743,0.001524251]\), below \(0.01\), while the rank bound excludes even 487 sites. This interval covers only the truncated expression. Appendix~\ref{app:controlled} holds the warp constant to isolate the effect of bandwidth.

\FloatBarrier
\subsection{Controlled finite-product reference}\label{app:controlled}

We evaluate \eqref{eq:dec02-nonlinear} on 700 training
geometry coordinates using the fixed S13 signal scale and ARD
parameters and a radial Mat\'ern-\(5/2\) geometry factor.
The reference uses a common warp for all geometries, so the real
paired covariance is an exact finite product. Let
\(x_0=(0.2,0.2,2)\), \(w_0=\operatorname{softplus}(1+x_0^\top
\gamma_0)\), and define
\begin{equation}
 \gamma_0=(-0.1908092881781936,\allowbreak -0.11873324001508392,
 0.06259098478799077).
\label{eq:auto-appendix-15}
\end{equation}
For each frequency \(f\) in GHz put \(t=2\pi w_0 f\).
The real paired Gram is constructed from the rational covariance and
complementary covariance \(C=1/[c+\mathrm i(t-u)]\) and
\(P_c=1/[c+\mathrm i(t+u)]\), respectively. The \(2\times2\)
real frequency covariance block is
\begin{equation}
  \frac12\begin{pmatrix}
    \Re(C+P_c)&\Im(P_c-C)\\
    \Im(C+P_c)&\Re(C-P_c)
  \end{pmatrix}.
\label{eq:auto-appendix-16}
\end{equation}
The reference has
\(c=9.592342086572726\). The geometry factor is
\(\sigma_g^2(1+h+h^2/3)e^{-h}\), where
\(h=\sqrt{5\sum_l[(x_l-x'_l)/\ell_l]^2}\).
The geometry scale \(\sigma_g^2\) is \(1.2748317982747652\),
the ARD lengths \(\ell_l\) are
\((1.295978848301238,11.182431461680554,1.8945134654197382)\),
and the scalar observation noise variance is
\(v=0.00011624982718811583\).

For \(G\) geometries and \(F_{\rm freq}\) frequencies let \(N=2G F_{\rm freq}\). Table~\ref{tab:dec02-reference} compares the first budgets \(m\) that the lower bounds \(B_m/(2N)\) and \(C_m/(2N)\) cannot exclude at \(\Kstar/N\le0.01\).

\begin{table}[!ht]
\centering\small
\caption{First site counts not excluded by each lower bound with a common S13 warp.}
\label{tab:dec02-reference}
\begin{tabular}{lccc}
\toprule
Common frequency support & rank only & paired cap & Evaluation\\
\midrule
\(0.005\)--\(0.05\) GHz, ten constructed points &9&14&interval\\
\addlinespace[2.5pt]
\(0.1\) GHz, one measured-grid coordinate &9&13&interval\\
\addlinespace[2.5pt]
\(0.1\)--\(1\) GHz, ten measured-grid coordinates &23&23&FP64\\
\addlinespace[2.5pt]
\(0.1\)--\(60\) GHz, 600 measured-grid coordinates &739&739&FP64\\
\bottomrule
\end{tabular}
\TableNote{Counts are necessary at \(0.01\) nats per real observation. Interval rows use outward kernel-entry bounds and eigenvalue error bounds under the specified IEEE/BLAS arithmetic model.}
\end{table}

For the ten constructed narrow-band frequencies, at \(m=9\) the
intervals for the two lower bounds in nats per scalar are
\([0.0082205109,0.0082242302]\) and
\([0.0423614872,0.0423692052]\). At \(m=13\) the paired lower
bound remains in \([0.0125622169,0.0125705987]\), whereas at
\(m=14\) it is in \([0.0095926596,0.0096012064]\).
At the single positive \(0.1\) GHz coordinate the paired bound
is in \([0.0105192757,0.0105251424]\) at \(m=12\) and
\([0.0081346949,0.0081407107]\) at \(m=13\).
Ordered-eigenvalue enclosures and monotonicity give the indicated discrete crossings. In the narrow band, an unrestricted rank-\(2m\) design can use more than \(m\) geometry directions in the one real frequency mode that carries most of the spectral weight. In the full-band product control the leading scores satisfy the slice cap, so both bounds give the same crossing.

\FloatBarrier

\newpage
\subsection{Bounds for the six large models}\label{app:large}

\paragraph{Full-pool covariance implementation.}
For the coupled S13 calculation and the full-pool models, the implemented frequency denominator is $d_f=2\alpha=2\alpha_{\rm fit}+10^{-12}$, where $\alpha_{\rm fit}$ denotes the fitted positive parameter. In Section~\ref{sec:million}, $K$ is the signal-only Gram matrix, $Q=K_{XZ}(K_{ZZ}+10^{-6}I)^{-1}K_{ZX}$ and $B=K+vI$. The RQ shape parameter is one, with geometry factor proportional to $(1+r^2/2)^{-1}$ for ARD-scaled geometry distance $r$.

\begin{table}[ht]
\centering\small
\caption{Certified budget intervals for the six full-pool models at \(\mathcal K_*/N\le0.01\).}
\label{tab:budget}
\begin{tabular}{cccccc}
\toprule
Channel & Geometry kernel & Linear scalar rank & Prefix pairs & All pairs & Free scalars\\
\midrule
S11 & RBF & [646,\,701]   & --          & [323,\,4{,}000] & [646,\,7{,}000]\\
    & RQ  & [775,\,876]   & --          & [388,\,1{,}500] & [775,\,2{,}820]\\
\addlinespace[2.5pt]
S13 & RBF & [813,\,876]   & [2{,}501,\,2{,}562] & [407,\,2{,}500] & [813,\,4{,}145]\\
    & RQ  & [975,\,1{,}076]  & 1{,}373        & [488,\,1{,}325] & $[975,\,2{,}572]^\ddagger$\\
\addlinespace[2.5pt]
S14 & RBF & [1{,}014,\,1{,}151] & --          & [507,\,10{,}000] & $[1{,}014,\,20{,}000]^\dagger$\\
    & RQ  & [1{,}259,\,1{,}501] & --          & [630,\,6{,}000] & [1{,}259,\,11{,}000]\\
\bottomrule
\end{tabular}
\TableNote{Lower bounds are necessary and upper bounds sufficient. Counts are in real scalars for Linear and Free, in sites for Paired. Prefix intervals bound the first pass in a fixed sequence with jitter $10^{-6}$. Dashes mark uncertified crossings. $\dagger$ inherits the Paired upper bound. \(\ddagger\) uses the refined primal bound. Table~\ref{tab:certified-prediction} retains 2,576 scalars.}
\end{table}

For S14 RBF, the bound \(0.00939\) at 10,000 pairs gives the Free upper bound of 20,000 scalars by inclusion.

On S13 RQ the prescribed sequence first passes at 1,373 pairs. Using the training response to prune 175 pairs from the 1,500-pair design gives a nonprefix design with 1,325 pairs and $\mathcal K_*/N\le0.009888$, saving 48 sites (3.50\%) relative to the first passing prefix.

Removing individual components by the deletion score in Appendix~\ref{sec:response-aware-inversion} saves 74 scalars (2.79\%) from this certified 2,650-scalar S13 RQ parent but removes only two sites. On S11 RQ and S13 RBF the Free designs save 180 (6.00\%) and 855 (17.10\%) scalars from their certified 3,000- and 5,000-scalar parents. On S11 RBF and S14 RQ the prescribed 1,000 deletions save 12.50\% and 8.33\% of the respective paired budgets.

\paragraph{Refining the residual bound.}
On S13 RQ the original interval \([0.009943,0.01001]\) for 2,572 scalars straddled the tolerance. Reevaluating the primal residual on all \(1{,}215{,}600\) rows by integer summation, with the design, trial vector and upstream enclosures unchanged, gives \(\Kstar/N\le0.00998243\) (Appendix~\ref{app:dyadic}). This design uses 1,249 pairs and 74 singletons, narrowing the Free budget interval to \([975,2{,}572]\). Whether the optimal Free and Paired budgets differ on this target remains open.

\paragraph{Rank and site budgets.}
For all three channels the sufficient linear rank for RBF falls below the necessary rank for RQ, yet on S13 we found a smaller paired design for RQ. The optimal site intervals overlap. Even at a fixed budget the choice of sites matters. On S13 RBF, pruning reduces the sufficient count from 2,562 to 2,500 pairs (Table~\ref{tab:certified-prediction}). The original 2,500-site prefix fails under the same jitter convention.

\paragraph{Tightness of the one-sided certificate.}
At 1,373 pairs on S13 RQ, the decision turns on how tightly we bound the response term (Table~\ref{tab:certificate}). The trace-cap proxy substitutes the residual trace for the operator norm in the bound of \cite{burt2020}. The interval from directional moments still straddles the threshold. With the same determinant enclosure, the primal--dual test (Proposition~\ref{prop:one-sided}) takes the upper bound below $0.01$.

\begin{table}[ht]
\centering\small
\caption{Bounds on optimized KL for the fixed S13 RQ design with 1,373 pairs.}
\label{tab:certificate}
\begin{tabular}{lccc}
\toprule
Certificate & \(\mathcal K_*/N\) interval or upper & seconds & Decision\\
\midrule
Burt trace-cap proxy & [0,919.9] & -- & Undecided\\
\addlinespace[2.5pt]
Jensen/rank lower + trace-cap upper & [.00001756,919.9] & -- & Undecided\\
\addlinespace[2.5pt]
One moment (shared logdet) & [.003800,.01325] & -- & Undecided\\
\addlinespace[2.5pt]
Two moments (shared logdet) & [.007923,.01325] & 201.93 & Undecided\\
\addlinespace[2.5pt]
One-sided primal--dual & \(\le .009998\) & 134.31 & Pass\\
\addlinespace[2.5pt]
Two-sided certificate & [.009991,.009998] & -- & Pass\\
\bottomrule
\end{tabular}
\TableNote{The tolerance is $0.01$ nats per real observation. Moment and primal--dual bounds share the log-determinant enclosure. Times are per design after precomputing the full-system trial and shared matrix enclosures.}
\end{table}
\FloatBarrier

The upper bounds on $\mathcal K_*/N$ below cover the six Paired designs in Table~\ref{tab:budget} and two additional prefixes. For the five parents used in scalar deletion we recomputed the factors at fixed sites and response. On S14 RBF, extending the 9,000-site prefix to 10,000 distinct sites resolves the decision.\par\smallskip
{\centering\small
\begin{tabular}{@{}lrccr@{}}\toprule
Target & Pairs & Direct bound & Recomputed bound & Decision\\\midrule
S11 RBF & 4,000 & 0.008315252 & 0.008589435110 & Pass\\
S11 RQ  & 1,500 & 0.00977846 & 0.009830810089 & Pass\\
S13 RBF & 2,500 & 0.009777430349 & 0.009680814760 & Pass\\
S13 RQ  & 1,373 & 0.00999723644561 & -- & Pass\\
        & 1,325 & 0.00988707814948 & 0.00986313911 & Pass\\
S14 RBF & 9,000 & 0.01040286546 & -- & Undecided\\
        & 10,000 & 0.009387932297 & -- & Pass\\
S14 RQ  & 6,000 & 0.00909364110 & 0.009093641094 & Pass\\
\bottomrule\end{tabular}\par}

\paragraph{Resolution near the tolerance.}
For the fixed-jitter S13 RQ sequence, the lower bound at 1,372 sites exceeds the tolerance by about 0.291 total nats and the upper bound at 1,373 sites clears it by about 3.359 total nats. A second eigenvalue calculation with enlarged error bounds confirmed the rank-645 exclusion on S11 RBF using the same factor enclosure.

\paragraph{Deletion at positive jitter.}
Removing four scalars from the 2,576-scalar design increases the exact optimized KL for this nested pair with positive inducing jitter (Appendix~\ref{app:dyadic}). Yet the external RMSE changed by just \(-0.00055\%\) and \(+0.00057\%\) on the two cohorts in a separate retrospective calculation. 

\paragraph{Sensitivity to posterior tolerance.}\label{app:budget-tolerance}
For the same six models as in Table~\ref{tab:budget}, relaxing the tolerance to \(\mathcal K_*/N\le0.05\) gives the sufficient counts in Table~\ref{tab:budget-tolerance}.
\begin{table}[ht]
\centering\small
\caption{Feasible Paired designs at \(0.05\) nats per real observation.}
\label{tab:budget-tolerance}
\begin{tabular}{ccccc}
\toprule
& \multicolumn{2}{c}{RBF} & \multicolumn{2}{c}{RQ}\\
\cmidrule(lr){2-3}\cmidrule(lr){4-5}
Channel & Pairs & \(\mathcal K_*/N\) upper & Pairs & \(\mathcal K_*/N\) upper\\
\midrule
S11 & 1,000 & 0.02687793 & 1,000 & 0.02021260\\
S13 & 1,000 & 0.02143150 & 1,000 & 0.01908487\\
S14 & 3,000 & 0.03013365 & 2,000 & 0.04018991\\
\bottomrule
\end{tabular}
\TableNote{Upper bounds are rounded outward. Each pair costs two real scalars.}
\end{table}

\FloatBarrier

\subsection{Prediction after pruning}

Table~\ref{tab:certified-prediction} compares each Free design with its certified Paired parent at the conditional optima under the original likelihood. All ten relative RMSE changes were below $0.054\%$ in magnitude. Joint NLPD rose slightly in nine comparisons and fell for S14 RQ on the 128-geometry cohort. Coverage changed by less than 0.006 percentage points in every comparison, yet both S14 RQ designs covered only 84.60\% of the observed pairs on the 128 geometries.

\begin{table}[htbp]
\centering\small
\setlength{\tabcolsep}{2pt}
\caption{Training KL certificates and external scores for five frozen models.}
\label{tab:certified-prediction}
\begin{tabular}{ccccccc}
\toprule
Sites (vars.) & Certified \(\mathcal K_*/N\) & Decision & \multicolumn{2}{c}{253 geometries} & \multicolumn{2}{c}{128 geometries}\\
& & & RMSE & NLPD & RMSE & NLPD\\
\midrule
\multicolumn{7}{l}{\textit{S13 RQ}}\\
1,000 (2,000) & [.01392,.01909] & Fail & .004098501 & -7.146435 & .007034315 & -7.006797\\
\textbf{1,325 (2,650)} & \(\le .009888\) & Pass & .003769545 & -7.161343 & .006865509 & -7.019991\\
\textbf{1,323 (2,576)} & \(\le .009996\) & Pass & .003769734 & -7.161118 & .006865982 & -7.019778\\
1,373 (2,746) & [.009991,.009998] & Pass & .003796373 & -7.161425 & .006879706 & -7.019944\\
2,000 (4,000) & [.004219,.007882] & Pass & .003712096 & -7.166626 & .006833688 & -7.024659\\
\addlinespace[3pt]
\multicolumn{7}{l}{\textit{S11 RBF}}\\
\textbf{4,000 (8,000)} & \(< .008590\) & Pass & .004781010 & -7.837153 & .011498499 & -6.743358\\
\textbf{3,883 (7,000)} & \(< .008640\) & Pass & .004781573 & -7.837022 & .011498733 & -6.743308\\
\addlinespace[3pt]
\multicolumn{7}{l}{\textit{S11 RQ}}\\
\textbf{1,500 (3,000)} & \(< .009831\) & Pass & .004084946 & -7.895016 & .011408817 & -6.765097\\
\textbf{1,499 (2,820)} & \(< .009999\) & Pass & .004085407 & -7.894767 & .011409056 & -6.765052\\
\addlinespace[3pt]
\multicolumn{7}{l}{\textit{S13 RBF}}\\
\textbf{2,500 (5,000)} & \(< .009681\) & Pass & .005044180 & -7.117692 & .007593615 & -6.978436\\
\textbf{2,416 (4,145)} & \(< .009982\) & Pass & .005046876 & -7.117148 & .007595244 & -6.977969\\
\addlinespace[3pt]
\multicolumn{7}{l}{\textit{S14 RQ}}\\
\textbf{6,000 (12,000)} & \(< .009094\) & Pass & .000386395 & -13.207172 & .000833928 & -11.855958\\
\textbf{5,912 (11,000)} & \(< .009175\) & Pass & .000386406 & -13.207095 & .000833922 & -11.856103\\
\bottomrule
\end{tabular}
\TableNote{Bold rows pair each certified parent with its Free descendant. Other S13 RQ rows are Paired prefixes. Parentheses count real scalars. Decisions use the $0.01$ threshold with the specified inducing jitter. Joint 95\% coverage is 100\% for all five S13 RQ designs.}
\end{table}

On S13 RQ, moving from 2,000 to 1,325 pairs saved 33.75\% of the scalars and increased RMSE by 1.55\% and 0.47\% on 253 and 128 geometries. Removing 74 more scalars changed RMSE by less than $0.007\%$ on either cohort.

\paragraph{External scores for the five certified Free designs.}\label{app:large-prediction}
For the designs in Table~\ref{tab:certified-prediction} we report Free minus Paired, with RMSE changes relative to Paired (\%) and joint NLPD changes in nats per complex observation.\par\smallskip
{\centering\small\setlength{\tabcolsep}{4pt}\begin{tabular}{lrrrr}\toprule
Target & $\Delta$RMSE 253 (\%) & $\Delta$RMSE 128 (\%) & $\Delta$NLPD 253 & $\Delta$NLPD 128\\\midrule
S11 RBF & +0.0117884252 & +0.0020341417 & +0.0001310485 & +0.0000507363\\
S11 RQ & +0.0112849601 & +0.0020959885 & +0.0002491872 & +0.0000451417\\
S13 RBF & +0.0534609168 & +0.0214534794 & +0.0005436781 & +0.0004663119\\
S13 RQ & +0.0049989616 & +0.0068901597 & +0.0002252904 & +0.0002123027\\
S14 RQ & +0.0027308424 & -0.0007329538 & +0.0000770716 & -0.0001443355\\
\bottomrule\end{tabular}\par}

\par\noindent\begin{minipage}{\linewidth}
The joint 95\% prediction ellipses covered the following percentages of the observed pairs.\par\smallskip
{\centering\small\begin{tabular}{lrrrr}\toprule
Target & Parent 253 & Free 253 & Parent 128 & Free 128\\\midrule
S11 RBF & 99.5876152833 & 99.5876152833 & 86.5638020833 & 86.5585937500\\
S11 RQ & 99.9565217391 & 99.9565217391 & 87.0416666667 & 87.0442708333\\
S13 RBF & 100.0000000000 & 100.0000000000 & 99.9765625000 & 99.9765625000\\
S13 RQ & 100.0000000000 & 100.0000000000 & 100.0000000000 & 100.0000000000\\
S14 RQ & 97.8504611331 & 97.8504611331 & 84.6002604167 & 84.6028645833\\
\bottomrule\end{tabular}\par}

\end{minipage}

\paragraph{S13 RQ prediction along and beyond the prefix sequence.}
The designated jittered sequence first passes at 1,373 sites. On 253 geometries, this design reduces RMSE by 7.37\% relative to 1,000 sites (95\% paired geometry-bootstrap interval $[-.000333690,-.000270578]$ for the difference). It uses 31.35\% fewer sites than the 2,000-site design at 2.27\% higher RMSE. On 128 geometries, the corresponding RMSE decrease and increase are 2.20\% and 0.67\%.

Compared with the first passing prefix, the nonprefix design uses 3.50\% fewer sites and lowers RMSE by 0.71\% and 0.21\% on the two cohorts. Removing 74 individual components from this design changes RMSE by less than $5\times10^{-7}$ in absolute units on either cohort.

\FloatBarrier

\subsection{Enclosures for the candidate designs}

\paragraph{Composition of the Free designs.}
Supplementary Tables S4 and S5 give the intervals used for the comparisons in Tables~\ref{tab:certificate} and~\ref{tab:certified-prediction} at additional precision.
A site retaining only one component counts as a singleton, so $b$ complete pairs and $s$ singletons use $b+s$ sites and $2b+s$ real scalars.\par\smallskip
{\centering\small
\begin{tabular}{@{}lrrrrrr@{}}\toprule
Target & Scalars & Real & Imaginary & Pairs & Singletons & Sites\\\midrule
S11 RBF & 7,000 & 3,535 & 3,465 & 3,117 & 766 & 3,883\\
S11 RQ  & 2,820 & 1,421 & 1,399 & 1,321 & 178 & 1,499\\
S13 RBF & 4,145 & 2,078 & 2,067 & 1,729 & 687 & 2,416\\
S13 RQ  & 2,576 & 1,300 & 1,276 & 1,253 & 70 & 1,323\\
S14 RQ  & 11,000 & 5,481 & 5,519 & 5,088 & 824 & 5,912\\
\bottomrule\end{tabular}\par}\smallskip

For each candidate we recomputed the selected factors and primal--dual bounds on all 1,215,600 real observations, sharing the full-model quadratic, log-determinant bounds and rank floors within each target. The calculations use interval bounds on kernel entries and a binary64 BLAS rounding-error model. Each decision below uses the interval in its row before the separate refinement in \eqref{eq:dyadic}.\par\smallskip
{\centering\small
\begin{tabular}{@{}lrcl@{}}\toprule
Target & Scalars & $\mathcal K_*/N$ interval & Decision\\\midrule
S11 RBF & 7,000 & $[0.008101377219,0.008639391353]$ & Pass\\
S11 RQ  & 2,820 & $[0.009813575494,0.009998735046]$ & Pass\\
S13 RBF & 4,145 & $[0.009776316358,0.009981168431]$ & Pass\\
S13 RQ  & 2,576 & $[0.00993476754,0.00999512972598]$ & Pass\\
        & 2,572 & $[0.00994390509,0.01000420053]$ & Undecided\\
S14 RQ  & 11,000 & $[0,0.009174176739]$ & Pass\\
\bottomrule\end{tabular}\par}\smallskip

\begin{samepage}
The rank-974 lower bound for S13 RQ exceeds $0.0100418$. For S11 RQ and S13 RBF we tested the parent and three nearby candidates along each prespecified path of 1,000 deletions. On S11 RBF, both 7,006 and 7,000 scalars pass.\par
\end{samepage}

For S14 RQ we tested the design after exactly 1,000 deletions. The primal bound uses scalar products reduced in blocks of 64 columns and the covariance upper bound $\min(t_{\rm hi},t_{\rm hi}+\ell_{A,\rm hi}-\ell_{B,\rm lo})$. Appendix~\ref{app:large} compares the bounds on the paired parents.

Certification of the 1,325-pair S13 RQ design took about 18 minutes on an RTX~4060~Ti, excluding training and data preparation. Computations shared with other subsets of the same parent accounted for over 94\% of this time (Supplementary Section S4).

\input{sections/dyadic}

\FloatBarrier

%% file: sections/dyadic.tex
\subsection{Numerical assumptions and the S13 RQ certificate}\label{app:dyadic}
Signed differences in \eqref{eq:matched-kl-difference} cancel the full-model terms. An absolute pass at a million observations also needs bounds on \(q_B\) and \(\ell_B\), with \(\ell_H=\log\det(H/v)\) for \(H=A,B\). For the 2,572-scalar S13 RQ design, the original calculation used input enclosures and binary64 error bounds for matrix products, triangular solves and reductions. We retain its bounds on \(t=\tr E/v,\ell_A,\ell_B,q_B\) and refine only the upper endpoint for \(q_A\).

Write \(C=K_{XZ}\), \(D=K_{ZZ}+jI\) with \(j=10^{-6}\). The archived calculation factors \(D\) and then \(I+WW^\top/v\) with \(W=L^{-1}C^\top\) for a trial factor \(L\) of \(D\). In exact arithmetic with \(LL^\top=D\), \(t=(\tr K-\|W\|_F^2)/v\) and \(\ell_A=\log\det(I+WW^\top/v)\). For the 2,572-scalar design the operator error on \(D\) is bounded by \(1.42\times10^{-10}<j\), and the second factor has a Frobenius residual allowance below \(0.00404\) for the computed system. For symmetric matrices with \(H\succeq I\) and \(\|H-\widehat H\|_F\le e<1\), every point on the segment is bounded below by \((1-e)I\). Integrating the log determinant in dimension \(M\) gives \(|\log\det H-\log\det\widehat H|\le\sqrt M e/(1-e)\). The archived half-width for \(\ell_A\), including kernel, solve and noise allowances, is below \(0.617\).

The full-model determinant enclosure assumes a projected Gram \(0\preceq H_0\preceq K/v\) before roundoff. Positivity alone would not suffice. With \(S=(I+H_0)^{-1/2}\) and \(E_0=K/v-H_0\),
\[
 0\le\ell_B-\log\det(I+H_0)=\log\det(I+SE_0S)
 \le\tr(SE_0S)\le\tr E_0 .
\]
The last two steps use \(\log(1+x)\le x\) and \(S^2\preceq I\). For the 6,000-column S13 RQ approximation the log determinant before error allowances is about \(12{,}196.23\), the allowance is below \(0.431\) and the remaining trace below \(6.163\).

For rank exclusion a projected Gram below \(K/v\) supplies lower eigenvalue bounds by min--max. In the archived eigensystem we reduce the factor Gram eigenvalues using both the orthogonality defect and the reconstruction residual before removing the identity, allowing for errors in the triangular solve and applying \(\phi\). For the linear upper endpoint, a family of \(r\) trial tensor features with synthesis operator \(H\) scaled to satisfy \(HH^*\preceq I\) gives
\[
 c_r\le\Tail_r(C_0)\le\tr C_0-\|TH\|_{\rm HS}^2.
\]
Indeed \(HH^*\) is dominated by projection onto the span of the features. A trace upper bound and lower bounds on the column energies bound the right side from above. We take these enclosures, including the upstream spectral and full-solve calculations, as inputs. The compact records omit some of the large factors.

\paragraph{Recomputing the primal upper bound.}
Keep the archived coefficient vector \(\beta_Z\) and use
\[
 q_A\le v^{-1}\|y-C\beta_Z\|^2+\beta_Z^\top D\beta_Z .
\]
For every training row we round each computed product \(C_{ij}\beta_{Z,j}\) to a multiple of \(q=2^{-43}\) and sum exactly in signed 64-bit integers. Let \(s_i\) denote the resulting value and \(a_i\) the rounded response center minus \(s_i\). The input boxes have \(d_f>9\), frequency magnitude below 600, geometry amplitude below 1.3 and entrywise response error at most \(10^{-14}\). For \(d_f+ih\) either partial derivative of its reciprocal has modulus at most \(1/81\). With the archived radii \(e_g,e_d,e_\omega\) and \(\epsilon=2^{-52}\), we check
\[
 \frac{e_g}{9}+\frac{1.3(2e_\omega+e_d+1200\epsilon)}{81}
       +\frac{64\epsilon\,(1.3)}9 < 10^{-13}.
\]
The last term allows for binary64 evaluation of the two real reciprocal components, their combination and the coefficient product. We assume round-to-nearest with no reassociation and the operation and input bounds specified in the supplement. The two squared terms in each denominator add without cancellation. For each reciprocal component the rounded square, sum, reciprocal and numerator multiplications give absolute error below \(8\epsilon/9\) at the rounded arguments. Taking absolute errors before the signed combination avoids a relative-error assumption on a small difference. A full grid unit per term covers rounding to the grid and negligible subnormal terms. The integer sums fit since \((\|\beta_Z\|_1/6+1)/q<2^{63}-1\).

Set \(b=10^{-13}\|\beta_Z\|_1+Mq\) and \(e=b+q+10^{-14}\). Thus \(|s_i-(C\beta_Z)_i|\le b\) and \(|a_i-(y-C\beta_Z)_i|\le e\). The selected rows are training rows, so \(s_Z\) also approximates \(K_{ZZ}\beta_Z\). With \(v_-\) the noise lower endpoint,
\begin{equation}
 q_A\le
 \frac{\|a\|^2+2e\|a\|_1+Ne^2}{v_-}
 +\beta_Z^\top s_Z+b\|\beta_Z\|_1+(j+10^{-21})\|\beta_Z\|^2 .
 \label{eq:dyadic}
\end{equation}
The final allowance covers the binary representation of \(j\). Integer sums of absolute values and squares are retained per geometry. For a check using only the printed numbers, the three input radii \((e_g,e_d,e_\omega)\) are \(2^{-52}(5,6,1850)\). The archived inputs and the new integer totals give the following outward bounds for this 2,572-scalar trial,
\[
\begin{aligned}
 t_++\ell_{A,+}-\ell_{B,-}-q_{B,-}&\le-76890.880749850,&
 v_-&\ge0.0001162498271878309,\\
 \|\beta_Z\|_1&\le3014094.163890,&
 \|\beta_Z\|^2&\le6669324617.753,\\
 \|a\|_1&\le2503.670512135,&\|a\|^2&\le9.246802837358,\\
 \beta_Z^\top s_Z&\le14934.424884169.
\end{aligned}
\]
The first line comes from the upstream enclosures, the second from the stored coefficients, and the last two from the new calculation. Substitution in \eqref{eq:dyadic} yields
\[
 q_A\le101{,}160.163554,\qquad
 \frac{\Kstar}{N}\le
 \frac{t_++\ell_{A,+}-\ell_{B,-}+q_{A,+}-q_{B,-}}{2N}
 \le0.009982429584 .
\]
Both ceilings hold with the unrounded inputs as well. The original \(q_A\) upper endpoint exceeded \(101{,}213.09\). A second implementation with complex kernel entries and \(q=2^{-41}\) gave \(\Kstar/N\le0.00998245\). The two calculations share the frozen inputs and upstream enclosures, and both also passed on the original 2,576-scalar design.

At 2,576 scalars the same 43-bit calculation with its own enclosures gives \(q_A\le101{,}159.058177\) and \(\Kstar/N\le0.00997332\), compared with the previous upper bound \(0.00999513\). Thus the new upper bound at 2,572 is smaller than the \emph{old} one at 2,576. The exact losses have the opposite order. To see this, add back any removed component with nonzero training feature \(z\). Its conditional variance given the retained noisy rows \(Z\) is
\[
 \min_b \{\|z-Z^*b\|^2+j\|b\|^2\}>0 ,
\]
where \(Z\) maps a feature to its inner products with the retained rows. The added noisy measurement has nonzero conditional covariance with this training component and therefore increases \(Q\) by a nonzero positive semidefinite update. By ordered-eigenvalue monotonicity the trace of \(\phi(Q/v)\) increases strictly, and \(\Delta_y\) cannot increase.

\paragraph{Prediction after the four deletions.}
Keeping the original comparison in Table~\ref{tab:certified-prediction}, we evaluated the two nested masks separately with observation variance and no output jitter. We restricted the 4,000-row inducing factors to each design and refactored by QR. For the smaller design we also updated the original predictions by deleting the four coordinates using a Schur complement. Across both cohorts the largest absolute discrepancies from the reference at 2,576 or the update at 2,572 were below \(1.5\times10^{-11}\) for raw means and \(3.5\times10^{-15}\) for covariance entries. We saved prediction hashes before scoring, though both cohorts had been used before.

At 2,572, RMSE was \(0.003769713\) and \(0.006866022\) on the 253- and 128-geometry cohorts. Joint NLPD increased by about \(1.47\times10^{-5}\) and \(1.70\times10^{-5}\) relative to 2,576. Both designs covered all observations at the nominal 95\% level. These changes are numerical comparisons, separate from certification.

%% file: sections/training_details.tex
\section{Variational optimization and training schedules}\label{app:training}

\subsection{Conditional variational optimization}\label{app:conditional-optimization}
\begin{figure}[ht]
\centering
\includegraphics[width=.88\linewidth]{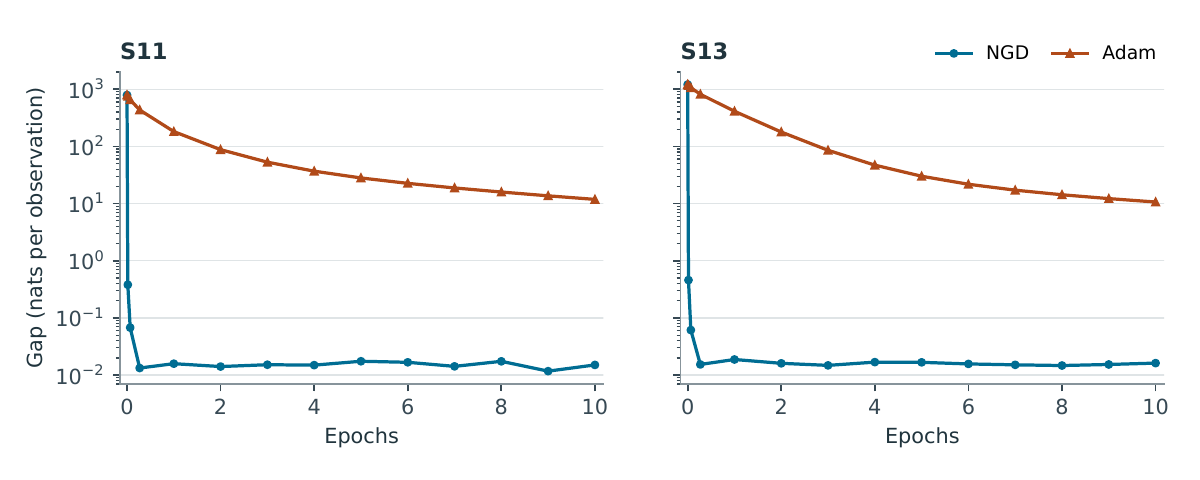}
\caption{Gap to the conditional optimum at \(M=512\) with kernel, noise and inducing sites fixed.}
\label{fig:optimizer}
\end{figure}

With kernel, noise and inducing locations fixed, the gap to the analytic conditional optimum is the optimization term in Lemma~\ref{thm:kl}. Figure~\ref{fig:optimizer} and Table~\ref{tab:optimizer} compare natural gradient descent (NGD) with Adam \cite{kingma2015} on 121,200 real training observations per channel. NGD uses the natural variational parameterization with learning rate \(0.1\) and Adam the Cholesky parameterization with learning rate \(0.01\). Both use the same sample order and minibatches of 2,048 for ten epochs.

\begin{table}[ht]
\centering
\small
\caption{Optimization gaps and elapsed time after ten epochs at \(M=512\).}
\label{tab:optimizer}
\begin{tabular}{cccc}
\toprule
Channel & Optimizer & Gap (nats/real scalar) & Seconds\\
\midrule
S11 & NGD & 0.0150821 & 30.60\\
S11 & Adam & 11.8427 & 25.25\\
\addlinespace[2.5pt]
S13 & NGD & 0.0162368 & 30.81\\
S13 & Adam & 10.6504 & 25.40\\
\bottomrule
\end{tabular}
\TableNote{Times cover the ten-epoch optimization trajectory in double precision on an RTX~4060~Ti.}
\end{table}
We also froze 24 validation-selected fits from the kernel search, covering six channels and four Szeg\H{o} composites (Mat\'ern-$5/2$, RBF, RQ and phase-gated Mat\'ern-$5/2$). Each used 1,000 paired sites ($M=2{,}000$) and the 101/25 training/validation split. Starting NGD at $\mathcal N(0,I)$ for each frozen fit, with learning rate $0.03$ and minibatch size 2,048, gave gaps of \(0.000506\) to \(0.003780\) nats per real observation after 60 updates. The ELBO and KL differences agreed to within \(4.46\times10^{-9}\) nats.

\paragraph{Conditional optimum recomputation.} For the validation-selected epoch-24 S13 Mat\'ern-$5/2$ and S14 RBF Szeg\H{o} models, each with 256 paired sites ($M=512$) and 700 training geometries, both the training-prior and inducing Gram matrices include $10^{-6}I$. Recomputing the stored conditional optimum in reverse accumulation order gives floating-point optimizer gaps of \(1.848\times10^{-25}\) and \(9.484\times10^{-27}\) nats per real scalar for S13 and S14, respectively.

\FloatBarrier

\subsection{Training with a fixed number of real scalars}\label{app:six-channel}

All three seeds use the same 101 training and 25 validation geometries. Within a seed the twelve Mat\'ern--\Szego{} fits share the initial sites and minibatch order. Both families keep 1,000 real and 1,000 imaginary inducing variables per channel, with locations confined to the convex hull of the training geometries and the observed frequency band.

Each epoch comprises 60 Adam updates with minibatches of up to 2,048 real observations and learning rates of \(0.0003\) for the sites and \(0.003\) for the remaining parameters. We hold the whitened variational moments fixed within each epoch, refresh them analytically at each boundary and select the earliest minimum of validation joint NLPD over epochs 0 through 24.

\begin{table}[!htbp]\centering\small
\caption{Six-channel means after 24 epochs of joint training at \(M=2{,}000\) per channel.}
\label{tab:matched-training}
\begin{tabular*}{.94\linewidth}{@{\extracolsep{\fill}}lcrrr@{}}
\toprule
\multicolumn{5}{@{}l}{\textit{(a) Absolute scores for the original seed, 20261203}}\\[2pt]
Geometries & Design & RMSE & Joint NLPD & Coverage\\
\midrule
253 & Paired & .0122497 & -6.539742 & 98.853\%\\
    & Balanced Free & .0114973 & -6.608721 & 98.903\%\\
\addlinespace[2.5pt]
128 & Paired & .0132546 & -6.527200 & 98.961\%\\
    & Balanced Free & .0126217 & -6.592557 & 99.003\%\\
\midrule
\multicolumn{5}{@{}l}{\textit{(b) Within-seed changes from Paired to balanced Free}}\\[2pt]
& \multicolumn{2}{c}{253 geometries} & \multicolumn{2}{c}{128 geometries}\\
\cmidrule(lr){2-3}\cmidrule(l){4-5}
Seed & RMSE (\%) & Joint NLPD & RMSE (\%) & Joint NLPD\\
\midrule
\input{tables/training_seeds.tex} 
\bottomrule
\end{tabular*}
\TableNote{Scores are arithmetic means across channels. Coverage uses nominal 95\% prediction ellipses. For complex RMSE \(R\) and joint NLPD \(\ell\) (nats per complex observation), panel (b) gives \(100(R_F/R_P-1)\) and \(\ell_F-\ell_P\). Negative changes favor balanced Free. The last row averages the three within-seed changes.}
\end{table}

The ordering in Table~\ref{tab:matched-training} holds less often for individual channels. Of the 36 comparisons across channels, seeds and cohorts, 33 favored balanced Free in RMSE and 26 in joint NLPD. Omitting each channel in turn gave changes of \([-11.69,-2.43]\%\) in RMSE and \([-0.11659,-0.02848]\) in joint NLPD across the 36 five-channel comparisons. Supplementary Tables S3, S7 and S8 give the channel contrasts and geometry bootstrap intervals conditional on each set of fits.

\clearpage
\paragraph{Component allocation on S13.}
In a separate study we trained three designs at \(M=512\) and \(2{,}000\) with seeds 20261205--20261207. Within each seed and budget the designs shared initialization, minibatches and schedule. Paired and balanced Free keep equal component counts, whereas adaptive Free chooses the allocation by training VFE at epochs 2, 8 and 16. The first search must change the split, while later searches may retain the current allocation. All 18 fits selected epoch 24 by validation NLPD.

Balanced Free lowered RMSE relative to Paired for every seed, cohort and budget (Table~\ref{tab:e27-seeds}), though the smallest gain at \(M=2{,}000\) was below \(0.06\%\). Adaptive allocation helped some fits and hurt others. Its final real-component counts were 255--256 at \(M=512\) and 997--1,001 at \(M=2{,}000\).

The initializations differed across seeds. At epoch \(e=1,\ldots,24\) and seed \(s\), a CPU \texttt{torch.randperm} over the 121,200 rows used generator seed \(17s+e\). Adjacent seeds shared seven epoch permutations and nonadjacent seeds shared none, giving 58 distinct permutations across 72 epochs at each budget.
\begin{table}[htbp]\centering\small
\caption{Mean within-seed changes in S13 RMSE after 24 epochs (\%).}\label{tab:e27-seeds}
\begin{tabular}{@{}cccc@{}}\toprule
$M$ & External geometries & Balanced Free vs.\ Paired & Adaptive Free vs.\ balanced Free\\\midrule
512 & 253 & -14.70 [-17.81, -11.50] & 1.53 [-1.46, 5.00] \\
512 & 128 & -14.52 [-16.91, -12.08] & 1.42 [-1.32, 4.60] \\
2{,}000 & 253 & -5.33 [-13.40, -0.04] & -0.18 [-3.25, 3.00] \\
2{,}000 & 128 & -4.76 [-11.81, -0.06] & 0.05 [-2.63, 2.66] \\
\bottomrule\end{tabular}
\TableNote{Changes are first minus second, relative to the second design. Brackets give the range over three seeds.}
\end{table}

\paragraph{Recorded training cost.}
On the RTX~4060~Ti, mean session times for Paired and balanced Free differed by less than 1\% at both budgets under the fixed 24-epoch FP64 schedule for the three S13 seeds (Table~\ref{tab:s13-training-cost}).

\begin{table}[htbp]
\centering\small
\caption{Mean session time for three S13 seeds on the 24-epoch FP64 schedule.}
\label{tab:s13-training-cost}
\begin{tabular}{@{}rrrr@{}}\toprule
Real variables $M$ & Paired (s) & Balanced Free (s) & Adaptive Free (s)\\\midrule
512 & 121.49 & 120.82 & 147.27\\
2{,}000 & 1{,}066.77 & 1{,}065.27 & 1{,}263.62\\
\bottomrule\end{tabular}
\TableNote{Times include validation, conditional posterior refreshes, checkpoint saving and any allocation search. They exclude initialization, the first analytic posterior computation and external prediction and scoring.}
\end{table}

Searching over allocations added 21.90\% at $M=512$ and 18.62\% at $M=2{,}000$ relative to balanced Free.

\subsection{S13 continuation to 120 epochs}\label{app:long-training}
At \(M=512\) we resumed the six Paired and balanced Free fits in Table~\ref{tab:e27-seeds} from their epoch-24 checkpoints, including the optimizer state. The validation histories through epoch 24 match the original runs. Before scoring either external cohort we selected the earliest minimum of validation NLPD. All six minima occurred at epoch 120. Table~\ref{tab:long-training} compares the two checkpoints within each seed.

\FloatBarrier

%% file: tables/training_seeds.tex
20261203 & $-6.14$ & $-0.06898$ & $-4.78$ & $-0.06536$ \\
20261214 & $-9.41$ & $-0.09097$ & $-7.70$ & $-0.08472$ \\
20261215 & $-3.82$ & $-0.05456$ & $-3.10$ & $-0.05052$ \\
\midrule
Mean & $-6.45$ & $-0.07151$ & $-5.19$ & $-0.06687$ \\

%% file: sections/endmatter.tex
\section*{Supplementary material}
The supplement gives the original prospective comparison, further training and certification results, and details of the formalization. It also gives a discrete argument for Theorem~\ref{thm:equal-energy} and a finite-sample bound for Proposition~\ref{prop:typical}. \ArchiveAccess

\section*{Acknowledgments and AI disclosure}
\FundingNote
The author formulated the research questions, established the electromagnetic modeling framework, reviewed the literature, generated the original simulation data and developed the modeling and training code on which the experiments build.

The author used ChatGPT and Codex for mathematical exploration, proof construction, Lean formalization, programming, experimental and literature checks, drafting, translation and editing. Separate contexts of the same model family also reviewed the mathematics and its correspondence with the Lean statements. The author takes full responsibility for the manuscript, its results and their interpretation.